%% file: main.tex
\pdfoutput=1
\documentclass[10pt,letterpaper]{article}
\usepackage[letterpaper,hmargin=1.0in,top=0.92in,bottom=0.92in,headheight=19pt,headsep=12pt]{geometry}
\usepackage[T1]{fontenc}
\usepackage[utf8]{inputenc}
\usepackage{amsmath,amssymb,amsthm,mathtools}
\usepackage{newtxtext,newtxmath}
\usepackage{booktabs,array,graphicx}
\usepackage[table]{xcolor}
\usepackage{pifont}
\usepackage[skins,breakable]{tcolorbox}
\usepackage{fancyhdr}
\usepackage{titlesec}
\usepackage[font=small,labelfont=bf,skip=6pt]{caption}
\usepackage{algorithm,algpseudocode}
\usepackage{microtype}
\usepackage{placeins}
\usepackage{longtable}
\usepackage[authoryear,round]{natbib}
\usepackage{hyperref}

\definecolor{arxivblue}{RGB}{24, 72, 134}
\definecolor{abstractbg}{RGB}{240, 246, 253}
\definecolor{abstractframe}{RGB}{194, 214, 238}
\definecolor{thmbg}{RGB}{247, 250, 253}
\definecolor{thmbar}{RGB}{44, 96, 158}
\definecolor{rulegray}{RGB}{206, 216, 228}
\definecolor{mutedgray}{RGB}{92, 104, 120}
\definecolor{pkured}{RGB}{148, 7, 10}
\definecolor{checkgreen}{RGB}{22, 138, 69}
\definecolor{crossred}{RGB}{196, 48, 43}

\hypersetup{
  colorlinks=true,
  linkcolor=arxivblue,
  citecolor=arxivblue,
  urlcolor=arxivblue,
  pdftitle={Simulation-Free Schrödinger Bridges on Riemannian Manifolds},
  pdfauthor={Jianzhe Li, Yuhao Sun, Zhenyi Zhang, Zihan Wang, Peijie Zhou}
}

\renewcommand{\headrulewidth}{0.4pt}
\renewcommand{\headrule}{\hbox to\headwidth{\color{rulegray}\leaders\hrule height \headrulewidth\hfill}}

\fancypagestyle{plain}{%
  \fancyhf{}
  \fancyfoot[C]{\small\color{mutedgray}\thepage}
  \renewcommand{\headrulewidth}{0pt}
}

\titleformat{\section}{\large\bfseries\color{arxivblue}}{\thesection}{0.6em}{}
\titleformat{\subsection}{\normalsize\bfseries\color{black}}{\thesubsection}{0.55em}{}
\titleformat{\subsubsection}{\normalsize\bfseries\color{black}}{\thesubsubsection}{0.5em}{}
\titlespacing*{\section}{0pt}{13pt plus 3pt minus 2pt}{5pt plus 1pt}
\titlespacing*{\subsection}{0pt}{10pt plus 2pt minus 2pt}{4pt plus 1pt}

\theoremstyle{definition}
\newtheorem{theorem}{Theorem}[section]
\newtheorem{proposition}[theorem]{Proposition}
\newtheorem{definition}[theorem]{Definition}

\tcolorboxenvironment{theorem}{
  enhanced, breakable,
  colback=thmbg, colframe=thmbg,
  borderline west={2.2pt}{0pt}{thmbar},
  boxrule=0pt, arc=2pt,
  left=9pt, right=8pt, top=5pt, bottom=5pt,
  before skip=6pt, after skip=6pt
}
\tcolorboxenvironment{proposition}{
  enhanced, breakable,
  colback=thmbg, colframe=thmbg,
  borderline west={2.2pt}{0pt}{thmbar},
  boxrule=0pt, arc=2pt,
  left=9pt, right=8pt, top=5pt, bottom=5pt,
  before skip=6pt, after skip=6pt
}
\tcolorboxenvironment{definition}{
  enhanced, breakable,
  colback=thmbg, colframe=thmbg,
  borderline west={2.2pt}{0pt}{thmbar},
  boxrule=0pt, arc=2pt,
  left=9pt, right=8pt, top=5pt, bottom=5pt,
  before skip=6pt, after skip=6pt
}

\newcommand{\cmark}{\textcolor{checkgreen}{\ding{51}}}
\newcommand{\xmark}{\textcolor{crossred}{\ding{55}}}
\providecommand{\tightlist}{}
\makeatletter
\newcommand{\settablecaption}{\def\@captype{table}}
\makeatother

\newif\ifshowpkulogo
\showpkulogotrue

\begin{document}
\thispagestyle{plain}

\ifshowpkulogo
\noindent
\begin{minipage}[c]{0.72\linewidth}
  \raisebox{-0.32\height}{\includegraphics[height=22pt]{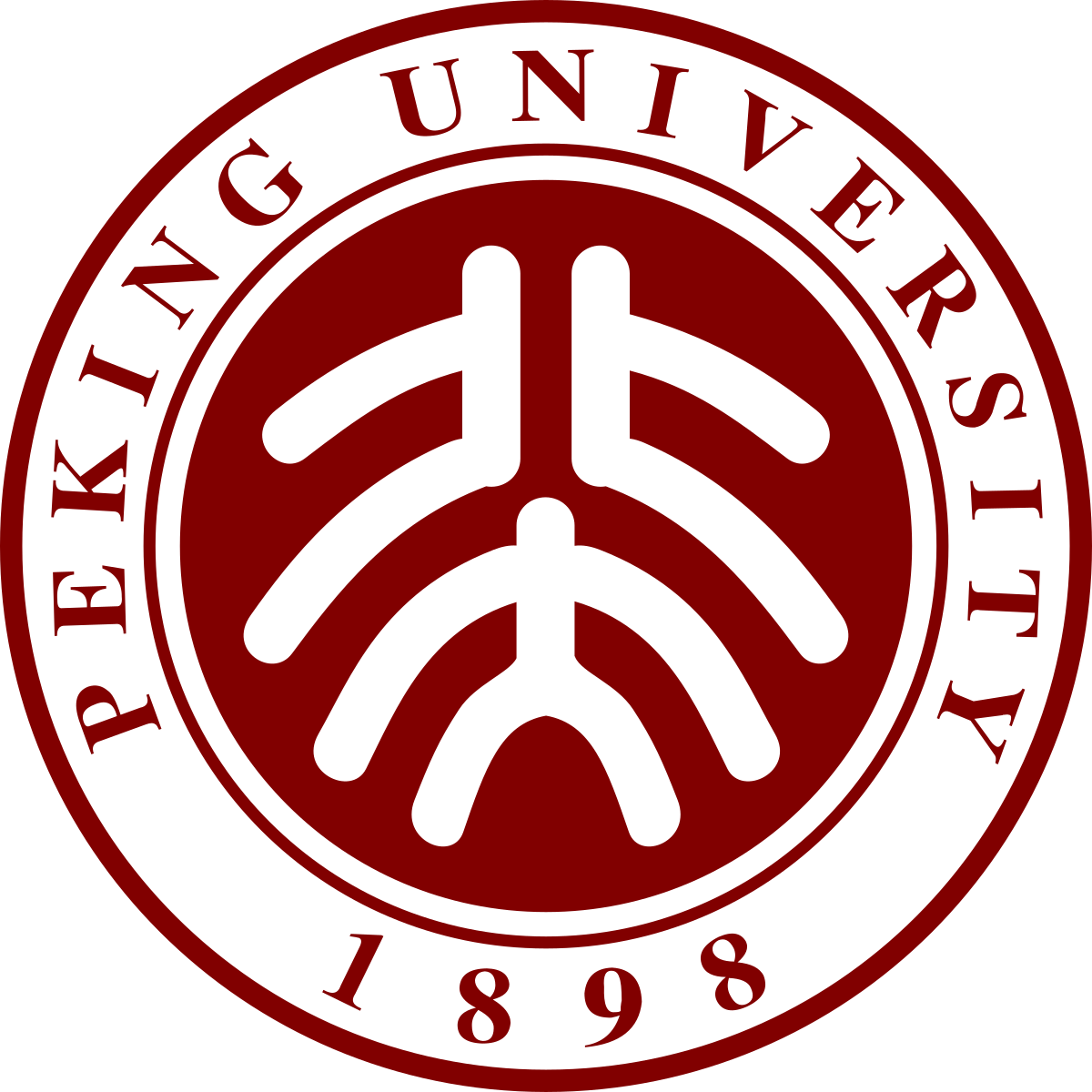}}\hspace{7pt}%
  {\sffamily\small\bfseries\color{pkured}PEKING UNIVERSITY}
\end{minipage}\hfill
\begin{minipage}[c]{0.26\linewidth}
  \raggedleft{\sffamily\footnotesize\color{mutedgray}Preprint}
\end{minipage}
\vspace{4pt}
{\color{rulegray}\hrule height 0.6pt}
\vspace{14pt}
\fi

\begin{center}
  {\LARGE\bfseries Simulation-Free Schrödinger Bridges\\[2pt]on Riemannian Manifolds\par}
  \vspace{12pt}
  {\normalsize
    \textbf{Jianzhe Li}\textsuperscript{1,5,6,7}\quad
    \textbf{Yuhao Sun}\textsuperscript{1}\quad
    \textbf{Zhenyi Zhang}\textsuperscript{2}\quad
    \textbf{Zihan Wang}\textsuperscript{3}\quad
    \textbf{Peijie Zhou}\textsuperscript{1,3,4,5}\renewcommand{\thefootnote}{\fnsymbol{footnote}}\footnote[1]{Corresponding author. \href{mailto:pjzhou@pku.edu.cn}{\texttt{pjzhou@pku.edu.cn}}.}\renewcommand{\thefootnote}{\arabic{footnote}}\setcounter{footnote}{0}%
  \par}
  \vspace{7pt}
  {\footnotesize
    \textsuperscript{1}\,Center for Machine Learning Research, Peking University\quad
    \textsuperscript{2}\,LMAM and School of Mathematical Sciences, Peking University\\
    \textsuperscript{3}\,Center for Quantitative Biology, Peking University\\
    \textsuperscript{4}\,National Engineering Laboratory for Big Data Analysis and Applications, Beijing\quad
    \textsuperscript{5}\,AI for Science Institute, Beijing\\
    \textsuperscript{6}\,Yuanpei College, Peking University\quad
    \textsuperscript{7}\,Institute for Artificial Intelligence, Peking University%
  \par}
\end{center}

\begin{tcolorbox}[
  enhanced,
  colback=abstractbg,
  colframe=abstractframe,
  boxrule=0.6pt,
  arc=5pt,
  left=14pt, right=14pt, top=10pt, bottom=10pt,
  before skip=10pt, after skip=12pt
]
  {\centering\small\bfseries\color{arxivblue}Abstract\par}\vspace{4pt}
  \small
  \input{abstract}
\end{tcolorbox}

\input{sections/01_introduction}
\input{sections/02_related_work}
\input{sections/03_preliminaries}
\input{sections/04_learning}
\input{sections/05_algorithm}
\input{sections/06_experiments}

\input{sections/07_conclusion}

\input{sections/ai_use_statement}
\input{sections/reproducibility_statement}

\FloatBarrier
\bibliography{references}
\bibliographystyle{plainnat}

\clearpage
\appendix
\input{appendices/A_method_comparison}
\input{appendices/B_derivations}
\input{appendices/C_experimental_results}
\input{appendices/D_scalable_approximation}
\input{appendices/E_ablation_studies}
\input{appendices/F_estimated_geometry}

\input{appendices/G_computational_efficiency}

\input{appendices/H_additional_visualizations}

\end{document}

%% file: abstract.tex
Schrödinger bridges provide a principled framework for stochastic transport between distributions. Extending simulation-free Schrödinger bridge learning to Riemannian manifolds is challenging because neither Brownian transition kernels nor conditional bridge distributions are generally available in closed form. We introduce SSR-FM, a simulation-free framework for approximating Schrödinger bridges on Riemannian manifolds through flow and score matching. Using a small-noise heat-kernel expansion, SSR-FM constructs a geometry-aware approximation to the endpoint transport cost and obtains the corresponding entropic coupling by Sinkhorn. We then construct Gaussian conditional probability paths around minimizing geodesics, yielding tractable flow and score targets without simulating diffusion paths during training. Under regularity assumptions, we show that the reconstructed SDE reproduces the marginal distributions of the constructed probability path. Across benchmarks with analytically specified and data-estimated geometries, SSR-FM preserves manifold structure while achieving competitive hidden-time distribution matching among the existing methods.

%% file: sections/01_introduction.tex
\section{Introduction}\label{sec:1}

Learning stochastic transport between probability distributions is a central problem in generative modeling and in the inference of dynamics from temporal snapshots. In both settings, the marginal distributions alone do not determine how individual samples are transported between them \citep{tong2020trajectorynet,lavenant2024trajectory}. The Schrödinger bridge (SB) problem selects a stochastic process that connects the prescribed distributions while remaining close to a reference process \citep{leonard2014survey}. Iterative SB methods learn these dynamics by estimating stochastic differential equation (SDE) drifts from simulated trajectories \citep{debortoli2021diffusion,shi2023diffusion}, while flow matching and score matching provide tractable regression objectives for learning continuous-time dynamics \citep{song2021score,lipman2023flow,tong2024improving}. In particular, SF²M combines an entropic transport coupling with directly sampled Brownian bridge marginals to learn SB dynamics without simulating diffusion paths during training \citep{tong2024simulation}.

The geometry of the data matters when connecting distributions on curved or periodic spaces, such as geographic positions and molecular torsions. Riemannian Flow Matching (RFM) and Metric Flow Matching (MFM) incorporate geometry into conditional interpolation paths \citep{chen2023flow,kapusniak2024metric}. For stochastic transport, geometry also determines local diffusion and intermediate-state fluctuations. Riemannian diffusion models provide intrinsic stochastic dynamics \citep{debortoli2022riemannian,huang2022riemannian}, while Riemannian Diffusion Schrödinger Bridge (RDSB) learns bridge dynamics through iterative SDE simulation \citep{thornton2022riemannian}. Simulation-free learning on manifolds remains challenging because Brownian transition densities and conditional bridge distributions, which determine endpoint coupling and stochastic interpolation, generally lack closed forms. Although geodesic costs have been explored for endpoint coupling, existing approaches retain Euclidean Brownian bridge conditionals \citep{tong2024simulation}. This motivates a simulation-free construction that derives both the coupling and conditional fluctuations from the same Riemannian Brownian reference.

We introduce SSR-FM, a simulation-free framework for learning Schrödinger bridges on Riemannian manifolds through flow matching and score matching. Starting from a given metric, SSR-FM uses the corresponding Riemannian Brownian motion as its reference process. To address the lack of closed-form transition densities, we use a small-noise approximation to derive a transport cost that accounts for both geodesic separation and geometric volume distortion. The resulting entropic transport problem can be solved using Sinkhorn. We construct Gaussian conditional probability paths around minimizing geodesics, with covariance determined by the second variation of the action. These Gaussian distributions allow direct sampling of intermediate states for endpoint pairs drawn from the precomputed entropic coupling. They also yield tractable conditional flow and score targets, enabling regression-based training without simulating diffusion paths. The learned flow and score then define an SDE whose diffusion and coordinate drift retain the prescribed geometry. Thus, the same Brownian reference underlies the coupling, stochastic interpolation, and reconstructed dynamics.

Our main contributions are:

\begin{itemize}
\tightlist
\item
  We develop a simulation-free learning framework for Riemannian Schrödinger bridges, constructing approximate transport couplings and Gaussian conditional probability paths from a common Riemannian Brownian reference under both known and data-constructed metrics.
\item
  We derive a geometry-aware coupling cost from a small-noise heat-kernel approximation and conditional Gaussian fluctuations determined by the Hessian of the Brownian action.  We further show that the reconstructed SDE recovers the constructed probability path under ideal regression and regularity assumptions.
\item
  We evaluate SSR-FM on simulated and real-world data with analytic metrics and metrics constructed from data. SSR-FM achieves lower mean distribution-matching errors than competing baselines on multiple benchmarks while maintaining geometric adherence on the prescribed manifolds.
\end{itemize}

%% file: sections/02_related_work.tex
\section{Related Work}\label{sec:2}

\textbf{Flow matching and Schrödinger bridges.} Score matching and its denoising formulation learn gradients of log densities, which support reverse-time diffusion models \citep{hyvarinen2005estimation,vincent2011connection,song2021score}. Flow matching, rectified flow, and stochastic interpolants instead construct tractable probability paths and regress the fields that generate them \citep{lipman2023flow,liu2023rectified,albergo2023building,albergo2025stochastic}. Coupling-based extensions use minibatch transport to improve the interpolations and their regression targets \citep{tong2024improving,pooladian2023multisample}. SBs select a path distribution relative to a reference process, with a classical decomposition into a static coupling problem and conditional reference bridges \citep{follmer1988random,leonard2014survey,chen2021stochastic}. Neural approaches include iterative proportional fitting, forward--backward SDE training, and iterative Markovian fitting \citep{debortoli2021diffusion,chen2022likelihood,shi2023diffusion}. SF²M uses entropic couplings and direct Brownian bridge sampling for simulation-free flow and score matching \citep{tong2024simulation}; LightSB and LightSB-M obtain tractable solvers through structured Schrödinger potentials and optimal bridge matching \citep{korotin2024light,gushchin2024light}. SSR-FM follows the conditional matching principle, but constructs its coupling and regression targets for a Riemannian Brownian reference rather than relying on Euclidean Brownian bridge formulas.

\textbf{Generative modeling on Riemannian manifolds.} Manifold normalizing flows account for geometry through intrinsic continuous-time dynamics, structured transformations, or direct likelihood-based maps \citep{mathieu2020riemannian,lou2020neural,rezende2020normalizing,sorrenson2024manifold}. RFM constructs conditional vector fields from premetrics, using analytic geodesics on simple geometries and spectral distances on more general domains \citep{chen2023flow}. MFM learns approximate geodesic interpolants under a data-dependent metric and includes both independent and OT-coupled variants \citep{kapusniak2024metric}. Riemannian diffusion models incorporate geometry into the noising process and score estimation \citep{debortoli2022riemannian,huang2022riemannian}, with symmetric-space structure enabling more accurate transition-density calculations \citep{lou2023scaling}. RDSB extends iterative diffusion fitting to bridges on manifolds \citep{thornton2022riemannian}. Related constructions only focus on simulation-free stochastic matching on \(SE(3)\). \citep{bose2024foldflow}. Our focus is a given Riemannian metric, whether known or constructed from data, that determines both the reference diffusion and the Gaussian conditional probability paths. The geometric construction therefore affects the coupling and conditional fluctuations as well as the interpolation mean.

\textbf{Geometric transport and bridge approximations.} Dynamic OT characterizes transport through evolving distributions and velocity fields, while entropic regularization makes discrete transport amenable to efficient matrix scaling \citep{benamou2000computational,cuturi2013sinkhorn,peyre2019computational}. Heat-kernel-based transport has been studied on geometric domains and manifold graphs \citep{solomon2015convolutional,huguet2023geodesic}, and the entropic cost associated with diffusion references has been analyzed in Riemannian settings \citep{conforti2021formula}. The SF²M-Geo variant uses Geodesic Sinkhorn with a graph-based heat-kernel cost for endpoint coupling, while retaining Euclidean Brownian bridge conditionals \citep{tong2024simulation}. Our approximation draws on the small-noise relation between transition densities and geodesic distance \citep{varadhan1967behavior}, short-time expansions accounting for geometric volume distortion \citep{ludewig2018heat,ludewig2019strong}, and Gaussian bridge fluctuations determined by the second variation along a minimizing path \citep{bailleul2021small}. These results provide the geometric coupling cost and conditional covariance used by SSR-FM. The method connects these approximations to explicit flow and score targets and to an SDE that preserves the marginals of the constructed probability path.

%% file: sections/03_preliminaries.tex
\section{Preliminaries}\label{sec:3}

In this section, we consider stochastic transport between probability distributions on a Riemannian manifold with a given metric. We first introduce the Schrödinger bridge problem and its Riemannian Brownian reference (Section~\ref{sec:3.1}), then describe the connection to entropic optimal transport (Section~\ref{sec:3.2}).

\subsection{Riemannian Schrödinger Bridges}\label{sec:3.1}

\textbf{The Schrödinger Bridge problem.} Given a source distribution \(p_0\), a target distribution \(p_1\), and a reference stochastic process \(Q\) on \([0,1]\), the Schrödinger bridge (SB) problem seeks a stochastic process \(P\) that bridges \(p_0\) and \(p_1\) and minimizes the Kullback--Leibler (KL) divergence from \(Q\):
\[
P^\star
=\arg\min_{P:\,P_0=p_0,\,P_1=p_1}
\mathrm{KL}(P\|Q).
\tag{3.1}\label{eq:3.1}
\]
Here, \(P_t\) denotes the marginal distribution of \(P\) at time \(t\), and \(\mathrm{KL}(P\|Q)\) is taken between the corresponding path distributions.

\textbf{Riemannian Brownian motion.} Let \((\mathcal M,g)\) be a smooth \(d\)-dimensional Riemannian manifold without boundary, with metric matrix \(G(x)\succ0\) in local coordinates. The choice of reference process determines how the bridge incorporates geometry. Riemannian Brownian motion provides a natural reference because its infinitesimal stochastic increments are isotropic with respect to the metric \(g\). For \(B_G(x)\) satisfying \(B_G(x)B_G(x)^\top=G(x)^{-1}\), this process has the following local Itô representation:

\[
\begin{aligned}
\mathrm dX_t
&=c_g(X_t)\,\mathrm dt
+\sqrt{\varepsilon}\,B_G(X_t)\,\mathrm dW_t,
\qquad X_0\sim p_0,\\
c_g^i(x)
&=\frac{\varepsilon}{2\sqrt{|G(x)|}}
\sum_{j=1}^d\frac{\partial}{\partial x^j}
\left(\sqrt{|G(x)|}\,g^{ij}(x)\right).
\end{aligned}
\tag{3.2}\label{eq:3.2}
\]
Here, \(W_t\) is standard \(d\)-dimensional Brownian motion, \(\varepsilon>0\) is the noise variance rate, \(g^{ij}=[G^{-1}]^{ij}\), and \(|G|=\det G\). The noise has covariance \(\varepsilon G^{-1}(X_t)\,\mathrm dt\), while \(c_g\) is the coordinate drift determined by the geometry (Appendix~\ref{sec:B.1}). When \(G=I\), \(c_g=0\) and the SDE reduces to \(\mathrm dX_t=\sqrt{\varepsilon}\,\mathrm dW_t\).

\begin{definition}[Riemannian Schrödinger bridge]\label{def:3.1}

Given probability distributions \(p_0\) and \(p_1\) on a Riemannian manifold \((\mathcal M,g)\) and a reference stochastic process \(Q^g\) on \(\mathcal M\), a Schrödinger bridge is a stochastic process \(P^\star\) on \(\mathcal M\) that satisfies
\[
P^\star
=\arg\min_{P:\,P_0=p_0,\,P_1=p_1}
\mathrm{KL}(P\|Q^g).
\tag{3.3}\label{eq:3.3}
\]

\end{definition}

In this work, we use the Riemannian Brownian motion in \eqref{eq:3.2}, initialized from \(p_0\), as the reference process \(Q^g\).

\subsection{Riemannian Entropic Optimal Transport}\label{sec:3.2}

The Schrödinger bridge can be obtained by solving a static problem over couplings of \(p_0\) and \(p_1\).

\begin{proposition}[Schrödinger bridges via optimal couplings]\label{prop:3.2}

Assume that \eqref{eq:3.3} admits a finite-KL solution. Let \(P\) be any feasible process with finite KL, and let \(\pi=P_{01}\) and \(Q^g_{01}\) denote the joint distributions of \((X_0,X_1)\) under \(P\) and \(Q^g\), respectively. For \(z=(x_0,x_1)\), write \(P^z\) and \(Q^{g,z}\) for the corresponding conditional path distributions given \((X_0,X_1)=z\). Then
\[
\mathrm{KL}(P\|Q^g)=\mathrm{KL}(\pi\|Q^g_{01})+\mathbb E_{z\sim\pi}\!\left[\mathrm{KL}(P^z\|Q^{g,z})\right].
\tag{3.4}\label{eq:3.4}
\]
For a fixed coupling \(\pi\), the first term in \eqref{eq:3.4} is fixed, while the second is nonnegative and vanishes when \(P^z=Q^{g,z}\). Hence, among processes with coupling \(\pi\), the mixture of reference bridges minimizes the path-space KL divergence. Optimizing the coupling then yields the Schrödinger bridge.
\[
\pi^\star
=\arg\min_{\pi\in\Pi(p_0,p_1)}
\mathrm{KL}(\pi\|Q^g_{01}),
\qquad
P^\star
=\int_{\mathcal M\times\mathcal M}
Q^{g,z}\,\pi^\star(\mathrm dz),
\tag{3.5}\label{eq:3.5}
\]
where \(\Pi(p_0,p_1)\) is the set of couplings with marginals \(p_0\) and \(p_1\) \citep{follmer1988random}. The proof is given in Appendix~\ref{sec:B.3}.

\end{proposition}

\textbf{Transition density.} Let \(k_\varepsilon^g(x_0,x_1)\) denote the transition density of the Riemannian Brownian reference, defined by \(Q^g(X_1\in\mathrm dx_1\mid X_0=x_0)=k_\varepsilon^g(x_0,x_1)\,\mathrm d\mu_g(x_1)\). Here \(k_\varepsilon^g(x_0,\cdot)\) is a conditional density with respect to Riemannian volume \(\mu_g\), with \(\mathrm d\mu_g(x)=\sqrt{|G(x)|}\,\mathrm dx\) in local coordinates.

\begin{proposition}[Riemannian entropic optimal transport]\label{prop:3.3}

Suppose \(p_0,p_1\) admit densities with respect to \(\mu_g\) and the relevant terms are finite. For \(\varepsilon>0\), let \(c_\varepsilon(x_0,x_1):=-\varepsilon\log k_\varepsilon^g(x_0,x_1)\). Then the static Schrödinger problem \eqref{eq:3.5} has the same minimizers as the following entropic optimal transport problem \citep{conforti2021formula}.
\[
\pi^\star
=\arg\min_{\pi\in\Pi(p_0,p_1)}
\left\{
\int_{\mathcal M\times\mathcal M}
c_\varepsilon(x_0,x_1)\,\pi(\mathrm dx_0,\mathrm dx_1)
+\varepsilon\,\mathrm{KL}(\pi\|p_0\otimes p_1)
\right\}.
\tag{3.6}\label{eq:3.6}
\]

\end{proposition}

The first term is the transport cost, and the second is the entropic regularization relative to the independent coupling \(p_0\otimes p_1\). The same parameter \(\varepsilon\) determines both the Brownian variance rate and the strength of entropic regularization. The proof is given in Appendix~\ref{sec:B.3}.

%% file: sections/04_learning.tex
\section{Simulation-Free Schrödinger Bridges on Riemannian Manifolds}\label{sec:4}

The above Section~\ref{sec:3} expresses the Riemannian Schrödinger bridge as a mixture of reference bridges weighted by the optimal coupling \(\pi^\star\). Computing this coupling and the conditional bridge marginals requires Brownian transition densities, which are generally unavailable in closed form on Riemannian manifolds. We next introduce our simulation-free method for approximating Riemannian Schrödinger bridges under a fixed metric \(G\). Section~\ref{sec:4.1} develops a tractable approximation to the transport cost, enabling the coupling to be computed using Sinkhorn. Section~\ref{sec:4.2} constructs directly samplable conditional distributions, and Section~\ref{sec:4.3} derives the flow and score matching objective.

\subsection{Cost Approximation and Coupling}\label{sec:4.1}

Unlike Euclidean Brownian motion, whose time-one transition density is \(k_\varepsilon(x_0,x_1)=(2\pi\varepsilon)^{-d/2}\exp[-\|x_1-x_0\|^2/(2\varepsilon)]\), the Riemannian Brownian reference generally has no closed-form transition density. For a general metric, the drift and diffusion coefficients in \eqref{eq:3.2} vary with position; we therefore use a small-noise approximation.

\begin{theorem}[Small-noise approximation of the transition density]\label{thm:4.1}

For two points \(x_0,x_1\) connected by a unique shortest geodesic, let \(e(x_0,x_1):=\tfrac12d_g(x_0,x_1)^2\) be the minimum Brownian action over unit time, where \(d_g\) is the geodesic distance. Under the regularity assumptions in Appendix~\ref{sec:B.4}, as \(\varepsilon\downarrow0\),
\[
k_\varepsilon^g(x_0,x_1)
=(2\pi\varepsilon)^{-d/2}
\exp\!\left[-\frac{e(x_0,x_1)}{\varepsilon}\right]
J(x_0,x_1)^{-1/2}\{1+O(\varepsilon)\},
\tag{4.1}\label{eq:4.1}
\]
where \(J(x_0,x_1)\) is the volume Jacobian of the exponential map \citep{ludewig2018heat,ludewig2019strong}. Its definition is given in Appendix~\ref{sec:B.4}.

\end{theorem}

Theorem~\ref{thm:4.1} provides an estimate of the Riemannian Brownian transition density in terms of geodesic distance and geometric volume distortion. Combined with the Riemannian entropic OT formulation in Proposition~\ref{prop:3.3}, this estimate yields a tractable expression for the transport cost.

\begin{proposition}[Tractable coupling cost for entropic OT on Riemannian manifolds]\label{prop:4.2}

Under the assumptions of Theorem~\ref{thm:4.1}, let \(c_\varepsilon(x_0,x_1)=-\varepsilon\log k_\varepsilon^g(x_0,x_1)\) be the cost in the entropic coupling problem \eqref{eq:3.6}. Then, as \(\varepsilon\downarrow0\),
\[
c_\varepsilon(x_0,x_1)
=e(x_0,x_1)+\frac{\varepsilon}{2}\log J(x_0,x_1)
+\frac{d\varepsilon}{2}\log(2\pi\varepsilon)+O(\varepsilon^2).
\tag{4.2}\label{eq:4.2}
\]

\end{proposition}

The leading term \(e=d_g^2/2\) measures geodesic separation, while \(\tfrac{\varepsilon}{2}\log J\) accounts for geometric volume distortion. The term \(\tfrac{d\varepsilon}{2}\log(2\pi\varepsilon)\) is independent of \((x_0,x_1)\) and can be omitted without changing the optimal coupling. The derivations are given in Appendix~\ref{sec:B.4}; Appendix~\ref{sec:B.9} explains the large-deviation interpretation of the leading action cost and the role of positive noise.

We compute an approximate coupling \(\widehat\pi\) using the Riemannian entropic OT formulation in Proposition~\ref{prop:3.3}, with cost \(\widehat c_\varepsilon=e+\tfrac{\varepsilon}{2}\log J\). Given source samples \(x_i\) and target samples \(y_j\), we form the cost matrix \(C_{ij}=\widehat c_\varepsilon(x_i,y_j)\) and solve the empirical problem using Sinkhorn scaling \citep{sinkhorn1964relationship}, following its application to entropic OT by \citet{cuturi2013sinkhorn}. This alternately rescales the rows and columns of \(K_{ij}=\exp(-C_{ij}/\varepsilon)\) to match the prescribed marginal weights. The resulting coupling \(\widehat\pi\) is held fixed during training, and pairs \((x_i,y_j)\) are sampled with probabilities \(\widehat\pi_{ij}\) to construct the conditional distributions in Section~\ref{sec:4.2}. The discrete formulation and updates are given in Appendix~\ref{sec:B.5}.

\subsection{Conditional Probability Paths on Riemannian Manifolds}\label{sec:4.2}

With the coupling \(\widehat\pi\) fixed, we next construct a conditional probability path \(p_t(x\mid z)\) for each sampled pair \(z=(x_0,x_1)\). We seek a family that allows direct sampling at arbitrary training times and admits tractable flow and score targets \citep{chen2023flow,tong2024simulation}.

\textbf{Reference conditional path.} By Proposition~\ref{prop:3.2}, the Schrödinger bridge conditioned on \(z\) coincides with the corresponding Riemannian Brownian reference bridge. For \(0<t<1\), its time-\(t\) density with respect to \(\mu_g\) is \(p_t^g(x\mid z)=k_{\varepsilon t}^g(x_0,x)\,k_{\varepsilon(1-t)}^g(x,x_1)/k_\varepsilon^g(x_0,x_1)\). At leading order in the local small-noise approximation of Theorem~\ref{thm:4.1},
\[
p_t^g(x\mid z)\propto[J(x_0,x)J(x,x_1)]^{-1/2}\exp\!\bigl[-\varepsilon^{-1}\{t^{-1}e(x_0,x)+(1-t)^{-1}e(x,x_1)\}\bigr].
\tag{4.3}\label{eq:4.3}
\]
The proportionality factor is independent of \(x\). The sum in the exponent is minimized at \(\gamma_t(z)\) on the constant-speed minimizing geodesic from \(x_0\) to \(x_1\). A second-order expansion around \(\gamma_t(z)\) motivates a Gaussian conditional probability path. The following proposition gives the corresponding covariance, with the derivation provided in Appendix~\ref{sec:B.6}.

\begin{proposition}[Gaussian conditional probability path]\label{prop:4.3}

Under the regularity assumptions of Theorem~\ref{thm:4.1}, let \(\gamma_t(z)\) be the constant-speed minimizing geodesic from \(x_0\) to \(x_1\). For each fixed \(t\in(0,1)\), define, in the time-independent coordinates specified in Appendix~\ref{sec:B.6},
\[
H_t(z)
=\left.\nabla_x^2
\left[\frac{e(x_0,x)}{t}+\frac{e(x,x_1)}{1-t}\right]
\right|_{x=\gamma_t(z)}.
\tag{4.4}\label{eq:4.4}
\]
Then \(H_t(z)\succ0\), and we set \(\Sigma_t(z)=H_t(z)^{-1}\). For \(X_t\sim p_t^g(\cdot\mid z)\), the coordinate fluctuations satisfy \(\varepsilon^{-1/2}(X_t-\gamma_t(z))\xrightarrow{\mathrm d}\mathcal N(0,\Sigma_t(z))\) as \(\varepsilon\downarrow0\) \citep{bailleul2021small}. The covariance calculation and proof are given in Appendix~\ref{sec:B.6}.

\end{proposition}

\textbf{Gaussian conditional probability path.} Motivated by Proposition~\ref{prop:4.3}, we define the Gaussian coordinate density \(\widehat p_t^{\mathrm dx}(x\mid z)=\mathcal N(x;\gamma_t(z),\varepsilon\Sigma_t(z))\), with direct sampler
\[
X_t=\gamma_t(z)+\sqrt{\varepsilon}\,\Sigma_t(z)^{1/2}\xi,
\qquad \xi\sim\mathcal N(0,I).
\tag{4.5}\label{eq:4.5}
\]
Here \(\widehat p_t=\widehat p_t^{\mathrm dx}/\sqrt{|G|}\) is the density relative to Riemannian volume. The mean follows the metric geodesic, while \(\varepsilon\Sigma_t\) describes the spread of intermediate states around it. Averaging these conditional densities over \(\widehat\pi\) defines the marginal probability path \(\widehat p_t(x)=\int\widehat p_t(x\mid z)\,\widehat\pi(\mathrm dz)\). This construction supplies training samples without simulating diffusion trajectories; Section~\ref{sec:4.3} derives the flow and score targets for these conditional probability paths.

\subsection{Learning Riemannian Schrödinger Bridges via Flow and Score Matching}\label{sec:4.3}

Using the conditional probability path in Section~\ref{sec:4.2}, we define a joint flow and score matching objective \citep{tong2024simulation}. The conditional flow and score derived below serve as regression targets for \(v_\theta(t,x)\) and \(s_\theta(t,x)\), respectively. For continuously differentiable \(\gamma_t\) and \(\Sigma_t\succ0\) on interior time intervals, the Gaussian path admits the explicit targets below. Their derivations are given in Appendix~\ref{sec:B.7}.

\textbf{Flow matching.} For each fixed \(z\), a probability-flow field satisfying \(\partial_t\widehat p_t+\operatorname{div}_g(\widehat p_tu_t^\circ)=0\) is
\[
u_t^\circ(x\mid z)
=\dot\gamma_t+\frac12\dot\Sigma_t\Sigma_t^{-1}(x-\gamma_t).
\tag{4.6}\label{eq:4.6}
\]
The first term transports the mean along the geodesic, while the second accounts for the changing covariance. Dots denote time derivatives with \(z\) fixed.

\textbf{Score matching.} The score is the Riemannian gradient of the log density relative to \(\mu_g\). For the conditional Gaussian path, it is
\[
\nabla_g\log\widehat p_t(x\mid z)
=G(x)^{-1}\left[
-\frac1\varepsilon\Sigma_t^{-1}(x-\gamma_t)
-\frac12\nabla_x\log|G(x)|
\right].
\tag{4.7}\label{eq:4.7}
\]
Here \(\nabla_g=G^{-1}\nabla_x\), and the term involving \(\nabla_x\log|G|\) corrects for the conversion from coordinate density to Riemannian volume.

\textbf{Training objective.} The conditional flow and score provide tractable regression targets for learning the marginal fields. Although these targets depend on the sampled pair \(Z\), both networks take only \((t,X_t)\) as input. Their joint objective measures regression errors in the Riemannian norm \(\|w\|_{g(x)}^2=w^\top G(x)w\) \citep{chen2023flow}:
\[
\mathcal L_{\text{SSR-FM}}(\theta)=\mathbb E\bigl[\|v_\theta-u_t^\circ(X_t\mid Z)\|_{g(X_t)}^2+\lambda(t)^2\|s_\theta-\nabla_g\log\widehat p_t(X_t\mid Z)\|_{g(X_t)}^2\bigr].
\tag{4.8}\label{eq:4.8}
\]
Here \(v_\theta=v_\theta(t,X_t)\) and \(s_\theta=s_\theta(t,X_t)\). The expectation is over \(t\sim U(0,1)\), \(Z\sim\widehat\pi\), and \(X_t\) sampled using \eqref{eq:4.5}. The positive weight \(\lambda(t)\) controls the contribution of score matching.

The following theorem establishes the equivalence between this conditional objective and marginal flow and score matching.

\begin{theorem}[Equivalence of conditional and marginal objectives]\label{thm:4.4}

Fix \(G\), \(\widehat\pi\), and the conditional probability path independently of \(\theta\). Let \(u_t^\circ(x)=\mathbb E[u_t^\circ(x\mid Z)\mid t,X_t=x]\) be the marginal probability-flow field of \(\widehat p_t\), and define
\[
\mathcal L_{\mathrm{marg}}(\theta)
=\mathbb E_{t,\,X_t\sim\widehat p_t}\bigl[
\|v_\theta-u_t^\circ(X_t)\|_{g(X_t)}^2
+\lambda(t)^2\|s_\theta-\nabla_g\log\widehat p_t(X_t)\|_{g(X_t)}^2\bigr].
\tag{4.9}\label{eq:4.9}
\]
Both objectives use the same training-time distribution. Under the regularity conditions in Appendix~\ref{sec:B.8},
\[
\nabla_\theta\mathcal L_{\text{SSR-FM}}(\theta)=\nabla_\theta\mathcal L_{\mathrm{marg}}(\theta).
\tag{4.10}\label{eq:4.10}
\]

\end{theorem}

The proof is given in Appendix~\ref{sec:B.8} and follows the Flow Matching derivation \citep{lipman2023flow} and its joint flow/score extension \citep{tong2024simulation}. Consequently, the conditional targets suffice to optimize marginal flow and score matching without evaluating the mixture density or its score.

%% file: sections/05_algorithm.tex
\section{SSR-FM Algorithm}\label{sec:5}

Algorithm 1 summarizes the training procedure of SSR-FM. The transport coupling is first computed using Sinkhorn and kept fixed throughout training. Each iteration samples a pair from this coupling and directly draws an intermediate state at a randomly selected time. The flow and score networks are then updated using the corresponding conditional targets, without simulating diffusion paths.

\begin{algorithm}[htbp]
\caption{SSR-FM training}\label{alg:1}
\begin{algorithmic}[1]
\Require Source and target samples, metric \(G\), variance rate \(\varepsilon>0\), and initial networks \(v_\theta,s_\theta\).
\State \(C_{ij}\leftarrow\widehat c_\varepsilon(x_i,y_j),\qquad \widehat\pi\leftarrow\operatorname{Sinkhorn}(C,\varepsilon).\)
\While{training}
\State \(z\sim\widehat\pi,\quad t\sim\mathrm{Unif}(0,1),\quad\xi\sim\mathcal N(0,I).\)
\State \(x\leftarrow\gamma_t(z)+\sqrt{\varepsilon}\,\Sigma_t(z)^{1/2}\xi.\)
\State \(\ell(\theta)\leftarrow \|v_\theta(t,x)-u_t^\circ(x\mid z)\|_{g(x)}^2 +\lambda(t)^2\|s_\theta(t,x)-\nabla_g\log\widehat p_t(x\mid z)\|_{g(x)}^2.\)
\State \(\theta\leftarrow\operatorname{Update}(\theta,\nabla_\theta\ell(\theta)).\)
\EndWhile
\State \Return \(v_\theta,s_\theta.\)
\end{algorithmic}
\end{algorithm}

The conditional targets are given by \eqref{eq:4.6}--\eqref{eq:4.7}, and the discrete Sinkhorn problem is specified in Appendix~\ref{sec:B.5}.

\textbf{SDE reconstruction.} After training, we combine the learned flow and score with the Riemannian Brownian reference. Starting from \(X_0\sim p_0\), samples are generated by solving the local Itô SDE

\[
\mathrm dX_t
=\left[c_g(X_t)+v_\theta(t,X_t)
+\frac{\varepsilon}{2}s_\theta(t,X_t)\right]\mathrm dt
+\sqrt{\varepsilon}\,B_G(X_t)\,\mathrm dW_t.
\tag{5.1}\label{eq:5.1}
\]

Here \(c_g\) and \(B_G\) are defined in \eqref{eq:3.2}; under the assumptions in Appendix~\ref{sec:B.8}, ideal regression makes this SDE reproduce the time marginals \(\widehat p_t\).

%% file: sections/06_experiments.tex
\section{Experiments}\label{sec:6}

We evaluate distributional accuracy and geometric fidelity on synthetic surfaces, simulated data on high-dimensional manifolds, geographic and molecular trajectories, and single-cell snapshots. We compare against OT-CFM \citep{tong2024improving}, SF²M \citep{tong2024simulation}, Metric FM \citep{kapusniak2024metric}, RFM \citep{chen2023flow}, and RDSB \citep{thornton2022riemannian}. For a fair comparison, we follow the published algorithms and use official code where available. OT-CFM uses straight paths and SF²M uses Euclidean Brownian bridges. RFM uses geodesic velocity targets, Metric FM learns approximate geodesics, and RDSB fits forward and backward diffusions by simulation. These three use the same metric as SSR-FM, analytic on known manifolds (Sections~\ref{sec:6.1}--\ref{sec:6.3}) and estimated with LAND on single-cell data (Section~\ref{sec:6.4}). We report unprojected Euclidean \(W_1\) and mean Euclidean distance to the prescribed manifold, \(D_{\mathcal M}\). (Experimental details are in Appendix~\ref{sec:C}. Appendix~\ref{sec:C.8} compares Metric FM results under the LAND metric and the analytic metric.)

\subsection{SSR-FM learns accurate interpolation on curved surfaces}\label{sec:6.1}

We first test SSR-FM on simple synthetic data for which only the endpoint populations are observed. On a curved surface, a short route through the embedding space can connect the endpoints while leaving the surface. We transport a spiral source to an S-shaped target on a rolled saddle and a helicoid, using the metrics induced by their embeddings. The predicted distribution at the hidden time point \(t=0.5\) is compared with an independent numerical Brownian-SB solution.

\begin{figure}[htbp]
\centering
\begin{minipage}[c]{0.42\linewidth}
\centering
\settablecaption
\caption{\(W_1\) and distance-to-manifold errors at the hidden time point \(t=0.5\) (\(\downarrow\)).}
\label{tab:synthetic_midpoint}
{\footnotesize
\setlength{\tabcolsep}{3.5pt}
\renewcommand{\arraystretch}{1.12}
\begin{tabular}{@{}lrrrr@{}}
\toprule
 & \multicolumn{2}{c}{Rolled saddle} & \multicolumn{2}{c}{Helicoid} \\
\cmidrule(lr){2-3}\cmidrule(lr){4-5}
Metric & \(W_1\) & \(D_{\mathcal M}\) & \(W_1\) & \(D_{\mathcal M}\) \\
\midrule
OT-CFM & 0.704 & 0.680 & 2.002 & 0.008 \\
SF²M (SDE) & 0.698 & 0.679 & 1.993 & 0.129 \\
Metric FM & \(\underline{0.136}\) & \textbf{0.000} & 0.111 & \textbf{0.000} \\
RFM & 0.173 & \textbf{0.000} & \(\underline{0.091}\) & \textbf{0.000} \\
RDSB & \(0.778\) & \(\mathbf{0.000}\) & \(1.541\) & \(0.007\) \\
SSR-FM (SDE) & \textbf{0.109} & \textbf{0.000} & \textbf{0.060} & \textbf{0.000} \\
\bottomrule
\end{tabular}%
}
\end{minipage}\hfill
\begin{minipage}[c]{0.56\linewidth}
\centering
\includegraphics[width=\linewidth,trim=12bp 0bp 4bp 4bp,clip]{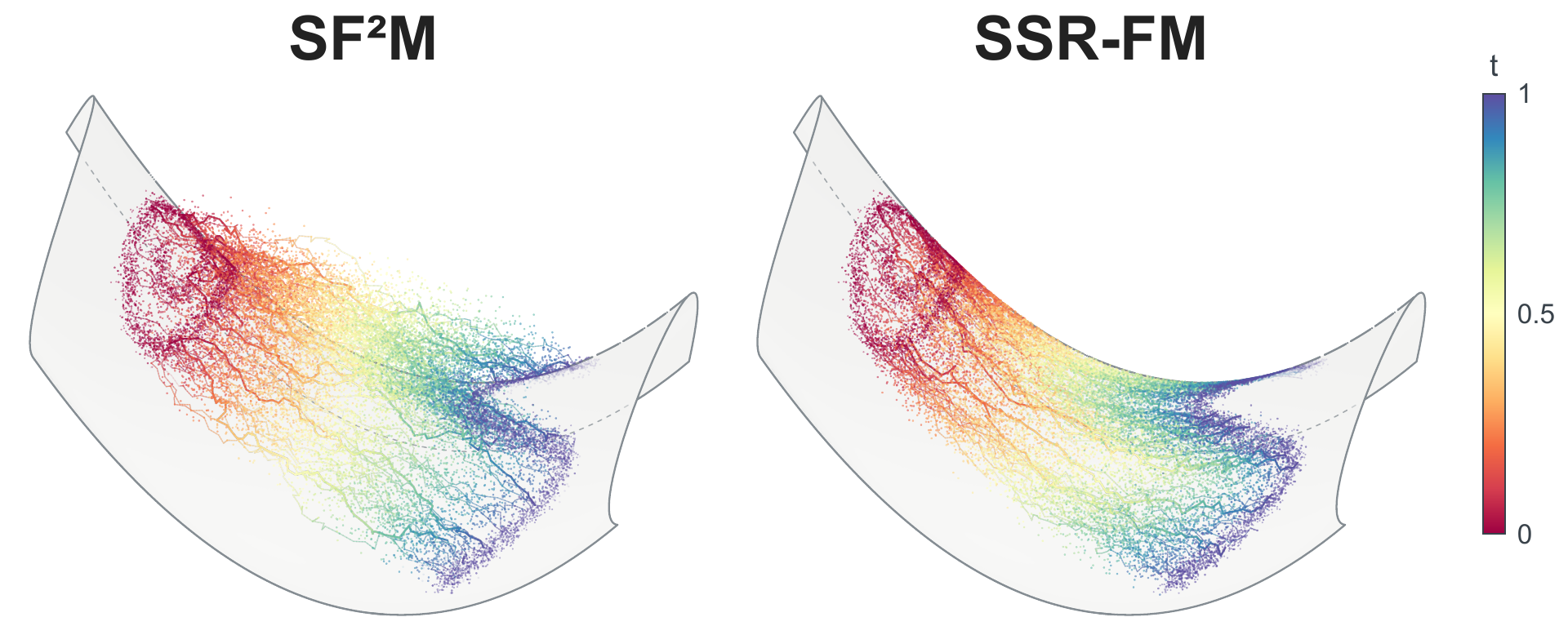}
\caption{Rolled-saddle interpolation. Colors indicate time.}
\label{fig:saddle_midpoint}
\end{minipage}
\end{figure}

SSR-FM gives the lowest \(W_1\) at the hidden time point on both surfaces (Table~\ref{tab:synthetic_midpoint}), reducing error relative to the strongest baseline by 19.7\% and 34.7\%, respectively. Compared with SF²M, it uses the surface metric to construct both the diffusion and conditional bridges, reducing off-surface motion and distribution error (Figures~\ref{fig:saddle_midpoint} and~\ref{fig:C1}). The improvement over Metric FM and RFM, which also stay on the surfaces, highlights the value of modeling stochastic spread as well as geometric paths. The matched Geodesic FM and covariance ablations in Appendix~\ref{sec:E} further support the contribution of geometry-dependent conditional fluctuations to interpolation accuracy.

\subsection{SSR-FM scales to high-dimensional manifolds}\label{sec:6.2}

We next test whether SSR-FM retains its interpolation accuracy as intrinsic and ambient dimensions increase. On the special orthogonal group \(SO(n)=\{R\in\mathbb R^{n\times n}:R^\top R=I_n,\det R=1\}\), we construct a two-component distribution for each endpoint \(i\in\{0,1\}\), with two fixed centers \(C_{i,1},C_{i,2}\in SO(n)\). For each sample, we select a component index \(K_i\) uniformly from \(\{1,2\}\) and perturb the corresponding center \(C_{i,K_i}\) by
\[
X_i=C_{i,K_i}\exp\!\left(\frac{\sigma}{\sqrt d}A_i\right),
\qquad
A_i=
\begin{pmatrix}
0&a_{i,12}&\cdots&a_{i,1n}\\
-a_{i,12}&0&\cdots&a_{i,2n}\\
\vdots&\vdots&\ddots&\vdots\\
-a_{i,1n}&-a_{i,2n}&\cdots&0
\end{pmatrix},
\tag{6.1}\label{eq:matrix_observations}
\]
where \(a_{i,jk}\) are independent standard Gaussian variables, \(d=n(n-1)/2\) is the intrinsic dimension, and \(\sigma>0\) controls the tangent perturbation scale. The skew-symmetric structure keeps \(X_i\) on \(SO(n)\) and allows variation in all intrinsic directions. For the unitary group \(U(n)\), we use a similar construction with skew-Hermitian Gaussian perturbations (\(A_i^*=-A_i\)); the intrinsic dimension is \(d=n^2\). We test \(n\in\{5,10,15,32\}\) and use isometric embeddings to increase ambient dimension without changing intrinsic geometry. To visualize intrinsic distance relationships, we use multidimensional scaling (MDS) based on geodesic distances instead of linear PCA \citep{tenenbaum2000global}.

\begin{figure}[tbp]
\centering
\includegraphics[width=\linewidth]{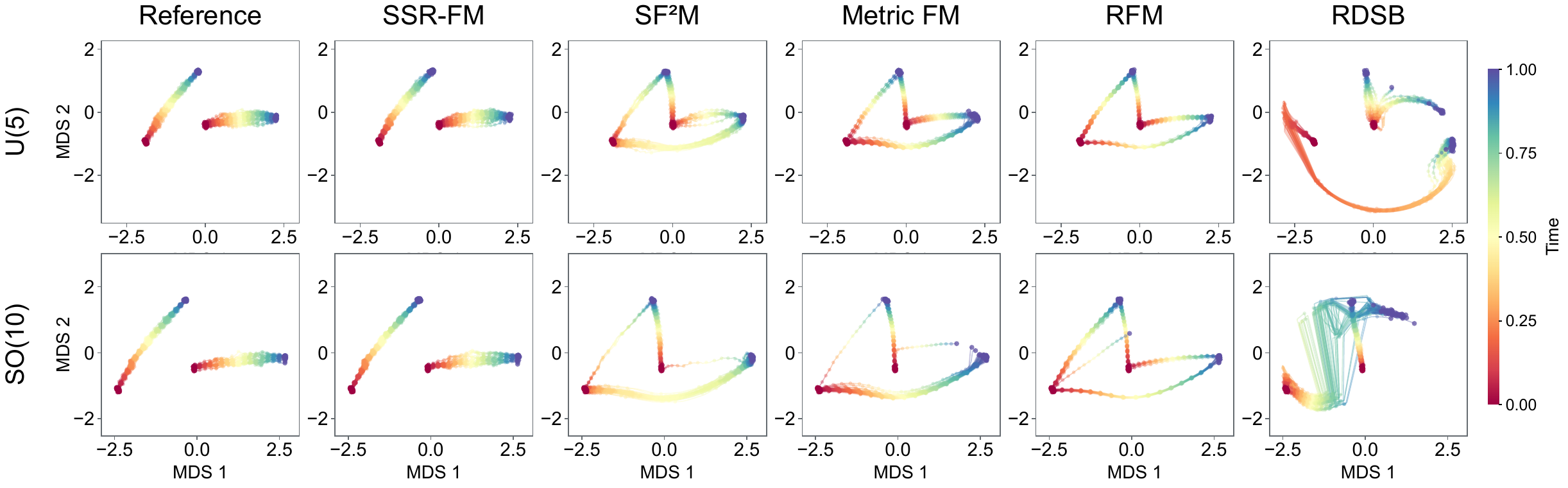}
\caption{Sampled trajectories on $U(5)$ (top) and $SO(10)$ (bottom). Colors indicate time.}
\label{fig:matrix_groups}
\end{figure}

\begin{table}[tbp]
\centering
\caption{Hidden-time $W_1$ errors across native groups and ambient embeddings ($\downarrow$). Values are averaged over $t=0.25,0.5,0.75$.}
\label{tab:highdim_scaling}
{\footnotesize
\setlength{\tabcolsep}{2.5pt}
\renewcommand{\arraystretch}{1.12}
\begin{tabular*}{\linewidth}{@{\extracolsep{\fill}}lccccccccccc@{}}
\toprule
Manifold family & \multicolumn{4}{c}{$SO(n)$} & \multicolumn{4}{c}{$U(n)$} & \multicolumn{3}{c}{Isometric embeddings} \\
\cmidrule(lr){2-5}\cmidrule(lr){6-9}\cmidrule(lr){10-12}
Manifold & $SO(5)$ & $SO(10)$ & $SO(15)$ & $SO(32)$ & $U(5)$ & $U(10)$ & $U(15)$ & $U(32)$ & $SO(14)$ & $SO(14)$ & $SO(14)$ \\
Intrinsic dimension & 10 & 45 & 105 & 496 & 25 & 100 & 225 & 1024 & 91 & 91 & 91 \\
Ambient dimension & 25 & 100 & 225 & 1024 & 50 & 200 & 450 & 2048 & 196 & 1000 & 10000 \\
\midrule
OT-CFM & 0.545 & 1.086 & 1.444 & 2.036 & 0.805 & 1.586 & 2.037 & 2.902 & 1.296 & 1.305 & 1.365 \\
SF$^2$M & 0.562 & 1.075 & 1.457 & 2.394 & 0.822 & 1.596 & 2.054 & 3.100 & 1.304 & 1.349 & 1.392 \\
Metric FM & 0.453 & 1.015 & 1.408 & 2.146 & 0.730 & 1.532 & 2.402 & 3.040 & 1.250 & 1.246 & 1.326 \\
RFM & \underline{0.374} & \underline{0.716} & \underline{1.122} & \underline{1.632} & \underline{0.571} & \underline{1.255} & \underline{1.658} & \underline{2.731} & \underline{1.001} & \underline{0.977} & \underline{0.877} \\
RDSB & 0.635 & 1.410 & 2.053 & 4.879 & 1.425 & 2.225 & 3.102 & 4.578 & 1.725 & 2.232 & 2.849 \\
SSR-FM & \textbf{0.116} & \textbf{0.233} & \textbf{0.271} & \textbf{0.336} & \textbf{0.192} & \textbf{0.268} & \textbf{0.295} & \textbf{0.353} & \textbf{0.263} & \textbf{0.264} & \textbf{0.322} \\
\bottomrule
\end{tabular*}%
}
\end{table}

The results show that SSR-FM more closely captures the two dominant reference transport branches, whereas SF²M and RFM exhibit additional connections between components and Metric FM produces more dispersed trajectories in the MDS visualization (Figure~\ref{fig:matrix_groups}). Although RFM incorporates group geometry, its deterministic conditional paths omit the within-bridge fluctuations of the stochastic reference. SSR-FM models these fluctuations together with a geometry-dependent coupling, yielding a closer match to intermediate populations in these experiments. Table~\ref{tab:highdim_scaling} shows that the advantage persists as both intrinsic and ambient dimensions increase, with SSR-FM achieving the lowest \(W_1\) in all eleven settings and reducing error relative to RFM by 87.1\% on \(U(32)\). When we hold the intrinsic dimension of \(SO(14)\) fixed and increase its ambient dimension from 196 to 10,000, SSR-FM retains its advantage. The advantage of SSR-FM therefore persists under increases in either intrinsic or ambient dimension.

\subsection{SSR-FM preserves manifold geometry on real-world data}\label{sec:6.3}

Next, we ask whether geometry-aware interpolation remains useful for real temporal observations. NOAA ocean drifters \citep{elipot2016global} and IBTrACS cyclones \citep{knapp2010international} lie on \(S^2\), while ALA2 \citep{chodera2006longtime} and Chignolin \citep{wang2019coarse} use dihedral representations on \(T^2\) and \(T^{18}\). These tasks extend the comparison from geographic motion to periodic molecular configurations. We withhold two observation times and predict their distributions from the remaining unpaired snapshots, without supplying true trajectory correspondences. Metric FM, RFM, RDSB, and SSR-FM use the same analytic metric on each dataset.

\begin{table}[tbp]
\centering
\caption{Mean \(W_1\) and distance-to-manifold errors over held-out time points on geographic and molecular datasets (\(\downarrow\)). Geographic distances are in km; molecular distances use cosine--sine embedding units.}
\label{tab:1}
{\small
\renewcommand{\arraystretch}{1.08}
\begin{tabular*}{\linewidth}{@{\extracolsep{\fill}}lrrrrrrrr@{}}
\toprule
 & \multicolumn{2}{c}{NOAA (\(S^2\))} & \multicolumn{2}{c}{IBTrACS (\(S^2\))} & \multicolumn{2}{c}{ALA2 (\(T^2\))} & \multicolumn{2}{c}{Chignolin (\(T^{18}\))} \\
\cmidrule(lr){2-3}\cmidrule(lr){4-5}\cmidrule(lr){6-7}\cmidrule(lr){8-9}
Metric & \(W_1\downarrow\) & \(D_{\mathcal M}\downarrow\) & \(W_1\downarrow\) & \(D_{\mathcal M}\downarrow\) & \(W_1\downarrow\) & \(D_{\mathcal M}\downarrow\) & \(W_1\downarrow\) & \(D_{\mathcal M}\downarrow\) \\
\midrule
OT-CFM & 108.418 & 5.192 & 126.555 & 9.917 & 0.319 & 0.138 & \textbf{1.951} & 0.618 \\
SF²M (ODE) & 102.102 & 6.744 & \(\underline{119.842}\) & 8.273 & 0.398 & 0.077 & 2.099 & 0.765 \\
SF²M (SDE) & 102.323 & 7.801 & 125.202 & 24.965 & 0.351 & 0.074 & 2.105 & 0.763 \\
Metric FM & 112.773 & \textbf{0.000} & 126.792 & \textbf{0.000} & 0.396 & \textbf{0.000} & 2.177 & \textbf{0.000} \\
RFM & \(\underline{101.273}\) & \textbf{0.000} & 122.775 & 0.022 & 0.316 & \textbf{0.000} & 2.354 & \textbf{0.000} \\
RDSB & \(127.715\) & \(0.003\) & \(282.288\) & \(\underline{0.010}\) & \(1.262\) & \(\mathbf{0.000}\) & \(2.469\) & \(\mathbf{0.000}\) \\
\midrule
SSR-FM (ODE) & \textbf{101.228} & 0.004 & \textbf{119.722} & 0.020 & \(\underline{0.314}\) & \textbf{0.000} & 2.129 & \textbf{0.000} \\
SSR-FM (SDE) & 101.284 & 0.006 & 120.159 & \(0.011\) & \textbf{0.308} & \textbf{0.000} & \(\underline{1.985}\) & \textbf{0.000} \\
\bottomrule
\end{tabular*}%
}
\end{table}

\begin{figure}[tbp]
\centering
\includegraphics[width=0.84\linewidth,trim=44bp 18bp 44bp 0bp,clip]{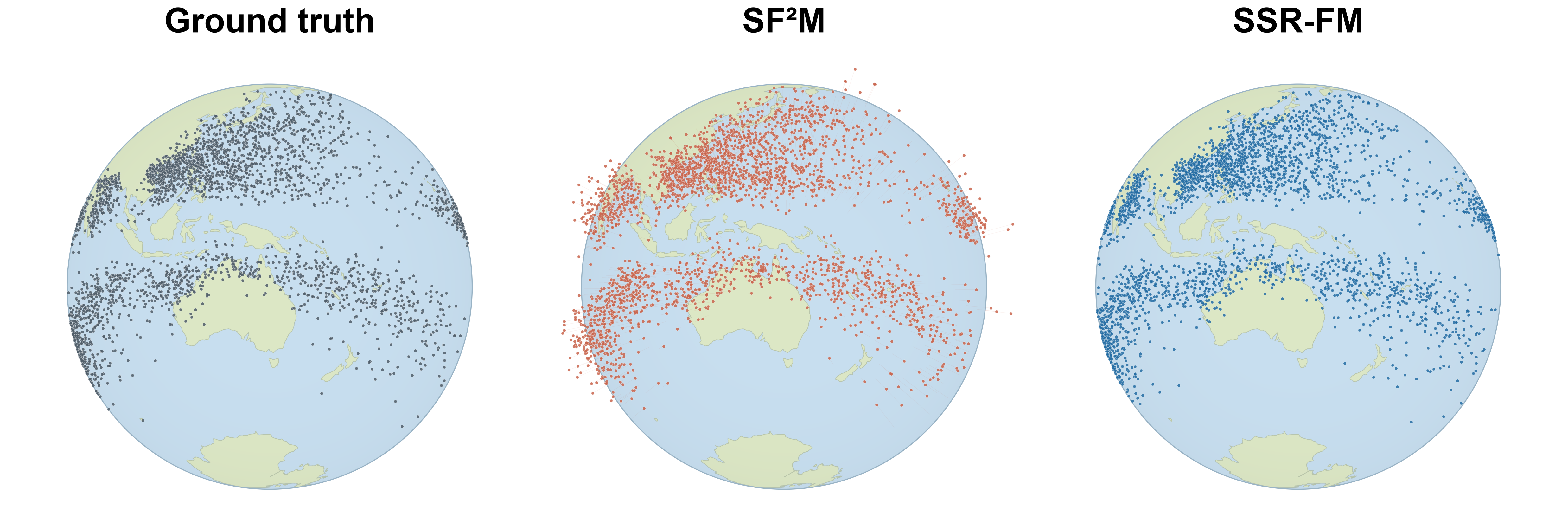}
\caption{IBTrACS at the held-out 36 h time point. Radial deviations are magnified \(10\times\) for display, not physical altitudes.}
\label{fig:1}
\end{figure}

SSR-FM achieves the lowest mean \(W_1\) on NOAA, IBTrACS, and ALA2, and the second-lowest on Chignolin (Table~\ref{tab:1}). On IBTrACS, SSR-FM achieves lower \(W_1\) and much smaller manifold error than SF²M under both ODE and SDE sampling (Figure~\ref{fig:1}). RFM also respects these manifolds, yet SSR-FM reduces Chignolin \(W_1\) from 2.354 to 1.985 with equally small manifold error. This comparison supports the value of geometry-aware endpoint coupling and stochastic bridge conditionals beyond constraining paths to the manifold. Together, the results show that SSR-FM improves the reconstructed distributions while retaining geometric fidelity.

\subsection{SSR-FM reconstructs single-cell populations with~data-estimated~geometry}\label{sec:6.4}

Finally, we consider population data whose geometry is not available analytically. We use unpaired snapshots of epithelial--mesenchymal transition \citep[EMT;][]{cook2020context}, embryoid-body differentiation \citep[EB;][]{moon2019visualizing}, and CITE-seq RNA \citep{open-problems-multimodal}, withholding one intermediate population in each task. The goal is to reconstruct the missing population from the observed snapshots. The geometry-aware methods share a LAND metric estimated from training data \citep{arvanitidis2016land}; SSR-FM uses the scalable coupling and conditional computations described in Appendix~\ref{sec:D}. This tests its applicability beyond manifolds with prescribed geometry. Results for all interior-time holdouts are reported in Appendix~\ref{sec:C.6}.

Compared with SF²M under matched sampling modes, SSR-FM achieves lower \(W_1\) on all six tasks (Table~\ref{tab:2}), supporting the use of data-estimated geometry in the reference diffusion. SSR-FM also outperforms Metric FM, which uses the shared LAND metric to shape interpolation paths. Our method additionally uses this metric to model stochastic fluctuations along its transport paths. These gains highlight the benefit of stochastic modeling under data-estimated metrics. Overall, SSR-FM obtains the best result on five tasks and is second to RFM on EB (50D), which demonstrates its advantage in single-cell population interpolation.

\begin{table}[htbp]
\centering
\caption{\(W_1\) errors for single-cell population interpolation on EMT, EB, and CITE-seq (\(\downarrow\)).}
\label{tab:2}
{\small
\renewcommand{\arraystretch}{1.08}
\begin{tabular*}{\linewidth}{@{\extracolsep{\fill}}lcccccc@{}}
\toprule
Method & \shortstack{EMT\\(10D)} & \shortstack{EB\\(10D)} & \shortstack{EB\\(20D)} & \shortstack{EB\\(50D)} & \shortstack{EB\\(100D)} & \shortstack{CITE\\(50D)} \\
\midrule
OT-CFM & \(2.1214\) & \(\underline{1.5155}\) & \(3.1147\) & \(7.1398\) & \(11.5376\) & \(6.0854\) \\
SF²M (ODE) & \(2.1136\) & \(1.5181\) & \(3.1069\) & \(6.6484\) & \(10.6704\) & \(6.0717\) \\
SF²M (SDE) & \(2.1125\) & \(1.5179\) & \(\underline{3.0958}\) & \(6.4114\) & \(\underline{10.4378}\) & \(6.1131\) \\
Metric FM & \(2.1073\) & \(1.5580\) & \(3.6554\) & \(6.7708\) & \(11.2393\) & \(6.0527\) \\
RFM & \(2.1682\) & \(1.6987\) & \(3.1890\) & \(\mathbf{6.1324}\) & \(10.4497\) & \(\underline{6.0359}\) \\
RDSB & \(2.2699\) & \(2.9997\) & \(3.6453\) & \(6.5464\) & \(10.9956\) & \(6.3635\) \\
\midrule
SSR-FM (ODE) & \(\mathbf{2.0977}\) & \(1.5174\) & \(3.0991\) & \(6.5079\) & \(10.5303\) & \(\mathbf{5.9968}\) \\
SSR-FM (SDE) & \(\underline{2.1000}\) & \(\mathbf{1.5091}\) & \(\mathbf{3.0834}\) & \(\underline{6.2795}\) & \(\mathbf{10.3301}\) & \(6.0400\) \\
\bottomrule
\end{tabular*}%
}
\end{table}

%% file: sections/07_conclusion.tex
\section{Conclusion}\label{sec:7}

We introduced SSR-FM, a simulation-free framework for learning Schrödinger bridges on Riemannian manifolds through flow and score matching. Starting from a common Riemannian Brownian reference, SSR-FM incorporates geometry into both endpoint coupling and conditional stochastic interpolation. A small-noise approximation of the Riemannian Brownian reference yields a tractable coupling cost for Sinkhorn optimization and Gaussian conditional probability paths around minimizing geodesics. These paths provide directly samplable intermediate states and tractable regression targets, avoiding diffusion-path simulation during training. Under ideal regression and regularity assumptions, the reconstructed SDE recovers the marginals of the constructed probability path. Experiments on simulated and real-world datasets demonstrate strong interpolation performance with both known metrics and metrics constructed from data, together with geometric adherence on prescribed manifolds.

\textbf{Limitations.} SSR-FM relies on a local small-noise approximation around a single minimizing geodesic, which may lose accuracy at larger noise levels or when multiple geodesics contribute to the bridge. Computing geodesics and conditional covariances also introduces preprocessing costs, particularly for high-dimensional data-estimated metrics. Extending the approximation beyond a single geodesic and reducing these computational costs are important directions for future work.

%% file: sections/ai_use_statement.tex
\section*{AI Use Statement}\label{sec:ai-use}

We used AI tools to assist with code implementation, literature searches, and identifying references relevant to the mathematical proofs. AI tools also assisted with manuscript drafting, translation, language editing, and proof checking. The authors independently reviewed all AI-assisted content and checked the proofs step by step. All final scientific and editorial decisions were made by the authors, who take full responsibility for the theory, mathematical results, and final content of this work.

%% file: sections/reproducibility_statement.tex
\section*{Reproducibility Statement}\label{sec:reproducibility}

Code, configurations, and reproduction instructions for the main experiments are available in our anonymous repository: \href{https://anonymous.4open.science/r/Simulation-Free-Schrodinger-Bridges-on-Riemannian-Manifolds-581F}{https://anonymous.4open.science/r/Simulation-Free-Schrodinger-Bridges-on-Riemannian-Manifolds-581F}. Appendix~\ref{sec:C} documents the datasets, training settings, and evaluation protocols; Appendix~\ref{sec:B} provides the mathematical derivations and proofs.

%% file: appendices/A_method_comparison.tex
\setcounter{table}{0}
\renewcommand{\thetable}{A\arabic{table}}
\renewcommand{\theHtable}{A.\arabic{table}}

\section{Comparison with Related Methods}\label{sec:A}

\begin{table}[htbp]
\centering
\begin{minipage}{0.90\linewidth}
\centering
\caption{Method comparison. Stochasticity denotes SDE dynamics; coupling denotes an endpoint law optimized through OT or SB. Geometry-aware refers to conditional dynamics.}
\label{tab:A1}
{\small
\renewcommand{\arraystretch}{1.12}
\begin{tabular}{lcccc}
\toprule
Method & Stochasticity & Coupling & Geometry-aware & \shortstack{Simulation-free\\training} \\
\midrule
OT-CFM & \xmark & \cmark & \xmark & \cmark \\
SF\(^{2}\)M & \cmark & \cmark & \xmark & \cmark \\
MFM & \xmark & \cmark & \cmark & \cmark \\
RFM & \xmark & \xmark & \cmark & \cmark \\
RDSB & \cmark & \cmark & \cmark & \xmark \\
\midrule
\rowcolor{abstractbg}\textbf{SSR-FM} & \cmark & \cmark & \cmark & \cmark \\
\bottomrule
\end{tabular}
}
\par\smallskip
{\footnotesize\raggedright
MFM denotes OT-MFM here; I-MFM uses independent pairing.
RFM is simulation-free with analytic geodesics.
SF\(^{2}\)M-Geo changes the coupling but retains Euclidean conditionals.
RDSB optimizes its coupling implicitly through IPF.
SSR-FM precomputes geometry before field training.\par}
\end{minipage}
\end{table}

\textbf{Relation with other work.} OT-CFM uses Euclidean OT and straight interpolants (\citealp{tong2024improving}), while SF²M adds Brownian conditionals and score matching (\citealp{tong2024simulation}). MFM and RFM incorporate geometry into deterministic interpolants (\citealp{kapusniak2024metric}; \citealp{chen2023flow}). RDSB combines manifold geometry and stochastic dynamics through iterative diffusion simulation (\citealp{thornton2022riemannian}). SSR-FM brings these properties together: a common Riemannian Brownian reference yields a geometric coupling and a Gaussian conditional probability path with geodesic mean and action-Hessian covariance. These supply explicit flow and score targets for simulation-free training in the regular small-noise setting of Section~\ref{sec:4}.

%% file: appendices/B_derivations.tex
\section{Mathematical Derivations and Proofs}\label{sec:B}

\subsection{Coordinate Drift of Riemannian Brownian Motion}\label{sec:B.1}

In this section, we derive the coordinate drift \(c_g\) in \eqref{eq:3.2} by matching the generator of an Itô diffusion to \(\varepsilon\Delta_g/2\).

Consider a local Itô diffusion with an unknown drift \(b\) and the prescribed covariance:

\[
\mathrm dX_t^i
=b^i(X_t)\,\mathrm dt
+\sqrt{\varepsilon}\,B_G^{ia}(X_t)\,\mathrm dW_t^a,
\qquad B_GB_G^\top=G^{-1}.
\]

Repeated indices are summed, and \(\partial_i\) denotes differentiation with respect to \(x^i\). For any smooth test function \(f\), Itô's formula gives

\[
\begin{aligned}
\mathrm df(X_t)
&=\partial_i f\,\mathrm dX_t^i
+\frac12\partial_i\partial_j f\,\mathrm d[X^i,X^j]_t\\
&=\left(b^i\partial_i f
+\frac{\varepsilon}{2}g^{ij}\partial_i\partial_j f\right)\mathrm dt
+\sqrt{\varepsilon}\,\partial_i f\,B_G^{ia}\,\mathrm dW_t^a,
\end{aligned}
\tag{B.1}\label{eq:B.1}
\]

where the coefficients and derivatives are evaluated at \(X_t\). Riemannian Brownian motion with variance rate \(\varepsilon\) has generator \(\varepsilon\Delta_g/2\) \citep{hsu2002stochastic}. Expanding the Laplace--Beltrami operator yields

\[
\begin{aligned}
\frac{\varepsilon}{2}\Delta_g f
&=\frac{\varepsilon}{2\sqrt{|G|}}
\partial_j\left(\sqrt{|G|}\,g^{ij}\partial_i f\right)\\
&=\frac{\varepsilon}{2}g^{ij}\partial_i\partial_j f
+\frac{\varepsilon}{2\sqrt{|G|}}
\partial_j\left(\sqrt{|G|}\,g^{ij}\right)\partial_i f.
\end{aligned}
\tag{B.2}\label{eq:B.2}
\]

Matching the \(\mathrm dt\) coefficient in \eqref{eq:B.1} with \eqref{eq:B.2} for every \(f\) determines

\[
b^i(x)=c_g^i(x)
=\frac{\varepsilon}{2\sqrt{|G(x)|}}
\partial_j\left(\sqrt{|G(x)|}\,g^{ij}(x)\right).
\tag{B.3}\label{eq:B.3}
\]

Therefore, the SDE in \eqref{eq:3.2} describes Riemannian Brownian motion with generator \(\varepsilon\Delta_g/2\). Since \(\Delta_g\) is intrinsic, the resulting diffusion law is independent of the choice of coordinates. Appendix~\ref{sec:B.2} derives the same drift from isotropic tangent increments followed by geodesic steps, giving an equivalent construction in the continuous-time limit.

\subsection{A Geodesic Construction of Riemannian Brownian Motion}\label{sec:B.2}

In this section, we recover the Brownian drift in Appendix~\ref{sec:B.1} from isotropic tangent increments followed by geodesic steps. Throughout, \(\varepsilon>0\) is fixed and the time-step size \(h\) tends to zero. The calculation is local, with the construction stopped at the boundary of a relatively compact coordinate neighborhood.

\textbf{Isotropic tangent increments.} At the current point \(x\), choose \(B_G(x)\) whose columns form a \(g\)-orthonormal basis of \(T_x\mathcal M\). Thus

\[
B_G(x)^\top G(x)B_G(x)=I,
\qquad B_G(x)B_G(x)^\top=G(x)^{-1}.
\]

For a time step of length \(h\), sample a fresh Brownian increment and form a tangent vector:

\[
\Delta W\sim\mathcal N(0,hI),
\qquad
\eta=\sqrt{\varepsilon}\,B_G(x)\Delta W\in T_x\mathcal M.
\tag{B.4}\label{eq:B.4}
\]

The coefficients of \(\eta\) in this orthonormal basis are independent Gaussians with variance \(\varepsilon h\). Their distribution is unchanged by an orthogonal change of basis, so the tangent increment is isotropic with respect to \(g\). In coordinates,

\[
\mathbb E[\eta^i\mid x]=0,
\qquad
\mathbb E[\eta^i\eta^j\mid x]
=\varepsilon h\,g^{ij}(x).
\tag{B.5}\label{eq:B.5}
\]

\textbf{From a geodesic step to coordinate drift.} Let \(\gamma\) be the geodesic with \(\gamma(0)=x\) and \(\dot\gamma(0)=\eta\). For a step contained in the chart, take \(x_{\mathrm{next}}=\gamma(1)\). The parameter \(s\in[0,1]\) describes this single geodesic step; the corresponding increment in stochastic time is \(h\). In local coordinates,

\[
\ddot\gamma^i(s)
=-\Gamma^i_{jk}(\gamma(s))\dot\gamma^j(s)\dot\gamma^k(s),
\qquad
\Gamma^i_{jk}
=\frac12g^{i\ell}
\left(\partial_jG_{\ell k}+\partial_kG_{\ell j}-\partial_\ell G_{jk}\right).
\]

Expanding the endpoint in the small initial tangent vector \(\eta\) gives

\[
\begin{aligned}
\Delta X^i
:=x_{\mathrm{next}}^i-x^i
&=\dot\gamma^i(0)+\frac12\ddot\gamma^i(0)
+O(\|\eta\|_{g(x)}^3)\\
&=\eta^i-\frac12\Gamma^i_{jk}(x)\eta^j\eta^k
+O(\|\eta\|_{g(x)}^3).
\end{aligned}
\tag{B.6}\label{eq:B.6}
\]

This is the standard second-order expansion of a geodesic step \citep{schwarz2025efficient}. The remainder is uniform on compact subsets of the chart. After localization, \(\mathbb E[\|\eta\|_{g(x)}^3\mid x]=O(h^{3/2})\), so \eqref{eq:B.5}--\eqref{eq:B.6} imply

\[
\begin{aligned}
\mathbb E[\Delta X^i\mid x]
&=-\frac{\varepsilon h}{2}\,g^{jk}(x)\Gamma^i_{jk}(x)
+O(h^{3/2}),\\
\mathbb E[\Delta X^i\Delta X^j\mid x]
&=\varepsilon h\,g^{ij}(x)+O(h^{3/2}).
\end{aligned}
\tag{B.7}\label{eq:B.7}
\]

Dividing by \(h\) and taking \(h\to0\) yields covariance rate \(\varepsilon G^{-1}\) and coordinate drift

\[
c_g^i(x)=-\frac{\varepsilon}{2}\,g^{jk}(x)\Gamma^i_{jk}(x).
\tag{B.8}\label{eq:B.8}
\]

Thus the quadratic term of the geodesic expansion determines the coordinate drift of otherwise centered tangent increments.

\textbf{Equivalence to the Itô form.} To compare \eqref{eq:B.8} with \eqref{eq:B.3}, use the inverse-matrix and determinant identities

\[
\partial_jg^{ij}
=-g^{i\ell}g^{jk}\partial_jG_{\ell k},
\qquad
\partial_\ell\log|G|
=g^{jk}\partial_\ell G_{jk}.
\tag{B.9}\label{eq:B.9}
\]

Expanding the Christoffel symbols and combining the first two terms by symmetry gives

\[
\begin{aligned}
-g^{jk}\Gamma^i_{jk}
&=-g^{i\ell}g^{jk}\partial_jG_{\ell k}
+\frac12g^{i\ell}g^{jk}\partial_\ell G_{jk}\\
&=\partial_jg^{ij}
+\frac12g^{ij}\partial_j\log|G|\\
&=\frac1{\sqrt{|G|}}\partial_j\left(\sqrt{|G|}\,g^{ij}\right).
\end{aligned}
\tag{B.10}\label{eq:B.10}
\]

Multiplying by \(\varepsilon/2\) recovers precisely the drift in \eqref{eq:B.3}. Moreover, Taylor expansion of any smooth test function \(f\) and the moments in \eqref{eq:B.7} give

\[
\lim_{h\downarrow0}
\frac{\mathbb E[f(x_{\mathrm{next}})\mid x]-f(x)}{h}
=c_g^i(x)\partial_i f(x)
+\frac{\varepsilon}{2}g^{ij}(x)\partial_i\partial_j f(x)
=\frac{\varepsilon}{2}\Delta_g f(x).
\tag{B.11}\label{eq:B.11}
\]

The geodesic construction therefore has the same limiting generator as the Itô formulation in Appendix~\ref{sec:B.1}. With the same initial distribution, both descriptions identify the same Brownian diffusion up to chart exit. The Brownian limit of geodesic random walks is classical \citep{jorgensen1975central}. More recently, \citet{schwarz2025efficient} establish convergence on compact manifolds for bounded isotropic steps combined with second-order retractions.
\subsection{Static Schrödinger Problem and Entropic Transport}\label{sec:B.3}

In this section, we prove Propositions~\ref{prop:3.2} and~\ref{prop:3.3} by reducing the path-space Schrödinger problem to an endpoint coupling and expressing its objective as entropic transport.

\textbf{Path-space KL decomposition.} For a path \(X=(X_t)_{t\in[0,1]}\), write \(z=(X_0,X_1)\). Conditional factorization gives

\[
\log\frac{\mathrm dP}{\mathrm dQ^g}(X)
=\log\frac{\mathrm d\pi}{\mathrm dQ^g_{01}}(z)
+\log\frac{\mathrm dP^z}{\mathrm dQ^{g,z}}(X).
\tag{B.12}\label{eq:B.12}
\]

Taking expectation under \(P\) yields \eqref{eq:3.4}. The conditional KL term is nonnegative and vanishes when \(P^z=Q^{g,z}\) for \(\pi\)-almost every \(z\). Conversely, any coupling \(\pi\) with \(\mathrm{KL}(\pi\|Q^g_{01})<\infty\) defines a mixture \(P=\int Q^{g,z}\,\pi(\mathrm dz)\) satisfying \(P_{01}=\pi\) and \(\mathrm{KL}(P\|Q^g)=\mathrm{KL}(\pi\|Q^g_{01})\). Minimizing over \(\pi\in\Pi(p_0,p_1)\) proves \eqref{eq:3.5}.

\textbf{Entropic transport objective.} Write \(p_1(x_1)\) for the target density with respect to \(\mu_g\). From the transition-density definition in Section~\ref{sec:3.2} and \(Q^g_0=p_0\), the density ratio satisfies

\[
\log\frac{\mathrm d\pi}{\mathrm dQ^g_{01}}(x_0,x_1)
=\log\frac{\mathrm d\pi}{\mathrm d(p_0\otimes p_1)}(x_0,x_1)
+\log p_1(x_1)-\log k_\varepsilon^g(x_0,x_1).
\tag{B.13}\label{eq:B.13}
\]

Assuming the terms are integrable, integrating against \(\pi\) and using its fixed target marginal gives

\[
\begin{aligned}
\varepsilon\,\mathrm{KL}(\pi\|Q^g_{01})
={}&\int_{\mathcal M\times\mathcal M}
c_\varepsilon(x_0,x_1)\,\pi(\mathrm dx_0,\mathrm dx_1)\\
&+\varepsilon\,\mathrm{KL}(\pi\|p_0\otimes p_1)\\
&+\varepsilon\int_{\mathcal M}
p_1(x_1)\log p_1(x_1)\,\mathrm d\mu_g(x_1).
\end{aligned}
\tag{B.14}\label{eq:B.14}
\]

The last term depends only on \(p_1\), so removing it does not change the minimizing coupling. Since \(\varepsilon>0\), \eqref{eq:3.5} and \eqref{eq:3.6} have the same minimizers.
\subsection{Small-Noise Transition Density and Transport Cost}\label{sec:B.4}

In this section, we derive the small-noise transition density in Theorem~\ref{thm:4.1} and the corresponding transport cost in Proposition~\ref{prop:4.2}.

Let \((\mathcal M,g)\) be a smooth, complete Riemannian manifold without boundary, with a non-explosive Brownian reference. We consider endpoint pairs \((x_0,x_1)\) joined by a unique minimizing geodesic with non-conjugate endpoints, so the differential of the exponential map at its initial tangent vector is invertible. The estimates below are uniform on compact subsets of this regular-pair region, with \(t\) bounded away from zero.

We obtain the action and prefactor from the Fokker--Planck equation for the scalar transition density relative to \(\mu_g\). The short-time expansion for \(L=-\Delta_g\) at time \(\varepsilon t/2\) provides uniform estimates for the remainders and their derivatives \citep{ludewig2019strong}.

\textbf{Action from the density equation.} Fix \(x_0\) and write \(\rho_t(y)=k_{\varepsilon t}^g(x_0,y)\). Relative to \(\mu_g\), Appendix~\ref{sec:B.1} gives

\[
\partial_t\rho_t=\frac{\varepsilon}{2}\Delta_g\rho_t,
\qquad
\nabla_g f=G^{-1}\nabla_y f,
\quad
\operatorname{div}_g V=\frac1{\sqrt{|G|}}\partial_i(\sqrt{|G|}V^i),
\quad
\Delta_g f=\operatorname{div}_g(\nabla_g f).
\tag{B.15}\label{eq:B.15}
\]

For \(I_\varepsilon=-\varepsilon\log\rho_t\), the chain and product rules give

\[
\begin{aligned}
\partial_t\rho_t&=-\frac{\rho_t}{\varepsilon}\partial_tI_\varepsilon,\\
\Delta_g\rho_t
&=\frac{\rho_t}{\varepsilon^2}\|\nabla_gI_\varepsilon\|_g^2
-\frac{\rho_t}{\varepsilon}\Delta_gI_\varepsilon,
\end{aligned}
\qquad
\partial_tI_\varepsilon+\frac12\|\nabla_gI_\varepsilon\|_g^2
=\frac{\varepsilon}{2}\Delta_gI_\varepsilon.
\tag{B.16}\label{eq:B.16}
\]

The last identity is exact. For a curve on the unit interval, write its metric energy and Brownian action as

\[
E_g(\gamma)=\int_0^1\dot\gamma_s^\top G(\gamma_s)\dot\gamma_s\,\mathrm ds,
\qquad S_g(\gamma)=\tfrac12E_g(\gamma).
\]

The small-noise leading term is the least action over duration \(t\):

\[
I(t,x_0,y)
=\inf_{\gamma(0)=x_0,\,\gamma(t)=y}
\frac12\int_0^t\|\dot\gamma(s)\|_g^2\,\mathrm ds
=\frac{d_g(x_0,y)^2}{2t}
=\frac{e(x_0,y)}{t}.
\tag{B.17}\label{eq:B.17}
\]

Indeed, Cauchy--Schwarz bounds the action below by the squared curve length divided by \(2t\), and a constant-speed minimizing geodesic attains this bound. On the regular region, \(I\) solves \(\partial_tI+\|\nabla_gI\|_g^2/2=0\). The cited short-time estimates give \(\partial_tI_\varepsilon\to-e/t^2\), \(\nabla_gI_\varepsilon\to\nabla_ge/t\), and a uniform bound on \(\Delta_gI_\varepsilon\). Thus the right-hand side of \eqref{eq:B.16} tends to zero; the two left-hand terms cancel in the limit. This identifies the exponential rate, but not a multiplicative prefactor. Appendix~\ref{sec:B.9} relates this minimum-action rate to large-deviation concentration; the prefactor requires the finer expansion below.

\textbf{Geometric prefactor.} Set

\[
F_t(y)=(2\pi\varepsilon t)^{-d/2}
\exp\!\left[-\frac{e(x_0,y)}{\varepsilon t}\right],
\qquad A_t(y)=\rho_t(y)/F_t(y).
\tag{B.18}\label{eq:B.18}
\]

Write \(e=e(x_0,y)\). Since \(\|\nabla_ge\|_g^2=2e\), direct differentiation yields

\[
\begin{aligned}
\frac{\partial_tF_t}{F_t}&=\frac{e}{\varepsilon t^2}-\frac{d}{2t},\\
\nabla_gF_t&=-\frac{F_t}{\varepsilon t}\nabla_ge,\\
\frac{\Delta_gF_t}{F_t}
&=\frac{2e}{\varepsilon^2t^2}-\frac{\Delta_ge}{\varepsilon t}.
\end{aligned}
\tag{B.19}\label{eq:B.19}
\]

Using \(\Delta_g(FA)=A\Delta_gF+2\langle\nabla_gF,\nabla_gA\rangle_g+F\Delta_gA\), the two sides of \eqref{eq:B.15}, divided by \(F_t\), are

\[
\begin{aligned}
\frac{\partial_t(F_tA_t)}{F_t}
&=\left(\frac{e}{\varepsilon t^2}-\frac{d}{2t}\right)A_t+\partial_tA_t,\\
\frac{\varepsilon}{2F_t}\Delta_g(F_tA_t)
&=\left(\frac{e}{\varepsilon t^2}-\frac{\Delta_ge}{2t}\right)A_t
-\frac1t\langle\nabla_ge,\nabla_gA_t\rangle_g
+\frac{\varepsilon}{2}\Delta_gA_t.
\end{aligned}
\tag{B.20}\label{eq:B.20}
\]

Equating these expressions and cancelling the common \(eA_t/(\varepsilon t^2)\) term gives

\[
t\partial_tA_t+\langle\nabla_ge,\nabla_gA_t\rangle_g
+\frac12(\Delta_ge-d)A_t
=\frac{\varepsilon t}{2}\Delta_gA_t.
\tag{B.21}\label{eq:B.21}
\]

The short-time expansion has \(A_t=a_0+O(\varepsilon t)\), with \(a_0\) independent of \(t\), and controls the derivatives in \eqref{eq:B.21}. Its leading equation is therefore

\[
\langle\nabla_ge,\nabla_ga_0\rangle_g
+\frac12(\Delta_ge-d)a_0=0.
\tag{B.22}\label{eq:B.22}
\]

To define \(J\), fix \(x_0\) and express tangent vectors in a \(g(x_0)\)-orthonormal basis of \(T_{x_0}\mathcal M\). Write \(y=\operatorname{Exp}_{x_0}(\eta)\), where \(\eta\in\mathbb R^d\) contains the coefficients of the initial tangent vector and \(y\) is the endpoint of its geodesic at parameter one. In the local coordinates used for \(G(y)\), the volume Jacobian and change-of-variables formula are

\[
\begin{aligned}
J(x_0,y)
&:=\sqrt{|G(y)|}\,
\left|\det\!\left(\frac{\partial y}{\partial\eta}\right)\right|,\\
\mathrm d\mu_g(y)&=J(x_0,y)\,\mathrm d\eta.
\end{aligned}
\]

The derivative is taken with \(x_0\) fixed, and \(\mathrm d\eta\) is Euclidean volume in the orthonormal tangent coordinates. Setting \(y=x_1\) gives \(J(x_0,x_1)\) in \eqref{eq:4.1}.

In these normal coordinates, the volume density is \(J\), \(e=|\eta|^2/2\), and the components of \(\nabla_ge\) are \(\eta^i\) by the first variation of geodesic energy. Consequently,

\[
\Delta_ge=\frac1J\sum_i\frac{\partial(J\eta^i)}{\partial\eta^i}
=d+\sum_i\eta^i\frac{\partial\log J}{\partial\eta^i},
\qquad
\langle\nabla_ge,\nabla_ga_0\rangle_g
=\sum_i\eta^i\frac{\partial a_0}{\partial\eta^i}.
\tag{B.23}\label{eq:B.23}
\]

Equation \eqref{eq:B.22} becomes \(\sum_i\eta^i\partial_{\eta^i}(a_0\sqrt J)=0\), so \(a_0\sqrt J\) is constant along each radial geodesic. Local unit-mass normalization gives \(a_0(x_0,x_0)=1\), and \(J(x_0,x_0)=1\); hence \(a_0=J^{-1/2}\) \citep{ludewig2018heat}.

Substituting this coefficient and setting \(t=1\) gives \eqref{eq:4.1}, proving Theorem~\ref{thm:4.1}. Taking \(-\varepsilon\log\) and using \(\log(1+O(\varepsilon))=O(\varepsilon)\) gives \eqref{eq:4.2}, proving Proposition~\ref{prop:4.2}. The resulting \(O(\varepsilon^2)\) statement concerns the cost after removal of its common constant; it is not a bound on the coupling error. The regular-branch assumptions exclude conjugate and cut-locus configurations.

\subsection{Solving Schrödinger Bridges on Manifolds via Sinkhorn}\label{sec:B.5}

In this section, we derive the discrete entropic transport formulation and Sinkhorn updates used to compute the approximate endpoint coupling \(\widehat\pi\).

Let \(C_{ij}=\widehat c_\varepsilon(x_i,y_j)\) be finite. With positive probability weights \(a,b\), the discrete counterpart of \eqref{eq:3.6} is

\[
\begin{aligned}
\widehat\pi=\arg\min_{\pi_{ij}\ge0}\quad
&\sum_{i,j}\pi_{ij}C_{ij}
+\varepsilon\sum_{i,j}\pi_{ij}\log\frac{\pi_{ij}}{a_ib_j},\\
\text{subject to}\quad
&\sum_j\pi_{ij}=a_i,\qquad \sum_i\pi_{ij}=b_j.
\end{aligned}
\tag{B.24}\label{eq:B.24}
\]

Strict convexity of the entropy gives a unique minimizing plan. Writing \(f_i,g_j\) for the marginal-constraint multipliers, stationarity at its positive entries gives

\[
C_{ij}+\varepsilon\left(\log\frac{\pi_{ij}}{a_ib_j}+1\right)+f_i+g_j=0.
\tag{B.25}\label{eq:B.25}
\]

The factors depending only on \(i\) or \(j\), including \(a_i,b_j\), can be absorbed into positive scalings, giving \(\widehat\pi_{ij}=\alpha_iK_{ij}\beta_j\) with \(K_{ij}=e^{-C_{ij}/\varepsilon}\). Enforcing the two marginals alternately gives

\[
\alpha_i\leftarrow\frac{a_i}{\sum_jK_{ij}\beta_j},
\qquad
\beta_j\leftarrow\frac{b_j}{\sum_iK_{ij}\alpha_i}.
\tag{B.26}\label{eq:B.26}
\]

These are the standard Sinkhorn updates. For small \(\varepsilon\), they are evaluated in the log domain with log-sum-exp. A common scalar factor in \(K\) is absorbed by the scalings and leaves \(\widehat\pi\) unchanged, justifying removal of the constant in \eqref{eq:4.2}. The plan is fixed after convergence to the prescribed marginal tolerance.
\subsection{Gaussian Conditional Probability Path}\label{sec:B.6}

In this section, we prove Proposition~\ref{prop:4.3} by expanding the Brownian bridge density around its minimizing geodesic. The quadratic term determines the local Gaussian covariance.

\textbf{Density and coordinates.} The Markov property gives the joint conditional density of \(X_t=x\) and \(X_1=x_1\), given \(X_0=x_0\), as the product of the two transition densities. Dividing by the density of \(X_1=x_1\) gives the exact density ratio in Section~\ref{sec:4.2}. Multiplication by \(\sqrt{|G(x)|}\) converts this density from Riemannian volume to coordinate Lebesgue measure.

For each pair \(z\), fix a time-independent regular chart covering its minimizing geodesic. To define the full Gaussian sampler, take its coordinate image to be \(\mathbb R^d\) and map coordinate samples back through the inverse chart. Density extensions and boundary behavior are required to satisfy the assumptions in Appendix~\ref{sec:B.8}. The finite-noise Gaussian depends on this chart choice; replacing it by a truncated Gaussian or an exponential-map pushforward changes its density and targets.

Applying the two transition-density expansions locally around \(\gamma_t\) gives, up to factors independent of \(x\),

\[
\begin{aligned}
p_t^{g,\mathrm dx}(x\mid z)
\propto{}&\frac{\sqrt{|G(x)|}}{\sqrt{J(x_0,x)J(x,x_1)}}\\
&\times\exp\!\left[-\frac1\varepsilon
\left(\frac{e(x_0,x)}t+\frac{e(x,x_1)}{1-t}-e(x_0,x_1)\right)\right]
\{1+O(\varepsilon)\}.
\end{aligned}
\tag{B.27}\label{eq:B.27}
\]

\textbf{Expansion at the geodesic.} Let \(d_0=d_g(x_0,x)\) and \(d_1=d_g(x,x_1)\). The weighted Cauchy--Schwarz inequality and the triangle inequality imply

\[
\frac{e(x_0,x)}t+\frac{e(x,x_1)}{1-t}
=\frac12\left(\frac{d_0^2}{t}+\frac{d_1^2}{1-t}\right)
\ge\frac12(d_0+d_1)^2
\ge e(x_0,x_1).
\tag{B.28}\label{eq:B.28}
\]

Equality holds at \(x=\gamma_t\), where \(d_0=t\,d_g(x_0,x_1)\) and \(d_1=(1-t)d_g(x_0,x_1)\). Uniqueness of the minimizing geodesic makes this the unique minimizer.

The first derivative also vanishes directly by the first variation of action. Reparameterize the two geodesic segments to unit time: \(\gamma^L(s)=\gamma(ts)\) and \(\gamma^R(s)=\gamma(t+(1-t)s)\). Their velocities at the joining point are \(t\dot\gamma_t\) and \((1-t)\dot\gamma_t\). The coordinate derivatives of \(e\) with respect to the final and initial positions therefore give

\[
\begin{aligned}
\left.\nabla_x e(x_0,x)\right|_{x=\gamma_t}
&=t\,G(\gamma_t)\dot\gamma_t,\\
\left.\nabla_x e(x,x_1)\right|_{x=\gamma_t}
&=-(1-t)\,G(\gamma_t)\dot\gamma_t.
\end{aligned}
\tag{B.29}\label{eq:B.29}
\]

Division by the respective durations cancels the two momenta, for any \(t\in(0,1)\). Writing \(\delta x=x-\gamma_t\), Taylor expansion gives

\[
\frac{e(x_0,x)}t+\frac{e(x,x_1)}{1-t}-e(x_0,x_1)
=\frac12\delta x^\top H_t\delta x+O(\|\delta x\|^3).
\tag{B.30}\label{eq:B.30}
\]

The second variation of action is positive on nonzero variations with fixed initial and final positions along a non-conjugate minimizing geodesic. Its restriction to variations determined by the intermediate position is \(H_t\), so \(H_t\succ0\).

\textbf{Normalization.} Retaining the quadratic term in \eqref{eq:B.30} and replacing the smooth prefactor in \eqref{eq:B.27} by its value at \(\gamma_t\) gives a constant times \(\exp[-\delta x^\top H_t\delta x/(2\varepsilon)]\). The constant disappears on normalization, yielding

\[
\widehat p_t^{\mathrm dx}(x\mid z)
=\frac{\sqrt{\det H_t}}{(2\pi\varepsilon)^{d/2}}
\exp\!\left[-\frac{(x-\gamma_t)^\top H_t(x-\gamma_t)}{2\varepsilon}\right].
\tag{B.31}\label{eq:B.31}
\]

The change of variable \(\xi=\varepsilon^{-1/2}H_t^{1/2}(x-\gamma_t)\) gives \eqref{eq:4.5}, with covariance \(\varepsilon\Sigma_t=\varepsilon H_t^{-1}\). These are exact moments of the chosen Gaussian, not exact finite-noise moments of the Brownian bridge.

\textbf{Small-noise convergence.} Under the assumptions in Appendix~\ref{sec:B.4}, the Brownian generator \(\Delta_g/2\) is in symmetric divergence form, and completeness makes the unique minimizing geodesic strongly minimal. The centered, rescaled bridge is therefore tight and converges weakly to a Gaussian limit \citep{bailleul2021small}. A smooth extension of the coordinates outside a neighborhood of the geodesic does not change this limit, since the bridge concentrates on that neighborhood. Appendix~\ref{sec:B.9} explains why this concentration is compatible with retaining nonzero conditional fluctuations at positive noise.

For a fixed \(t\in(0,1)\), write \(x=\gamma_t+\sqrt{\varepsilon}\,y\). The expansion \eqref{eq:B.30} makes the exponent in \eqref{eq:B.27} equal to \(-\tfrac12y^\top H_ty+O(\sqrt{\varepsilon}\,\|y\|^3)\), uniformly on bounded sets of \(y\), while the smooth prefactor converges to its value at \(\gamma_t\). Together with tightness, this identifies the normalized limiting density as \(\sqrt{\det H_t}(2\pi)^{-d/2}\exp(-y^\top H_ty/2)\). Thus the limiting covariance is \(H_t^{-1}=\Sigma_t\), proving Proposition~\ref{prop:4.3}. This fixed-time fluctuation limit does not assert that the finite-noise bridge is exactly Gaussian or provide a global KL error bound.

\subsection{Conditional Flow and Score Targets}\label{sec:B.7}

In this section, we derive the conditional flow and Riemannian score in \eqref{eq:4.6}--\eqref{eq:4.7} from the Gaussian conditional probability path.

Fix \(z\) and an interior interval \([a,b]\) on which \(\gamma_t\) and \(\Sigma_t\succ0\) are continuously differentiable. Write \(\delta x=x-\gamma_t\) and suppress \(z\) in the density. Differentiating the Gaussian log density at fixed \(x\) gives

\[
\begin{aligned}
\partial_t\log\widehat p_t^{\mathrm dx}
={}&-\frac12\operatorname{tr}(\Sigma_t^{-1}\dot\Sigma_t)
+\frac1\varepsilon\dot\gamma_t^\top\Sigma_t^{-1}\delta x\\
&+\frac1{2\varepsilon}\delta x^\top\Sigma_t^{-1}\dot\Sigma_t\Sigma_t^{-1}\delta x.
\end{aligned}
\tag{B.32}\label{eq:B.32}
\]

The spatial derivatives are \(\nabla_x\widehat p_t^{\mathrm dx}=-\varepsilon^{-1}\widehat p_t^{\mathrm dx}\Sigma_t^{-1}\delta x\) and

\[
\nabla_x^2\widehat p_t^{\mathrm dx}
=\widehat p_t^{\mathrm dx}\left[
\varepsilon^{-2}\Sigma_t^{-1}\delta x\delta x^\top\Sigma_t^{-1}
-\varepsilon^{-1}\Sigma_t^{-1}\right].
\]

Multiplying \eqref{eq:B.32} by \(\widehat p_t^{\mathrm dx}\) and using these identities yields

\[
\begin{aligned}
\partial_t\widehat p_t^{\mathrm dx}
&=-\dot\gamma_t^\top\nabla_x\widehat p_t^{\mathrm dx}
+\frac{\varepsilon}{2}\operatorname{tr}(\dot\Sigma_t\nabla_x^2\widehat p_t^{\mathrm dx})\\
&=-\operatorname{div}_x\!\left(
\widehat p_t^{\mathrm dx}\dot\gamma_t
-\frac{\varepsilon}{2}\dot\Sigma_t\nabla_x\widehat p_t^{\mathrm dx}
\right).
\end{aligned}
\tag{B.33}\label{eq:B.33}
\]

Identifying the probability current in parentheses with \(\widehat p_t^{\mathrm dx}u_t^\circ\) gives \eqref{eq:4.6}. Since the chart and metric do not vary with time,

\[
\begin{aligned}
\partial_t\widehat p_t^{\mathrm dx}
+\operatorname{div}_x(\widehat p_t^{\mathrm dx}u_t^\circ)
=\sqrt{|G|}\left[
\partial_t\widehat p_t+\operatorname{div}_g(\widehat p_tu_t^\circ)
\right]=0.
\end{aligned}
\tag{B.34}\label{eq:B.34}
\]

Thus the same vector field generates the conditional density relative to \(\mu_g\). This is a valid choice of flow, not a uniqueness claim. No commutation of \(\Sigma_t\) and \(\dot\Sigma_t\) is needed. In particular, this field need not equal the derivative of the symmetric-square-root sampler with a fixed noise realization.

For the score, \(\widehat p_t=\widehat p_t^{\mathrm dx}/\sqrt{|G|}\) and \eqref{eq:B.31} imply

\[
\nabla_x\log\widehat p_t(x\mid z)
=-\varepsilon^{-1}\Sigma_t^{-1}(x-\gamma_t)
-\tfrac12\nabla_x\log|G(x)|.
\tag{B.35}\label{eq:B.35}
\]

Multiplying by \(G^{-1}(x)\) gives \eqref{eq:4.7}. The volume correction remains because the density used for sampling is a coordinate density. For computation, \(\dot\Sigma_t=-\Sigma_t\dot H_t\Sigma_t\), obtained by differentiating \(\Sigma_tH_t=I\). If pairs use different charts, conditional targets are converted to the same tangent representation before regression.

\subsection{Conditional Regression and SDE Marginals}\label{sec:B.8}

In this section, we prove the matching equivalence in Theorem~\ref{thm:4.4} and the SDE marginal recovery result below. We follow the conditional-expectation argument of Flow Matching \citep{lipman2023flow}, its Riemannian formulation \citep{chen2023flow}, and the joint flow/score extension \citep{tong2024simulation}.

\begin{theorem}[Conditional regression and SDE marginals]\label{thm:B.1}

Fix a closed interval \([a,b]\subset(0,1)\) and use the same training-time law for the conditional and marginal objectives. Let \(G\), \(\widehat\pi\), the conditional path, and the positive weight \(\lambda\) be independent of \(\theta\), and define the mixture density

\[
\widehat p_t(x)=\int\widehat p_t(x\mid z)\,\widehat\pi(\mathrm dz).
\tag{B.36}\label{eq:B.36}
\]

Assume the following regularity conditions: spatial and temporal differentiation commute with integration against \(\widehat\pi\); the targets and model outputs have finite metric second moments under the training law, with the stated score weight; and parameter differentiation commutes with expectation. Then the conditional and marginal objectives differ by a \(\theta\)-independent constant and have identical gradients.

If, in addition, the training-time law has positive density on \([a,b]\), the model class can represent both conditional means, and the population minimum is attained with continuous representatives of the optimal fields, minimizing \eqref{eq:4.8} gives

\[
\begin{aligned}
v_{\theta^\star}(t,x)
&=\mathbb E[u_t^\circ(x\mid Z)\mid t,X_t=x],\\
s_{\theta^\star}(t,x)
&=\nabla_g\log\widehat p_t(x),\\
\partial_t\widehat p_t
+\operatorname{div}_g(\widehat p_t v_{\theta^\star})&=0.
\end{aligned}
\tag{B.37}\label{eq:B.37}
\]

If the reconstructed SDE is non-explosive and its Fokker--Planck initial-value problem is unique in the considered probability class, with boundary flux or decay conditions permitting integration by parts, then \eqref{eq:5.1}, initialized with \(\widehat p_a\), has density \(\widehat p_t\) on \([a,b]\). If the fields and SDE extend to \(t=0,1\) as specified below, it transports \(p_0\) to \(p_1\). The conclusion concerns the one-time marginals of the constructed probability path, not equality with the exact Brownian SB path law.

\end{theorem}

\textbf{Matching equivalence and conditional regression.} The conditional law of \(Z\), given \(t\) and \(X_t=x\), is

\[
\mathbb P(Z\in\mathrm dz\mid t,X_t=x)
=\frac{\widehat p_t(x\mid z)}{\widehat p_t(x)}\,\widehat\pi(\mathrm dz),
\qquad \widehat p_t(x)>0.
\tag{B.38}\label{eq:B.38}
\]

For any vector target \(U\) with conditional mean \(m=\mathbb E[U\mid t,X_t=x]\), the positive-definite matrix \(G(x)\) is fixed under this conditional expectation. Hence

\[
\mathbb E[\|w-U\|_{g(x)}^2\mid t,X_t=x]
=\|w-m\|_{g(x)}^2
+\mathbb E[\|U-m\|_{g(x)}^2\mid t,X_t=x].
\tag{B.39}\label{eq:B.39}
\]

The second term does not depend on \(w\). The conditional mean of the flow target is \(u_t^\circ(x)\) as defined in Theorem~\ref{thm:4.4}. For the score target,

\[
\begin{aligned}
\widehat p_t(x)\mathbb E[\nabla_g\log\widehat p_t(x\mid Z)\mid t,X_t=x]
&=\int\widehat p_t(x\mid z)
\nabla_g\log\widehat p_t(x\mid z)\,\widehat\pi(\mathrm dz)\\
&=\nabla_g\int\widehat p_t(x\mid z)\,\widehat\pi(\mathrm dz)
=\nabla_g\widehat p_t(x).
\end{aligned}
\tag{B.40}\label{eq:B.40}
\]

Thus its conditional mean is \(\nabla_g\log\widehat p_t\). Under the additional representability assumption, \eqref{eq:B.39} identifies the population minimizers as \(v_{\theta^\star}=u_t^\circ\) and \(s_{\theta^\star}=\nabla_g\log\widehat p_t\). Integrating the conditional continuity equation against \(\widehat\pi\) also gives

\[
\partial_t\widehat p_t
=-\operatorname{div}_g\!\left(
\int\widehat p_t(x\mid z)u_t^\circ(x\mid z)\,\widehat\pi(\mathrm dz)
\right)
=-\operatorname{div}_g(\widehat p_tv_{\theta^\star}).
\tag{B.41}\label{eq:B.41}
\]

Applying \eqref{eq:B.39} to both targets and averaging over \((t,X_t)\) gives \(\mathcal L_{\text{SSR-FM}}=\mathcal L_{\mathrm{marg}}+C\), where

\[
\begin{aligned}
C=\mathbb E\bigl[&\|u_t^\circ(X_t\mid Z)-u_t^\circ(X_t)\|_{g(X_t)}^2\\
&+\lambda(t)^2\|\nabla_g\log\widehat p_t(X_t\mid Z)-\nabla_g\log\widehat p_t(X_t)\|_{g(X_t)}^2\bigr].
\end{aligned}
\]

This nonnegative constant is independent of \(\theta\). Differentiating the loss identity gives the gradient equality in \eqref{eq:4.10}, proving Theorem~\ref{thm:4.4}. These identities hold for every admissible \(\theta\) and do not require the networks to attain the population optimum. The metric changes the squared norm but not the argument, because \(G(X_t)\) is fixed when conditioning on \((t,X_t)\). For the full training-time law, the same weighted integrability is required near \(t=0,1\), where bridge targets may be singular.

\textbf{SDE reconstruction.} Denote the actual density of \eqref{eq:5.1} at the population optimum by \(\rho_t\). The reference terms \(c_g\) and \(B_G\) contribute \(\varepsilon\Delta_g/2\), so

\[
\partial_t\rho_t
=-\operatorname{div}_g\!\left[
\rho_t\left(v_{\theta^\star}+\frac{\varepsilon}{2}s_{\theta^\star}\right)
\right]+\frac{\varepsilon}{2}\Delta_g\rho_t.
\tag{B.42}\label{eq:B.42}
\]

Substituting \(\rho_t=\widehat p_t\) and \(s_{\theta^\star}=\nabla_g\log\widehat p_t\) gives

\[
\begin{aligned}
&-\operatorname{div}_g(\widehat p_tv_{\theta^\star})
-\frac{\varepsilon}{2}\operatorname{div}_g(\widehat p_t\nabla_g\log\widehat p_t)
+\frac{\varepsilon}{2}\Delta_g\widehat p_t\\
&\qquad=-\operatorname{div}_g(\widehat p_tv_{\theta^\star})
=\partial_t\widehat p_t.
\end{aligned}
\tag{B.43}\label{eq:B.43}
\]

Here \(\widehat p_t\nabla_g\log\widehat p_t=\nabla_g\widehat p_t\) cancels the score and diffusion terms. With \(\rho_a=\widehat p_a\), uniqueness of the initial-value problem gives \(\rho_t=\widehat p_t\) on \([a,b]\).

\textbf{Initial and final marginals.} On the regular branch, \(\gamma_t\to x_0\) and \(\Sigma_t=tG(x_0)^{-1}+O(t^2)\) as \(t\downarrow0\); the analogous relation holds at \(x_1\) as \(t\uparrow1\). The Gaussian conditionals therefore converge weakly to the corresponding point masses. Since \(\widehat\pi\) has marginals \(p_0,p_1\), their mixture converges to \(p_0,p_1\). To identify the SDE initialized at \(p_0\) on the full interval, the ideal fields must extend to the open interval with these limiting marginals, and the SDE and its weak Fokker--Planck problem must be well posed with initial law \(p_0\). Training restricted to \([\delta,1-\delta]\) alone does not establish this extension.

\subsection{Large Deviations and Stochastic Fluctuations}\label{sec:B.9}

In this section, we explain how large-deviation concentration and local Gaussian fluctuations describe the small-noise construction in Sections~\ref{sec:4.1}--\ref{sec:4.2}. The limit \(\varepsilon\downarrow0\) identifies the fluctuation scale; it does not prescribe setting \(\varepsilon=0\) in Algorithm 1.

\textbf{Concentration and the action cost.} For a precise path-space statement, consider a compact, connected, smooth Riemannian manifold without boundary. Write \(Q_\varepsilon^{g,z}\) for the bridge of the Brownian reference with generator \(\varepsilon\Delta_g/2\), conditioned on endpoints \(z=(x_0,x_1)\). This family satisfies a large-deviation principle at speed \(1/\varepsilon\), with good rate function

\[
I_z(\omega)
=\frac12\int_0^1\|\dot\omega_t\|_{g(\omega_t)}^2\,\mathrm dt-e(x_0,x_1)
=S_g(\omega)-e(x_0,x_1),
\tag{B.44}\label{eq:B.44}
\]

for absolutely continuous paths with the prescribed endpoints and finite action, and \(I_z=+\infty\) otherwise (\citealp{inahama2024large}, Theorem 2.1, specialized to the Riemannian case and our noise convention). If the minimizing geodesic \(\gamma\) is unique, it is the unique zero of \(I_z\). Every closed set of paths separated from \(\gamma\) in the uniform topology then has strictly positive minimum rate and exponentially small bridge probability as \(\varepsilon\downarrow0\).

The corresponding logarithmic heat-kernel asymptotic gives \(-\varepsilon\log k_\varepsilon^g(x_0,x_1)\to e(x_0,x_1)\) (\citealp{varadhan1967behavior}), explaining the leading action cost in Proposition~\ref{prop:4.2}. Large deviations alone do not determine the factor \(J^{-1/2}\): the volume correction \(\tfrac{\varepsilon}{2}\log J\) follows from the finer heat-kernel expansion in Appendix~\ref{sec:B.4}.

\textbf{Fluctuations around the geodesic.} Concentration on a fixed spatial scale is compatible with nontrivial fluctuations on the smaller \(\sqrt{\varepsilon}\) scale. Under the unique, non-conjugate minimizing-geodesic assumptions of Appendix~\ref{sec:B.4}, the fluctuation theorem of \citet{bailleul2021small} gives, for a fixed \(t\in(0,1)\) and in the time-independent local coordinates used in Appendix~\ref{sec:B.6},

\[
\begin{aligned}
X_t^\varepsilon&\xrightarrow{\mathbb P}\gamma_t(z),\\
\frac{X_t^\varepsilon-\gamma_t(z)}{\sqrt{\varepsilon}}
&\xrightarrow{\mathrm d}\mathcal N(0,\Sigma_t(z)),
\qquad \Sigma_t(z)=H_t(z)^{-1}.
\end{aligned}
\tag{B.45}\label{eq:B.45}
\]

Here \(X_t^\varepsilon\) is distributed according to the exact reference bridge marginal. The second limit requires the local second-order analysis in Appendix~\ref{sec:B.6}, not merely the large-deviation principle. For each fixed positive \(\varepsilon\), the sampler \eqref{eq:4.5} retains the corresponding Gaussian spread, with covariance \(\varepsilon\Sigma_t(z)\). Replacing it by \(\gamma_t(z)\) alone keeps the leading location but removes this conditional spread. This concentration concerns a fixed endpoint pair; mixing over endpoint pairs need not collapse the population distribution to a point.

\textbf{Positive noise in SSR-FM.} Algorithm 1 uses a fixed positive \(\varepsilon\) in both the coupling and the conditional sampler. Small noise makes the local expansion informative while preserving its leading stochastic fluctuations. Reducing \(\varepsilon\) changes the Brownian reference and hence the target Schrödinger bridge; it is not only a numerical-accuracy adjustment, nor does the analysis require an annealing schedule toward zero. The role of randomness here is to represent conditional spread. Under suitable well-posedness conditions, a probability-flow ODE can also reproduce the resulting one-time marginals through the continuity equation in Appendix~\ref{sec:B.8}. A quantitative finite-noise approximation bound requires estimates beyond this large-deviation interpretation.

%% file: appendices/C_experimental_results.tex
\setcounter{table}{0}
\renewcommand{\thetable}{C\arabic{table}}
\renewcommand{\theHtable}{C.\arabic{table}}
\setcounter{figure}{0}
\renewcommand{\thefigure}{C\arabic{figure}}
\renewcommand{\theHfigure}{C.\arabic{figure}}

\section{Additional Experimental Results}\label{sec:C}

This appendix describes the datasets and comparison methods, followed by additional results in the same order as Sections~\ref{sec:6.1}--\ref{sec:6.4}.

\subsection{Datasets}\label{sec:C.1}

Table~\ref{tab:C_datasets} summarizes the data sources used in Sections~\ref{sec:6.1}--\ref{sec:6.4}, their geometric representations, and the held-out times. The experiments cover simulated distributions on curved surfaces and matrix groups, observations with known spherical or periodic geometry, and single-cell populations whose metric is estimated from data.

\textbf{Simulated data.} The two tasks use a saddle-shaped surface with curled sides (the rolled saddle) and a helicoid, each supporting a spiral source and an S-shaped target in \(\mathbb R^3\). Training receives 256 samples from each endpoint distribution. An independently computed finite-volume Brownian-SB solution on the surface patch provides the unobserved midpoint distribution. This numerical reference makes it possible to evaluate interpolation between the observed endpoints; it is not an exact bridge on the complete surface.

\textbf{Matrix groups.} Section~\ref{sec:6.2} uses 4,096 observations per endpoint, with 2,048 observations from each mixture component. For \(n\in\{5,10,15,32\}\), each endpoint is a balanced two-component mixture generated by

\[
X_i=C_{i,K_i}\exp\!\left(\frac{0.1}{\sqrt d}\sum_{\ell=1}^d\xi_{i\ell}E_\ell\right),
\qquad i\in\{0,1\},
\]

where \(C_{i,k}\) are fixed group elements, \(K_i\) is uniform on \(\{1,2\}\), and \(\xi_i\sim\mathcal N(0,I_d)\). The matrices \(E_\ell\) form an orthonormal basis of the full skew-symmetric or skew-Hermitian Lie algebra, so the perturbations explore all \(d\) tangent directions. The two endpoint populations are sampled independently. The \(SO(n)\) centers repeat fixed \(3\times3\) rotation blocks, with an identity block for the remaining coordinates. The \(U(n)\) centers are unitary conjugates of these blocks multiplied by fixed scalar phases. The Lie-algebra basis is orthonormal under \(\tfrac12\operatorname{tr}(A^\top B)\) for \(SO(n)\) and \(\operatorname{Re}\operatorname{tr}(A^*B)\) for \(U(n)\). Inputs are \(\operatorname{vec}(R-I_n)/\sqrt2\) for \(SO(n)\) and the concatenated real and imaginary entries of \(U-I_n\) for \(U(n)\).

To vary ambient dimension while preserving intrinsic geometry, we map the \(SO(14)\) inputs into \(D\in\{196,1000,10000\}\) real coordinates using a dense \(D\times196\) matrix with orthonormal columns, obtained by QR decomposition of a Gaussian matrix. This preserves pairwise Euclidean distances and the induced Riemannian metric. All methods receive the resulting \(D\)-dimensional inputs. The three embeddings reuse the same underlying endpoint observations and numerical reference.

\textbf{NOAA.} The Global Drifter Program provides observations of drifting buoys used to study ocean surface circulation \citep{elipot2016global,elipot2022hourly}. We use its quality-controlled hourly positions, accessed through \href{https://erddap.aoml.noaa.gov/gdp/erddap/tabledap/drifter_hourly_qc.html}{NOAA's AOML ERDDAP service}. Latitude and longitude are mapped to the unit sphere, giving a three-dimensional representation with a prescribed spherical metric.

\textbf{IBTrACS.} The International Best Track Archive for Climate Stewardship combines tropical-cyclone track records from multiple agencies \citep{knapp2010international}. We use the since-1980 subset of version 4r01 \citep{gahtan2024ibtracs}. Cyclone-center positions are represented on the unit sphere, with the six ocean-basin groups retained as separate conditions.

\textbf{ALA2 and Chignolin.} These datasets contain molecular-dynamics trajectories describing changes in molecular conformation. ALA2 uses alanine-dipeptide shooting trajectories from the \href{https://simtk.org/frs/?group_id=298}{SimTK release} \citep{chodera2006longtime}, while Chignolin uses the \href{https://doi.org/10.6084/m9.figshare.13858898}{released simulation coordinates} \citep{wang2019coarse}. The representations contain two and 18 dihedral angles, respectively. Mapping each angle to its cosine and sine gives \(T^2\subset\mathbb R^4\) and \(T^{18}\subset\mathbb R^{36}\). These flat-torus metrics describe angular geometry, not the full molecular kinetic metric.

\textbf{EMT.} The epithelial--mesenchymal transition data contain gene-expression snapshots collected during a change in cell phenotype \citep{cook2020context}. The released representation used here contains 3,133 cells at four snapshot labels, with each cell represented by a 10-dimensional embedding.

\textbf{EB.} The embryoid-body data capture gene-expression changes during differentiation \citep{moon2019visualizing}. The released dataset contains 16,819 cells at five snapshot labels. We use its PCA representations in 10, 20, 50, and 100 dimensions to evaluate interpolation across different representation sizes.

\textbf{CITE-seq.} We use the RNA component of the released CITE-seq data from the Open Problems Multimodal Single-Cell Integration benchmark \citep{open-problems-multimodal}. The input contains 31,240 cells at four snapshot labels, represented in 50 dimensions. Protein measurements are not included in this comparison.

\textbf{Data splits.} Each geographic or molecular dataset is represented at nine times, with indices 2 and 6 jointly withheld. Snapshots are independently permuted, so the models do not receive trajectory correspondences. For single-cell data, each interior snapshot is withheld in turn, and time inputs are normalized ordinal labels. Standardization, LAND estimation, and coupling construction use only the training cells of each fold. The released low-dimensional embeddings are reused across folds; their original dimensionality reduction is not refitted after withholding a snapshot.

\begin{table}[htbp]
\centering
\caption{Datasets in the order of the main experiments. Counts are training support points per endpoint for the synthetic surface and matrix-group tasks, observations per reporting time for the geographic and molecular tasks, and total cells for the single-cell tasks. Single-cell \(t_i\) are ordinal snapshot labels.}
\label{tab:C_datasets}
{\small
\renewcommand{\arraystretch}{1.08}
\begin{tabular*}{\linewidth}{@{\extracolsep{\fill}}llcc@{}}
\toprule
Dataset & Geometry / representation & Sample count & Held-out times \\
\midrule
Rolled saddle & Surface in \(\mathbb R^3\) & 256 / endpoint & \(t=0.5\) \\
Helicoid & Surface in \(\mathbb R^3\) & 256 / endpoint & \(t=0.5\) \\
Matrix groups & \(SO(n)\), \(U(n)\), embeddings & 4,096 / endpoint & \(t=0.25,0.5,0.75\) \\
NOAA & \(S^2\subset\mathbb R^3\) & 3,837 / time & 6, 18 days \\
IBTrACS & \(S^2\subset\mathbb R^3\) & 4,398 / time & 12, 36 h \\
ALA2 & \(T^2\subset\mathbb R^4\) & 5,367 / time & 25, 75 ps \\
Chignolin & \(T^{18}\subset\mathbb R^{36}\) & 3,720 / time & 12.5, 37.5 ns \\
EMT & 10D, estimated LAND & 3,133 total & \(t_1,t_2\) \\
EB & 10/20/50/100D, estimated LAND & 16,819 total & \(t_1,t_2,t_3\) \\
CITE-seq & 50D, estimated LAND & 31,240 total & \(t_1,t_2\) \\
\bottomrule
\end{tabular*}%
}
\end{table}

\subsection{Baseline Methods and Evaluation Metrics}\label{sec:C.2}

The comparison includes optimal-transport-based flow matching, geometry-aware flow matching, and simulation-based Schrödinger bridge methods.

\textbf{OT-CFM.} Optimal transport conditional flow matching learns a vector field from straight-line interpolations between OT-coupled samples \citep{tong2024improving}. We include it as an OT-based deterministic baseline for distribution interpolation.

\textbf{SF²M.} Simulation-free score and flow matching combines an entropic transport coupling with conditional flow and score regression \citep{tong2024simulation}. We implement its original Brownian-bridge formulation for the present benchmarks. On \(\mathcal M=\mathbb R^d\) with \(G(x)=I\), SSR-FM has \(J=1\) and \(c_g=0\), giving

\[
\begin{aligned}
\widehat c_\varepsilon(x_0,x_1)&=\tfrac12\|x_1-x_0\|_2^2,
&\gamma_t(z)&=(1-t)x_0+tx_1,\\
\Sigma_t(z)&=t(1-t)I,
&\widehat p_t(x\mid z)&=\mathcal N(x;\gamma_t(z),\varepsilon t(1-t)I).
\end{aligned}
\tag{C.1}\label{eq:C.1}
\]

The heat-kernel and conditional Gaussian expressions are exact in this case. With the same Brownian variance \(\varepsilon\) and regression weights, the coupling, flow and score targets, and training objective reduce exactly to those of Brownian-reference SF²M.

\textbf{Metric FM.} Metric flow matching learns approximate geodesic interpolants by minimizing energy under a Riemannian metric, then trains a transport field along these paths \citep{kapusniak2024metric}. It provides a geometry-aware ODE baseline, particularly relevant when the metric is estimated from data. We use the official model and training objectives with OT pairing. On the simulated surfaces, MFM receives the same prescribed metric as SSR-FM, avoiding an additional source of error from metric estimation in this comparison. For the matrix groups and the geographic and molecular datasets, we adapt Metric FM to use the same analytic metric as SSR-FM (see Appendix~\ref{sec:C.8} for a comparison with the original Metric FM formulation using LAND).

\textbf{RFM.} Riemannian flow matching constructs conditional vector fields that respect a given manifold geometry \citep{chen2023flow}. Its ODE evolution is deterministic given an initial sample. With the same metric, endpoint coupling, and constant-speed geodesics, removing conditional fluctuations from SSR-FM gives \(X_t=\gamma_t(z)\) and \(u_t^\circ(X_t\mid z)=\dot\gamma_t(z)\); omitting score matching then recovers the geodesic RFM objective for that coupling. SSR-FM extends this deterministic construction by deriving the coupling and geometry-dependent conditional covariance from a common Riemannian Brownian reference through small-noise approximations. Joint flow and score matching then enables stochastic interpolation with the prescribed diffusion geometry while retaining simulation-free training.

\textbf{RDSB.} Riemannian diffusion Schrödinger bridges learn forward and backward diffusions using simulated paths \citep{thornton2022riemannian}. This baseline addresses manifold-SB learning through iterative simulation, providing a comparison with the simulation-free training strategy. We reproduce RDSB following the algorithm in the original paper. We fit independent forward and backward fields for each pair of neighbouring training snapshots, using 10 simulation steps, two IPF rounds, and approximately 50,000 total updates per complete setting, shared across intervals and directions. We schedule five training seeds (0--4) for each setting and select the trained model for each direction using fixed validation simulations based only on training snapshots; the helicoid failure is reported in Appendix~\ref{sec:C.3}.

\textbf{Evaluation.} We evaluate distribution matching using the 1-Wasserstein distance \(W_1\) and, for datasets with a known manifold, geometric consistency using the mean distance to that manifold. At each evaluation time \(t\), let \(\widehat p_t=n^{-1}\sum_{i=1}^n\delta_{\widehat x_i}\) and \(p_t^{\mathrm{data}}=m^{-1}\sum_{j=1}^m\delta_{y_j}\) denote the empirical predicted and observed distributions. Their distributional error is

\[
W_1(\widehat p_t,p_t^{\mathrm{data}})
=\min_{P\in\Pi(a,b)}\sum_{i=1}^n\sum_{j=1}^mP_{ij}\|\widehat x_i-y_j\|_2,
\qquad a_i=\frac1n,\quad b_j=\frac1m,
\tag{C.2}\label{eq:C.2}
\]

where \(\Pi(a,b)=\{P\geq0:P\mathbf1_m=a,\ P^\top\mathbf1_n=b\}\). Each sample has uniform mass within its distribution, and the optimization finds a coupling without requiring paired trajectories. We solve this unregularized OT problem on the full predicted and observed populations for the real-data experiments. In the curved-surface experiments, we generate 2,560 trajectories per trained model and report the mean and sample standard deviation of \(W_1\) over five evaluations, each using 512 generated samples and 512 reference samples. We use the Hungarian algorithm to solve each equal-size assignment problem, with the same reference samples across methods.

For the matrix-group experiments, we compare 16,384 generated samples with 16,384 reference samples at each hidden time. The main comparison reports SDE samples for SF²M and SSR-FM; OT-CFM, Metric FM, and RFM use their deterministic flows. The reference is computed independently of the conditional Gaussian training targets using a numerical regular-branch compact heat-kernel bridge approximation, omitting nonzero winding terms. The native Brownian variance is \(\varepsilon=0.15/d\); SF²M uses \(0.15/D\), matching the total instantaneous noise trace. The common evaluator uses stabilized Sinkhorn with linear Euclidean ground cost, regularization 0.01, at most 5,000 iterations, and tolerance \(10^{-9}\). We report its transport-cost term, excluding the entropy term, averaged over \(t=0.25,0.5,0.75\) from one training run. Predictions are evaluated in the full representation, including any off-manifold residuals; the MDS display is not used for evaluation. The trajectory figure shows 64 paths per panel, with nearest-manifold positions placed in a fixed reference-only geodesic MDS frame for each dataset.

For NOAA and IBTrACS, the Euclidean distance between unit-sphere coordinates is multiplied by the Earth radius \(R=6371.0088\) km, so the reported \(W_1\) uses chord distances in kilometers. For ALA2 and Chignolin, distances are computed in the full cosine--sine representation. Single-cell distances use the released embedding after standardization fitted on training snapshots. Where a dataset has multiple conditions, OT is solved separately within each condition before averaging the errors.

The empirical mean distance to the manifold is

\[
D_{\mathcal M}(\widehat p_t)
=\frac1n\sum_{i=1}^n\operatorname{dist}_2(\widehat x_i,\mathcal M),
\qquad
\operatorname{dist}_2(x,\mathcal M)=\inf_{y\in\mathcal M}\|x-y\|_2.
\tag{C.3}\label{eq:C.3}
\]

For the unit sphere and the product of \(d\) unit circles, respectively,

\[
\operatorname{dist}_2(x,S^2)=\bigl|\|x\|_2-1\bigr|,
\qquad
\operatorname{dist}_2(x,T^d)=\left[\sum_{\ell=1}^d\bigl(\|x^{(\ell)}\|_2-1\bigr)^2\right]^{1/2},
\tag{C.4}\label{eq:C.4}
\]

where \(x^{(\ell)}\in\mathbb R^2\) is the coordinate pair for the \(\ell\)th angle. Spherical distances are again multiplied by \(R\); the torus distance is not divided by \(\sqrt d\). For the simulated data, the closest-point distance is computed numerically from the surface parameterization. Lower values indicate better preservation of the prescribed geometry. Predictions at all times are obtained by evolving the initial population continuously, without restarting from the observed intermediate snapshots.

\subsection{Synthetic Interpolation on Curved Surfaces}\label{sec:C.3}

\begingroup
\textbf{Manifold geometry.} We consider two surfaces embedded in \(\mathbb R^3\), a rolled saddle and a helicoid, parameterized by

\[
F_{\mathrm{sad}}(u,v)=
\begin{pmatrix}
u\\
\alpha v\bigl[1-0.6(v/1.25)^2\bigr]\\
0.3u^2-0.06u-0.7v^2
\end{pmatrix},
\qquad
F_{\mathrm{hel}}(r,\varphi)=
\begin{pmatrix}
r\cos\varphi\\
r\sin\varphi\\
0.5\varphi
\end{pmatrix},
\tag{C.5}\label{eq:C.5}
\]

where \(\alpha\simeq2.01246\). The cubic transverse coordinate curls the sides of the saddle. On the helicoid, \(r\) is a signed radius and \(\varphi\) is an unwrapped angle, so successive turns have different heights. Both tasks use the metric induced by their embedding:

\[
G_{\mathrm{sad}}=(D F_{\mathrm{sad}})^\top D F_{\mathrm{sad}},
\qquad
G_{\mathrm{hel}}(r,\varphi)=
\begin{pmatrix}1&0\\0&r^2+0.25\end{pmatrix}.
\tag{C.6}\label{eq:C.6}
\]

The Brownian reference has generator \(\varepsilon\Delta_g/2\), with \(\varepsilon=0.1\). Figure~\ref{fig:saddle_midpoint} shows the rolled-saddle experiment; Figure~\ref{fig:C1} provides the complementary helicoid visualization.

\textbf{Data and training setting.} Each surface supports a noisy spiral source distribution \(p_0\) and an S-shaped target distribution \(p_1\). All methods receive the same 256 independently sampled observations from each endpoint, with uniform empirical weights and no trajectory correspondences. Only \(t=0\) and \(t=1\) are observed. An independent finite-volume solution of the Brownian Schrödinger bridge provides the numerical reference at \(t=0.25,0.5,0.75\); these reference distributions are used only for evaluation, not for training or model selection.

The flow-matching fields are trained for 20,000 updates with batch size 512, sampling endpoint pairs with replacement from the fixed training observations. Training times are drawn uniformly from \([0.02,0.98]\). Flow and score networks have three hidden layers of width 128. Field training uses AdamW with learning rate \(10^{-3}\), weight decay \(10^{-5}\), gradient clipping at 10, and an exponential moving average with decay 0.999. We use training seed 0 and the final trained model.

OT-CFM and SF²M are trained in the ambient space \(\mathbb R^3\) with exact squared-distance OT and Brownian-reference Sinkhorn couplings, respectively. Metric FM uses the official two-stage GeoPath--flow implementation in surface coordinates with exact OT pairing and the prescribed metric; its GeoPath network receives 20,000 additional Adam updates, and its conditional noise parameter is \(\sigma=0.1\). RFM uses independent endpoint pairs and numerically computed geodesics under the same metric. For SSR-FM, we precompute action-minimizing paths and full action Hessians for all \(256^2\) endpoint pairs using 32 time intervals. SF²M and SSR-FM both use \(\varepsilon=0.1\). RDSB uses the pairwise IPF recipe in Appendix~\ref{sec:C.2}, with 50,000 updates per seed divided equally among four directional stages.

\textbf{Sampling.} OT-CFM, Metric FM, and RFM use ODE sampling with Heun's method; SF²M, RDSB, and SSR-FM use SDE sampling with Euler--Maruyama. All samplers use 640 steps over \([0,1]\) and the same 2,560 initial evaluation particles, separate from the training observations. We evaluate the saved trajectories at \(t=0.25,0.5,0.75\), reporting five evaluations of 512 generated and 512 reference samples at each time, as described in Appendix~\ref{sec:C.2}.

\begin{figure}[htbp]
\centering
\includegraphics[width=0.72\linewidth]{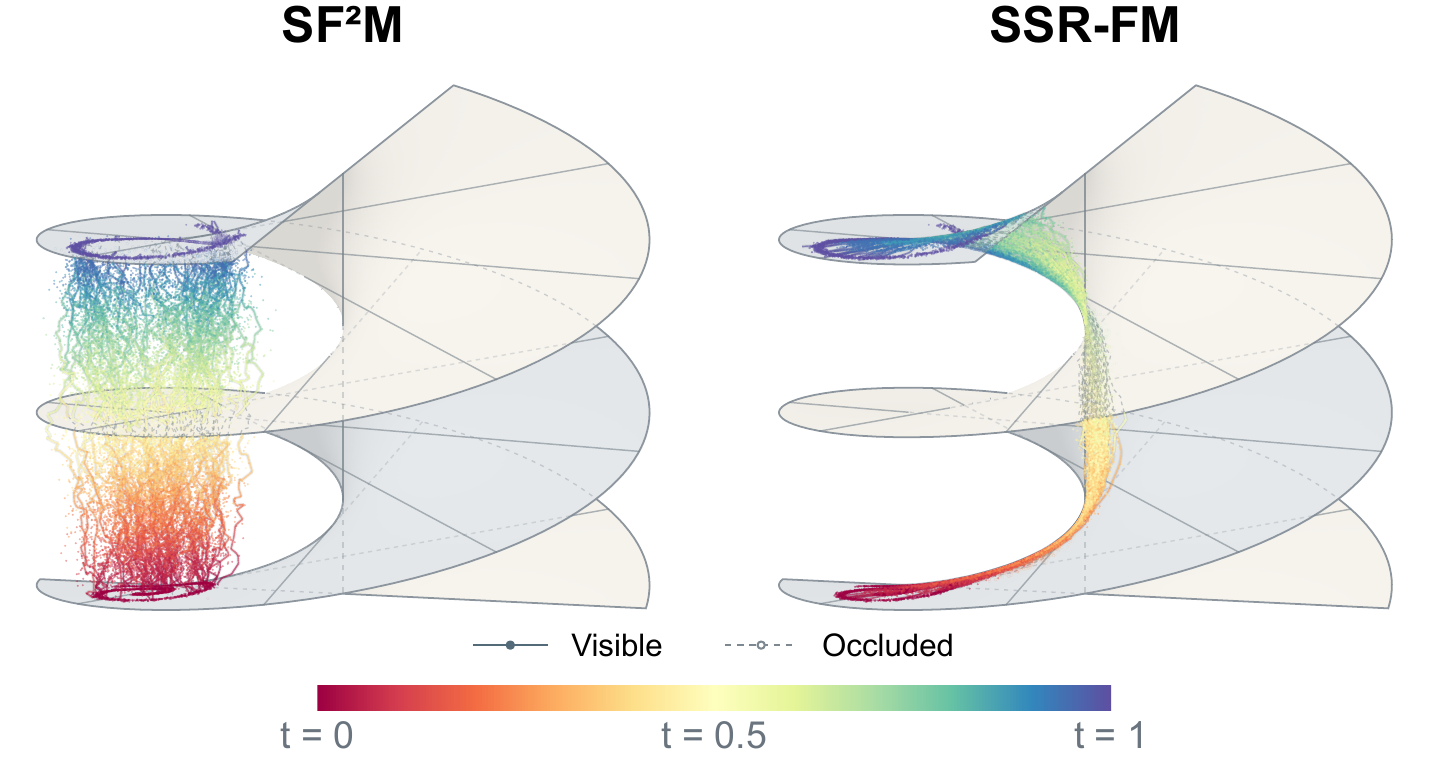}
\caption{Endpoint-only interpolation on the helicoid. SF²M (left) produces off-surface intermediate states, whereas SSR-FM (right) follows the surface. Colors indicate time. Lines connect saved reporting nodes and are not exact continuous Brownian trajectories. Endpoint clouds depict the prescribed source and target distributions, not the learned endpoint fit.}
\label{fig:C1}
\end{figure}

\textbf{Results.} Tables~\ref{tab:C_saddle_timepoints} and~\ref{tab:C_helicoid_timepoints} report \(W_1\) and \(D_{\mathcal M}\) at three unobserved times on each surface. SSR-FM achieves the lowest \(W_1\) in all six dataset--time settings, while retaining near-zero distance to the surface. For RDSB, we first average the five evaluations within each trained model, then report the mean and sample standard deviation across training seeds. For the other methods, the standard deviations describe evaluation-sample variation for a fixed model trained with seed 0. Rankings use unrounded \(W_1\) means; manifold-distance ties use the displayed precision.

\begin{table}[htbp]
\centering
\caption{Rolled-saddle interpolation at three unobserved times. Mean \(\pm\) sample SD. RDSB: five training seeds (0--4). Other methods: five evaluations of one model trained with seed 0 (512 samples per distribution per evaluation). Lower is better. Bold and underlining mark the best and second-best means; tied zeros are bold only.}
\label{tab:C_saddle_timepoints}
{\footnotesize
\setlength{\tabcolsep}{4pt}
\renewcommand{\arraystretch}{1.1}
\begin{tabular*}{\linewidth}{@{\extracolsep{\fill}}lcccccc@{}}
\toprule
 & \multicolumn{2}{c}{\(t=0.25\)} & \multicolumn{2}{c}{\(t=0.5\)} & \multicolumn{2}{c}{\(t=0.75\)} \\
\cmidrule(lr){2-3}\cmidrule(lr){4-5}\cmidrule(lr){6-7}
Metric & \(W_1\) & \(D_{\mathcal M}\) & \(W_1\) & \(D_{\mathcal M}\) & \(W_1\) & \(D_{\mathcal M}\) \\
\midrule
OT-CFM & \(0.500\,{\scriptstyle\pm 0.013}\) & \(0.421\,{\scriptstyle\pm 0.002}\) & \(0.704\,{\scriptstyle\pm 0.009}\) & \(0.680\,{\scriptstyle\pm 0.004}\) & \(0.519\,{\scriptstyle\pm 0.015}\) & \(0.477\,{\scriptstyle\pm 0.003}\) \\
SF²M & \(0.499\,{\scriptstyle\pm 0.011}\) & \(0.427\,{\scriptstyle\pm 0.008}\) & \(0.698\,{\scriptstyle\pm 0.015}\) & \(0.679\,{\scriptstyle\pm 0.016}\) & \(0.521\,{\scriptstyle\pm 0.021}\) & \(0.478\,{\scriptstyle\pm 0.008}\) \\
Metric FM & \(\underline{0.124\,{\scriptstyle\pm 0.022}}\) & \(\boldsymbol{0.000\,{\scriptstyle\pm 0.000}}\) & \(\underline{0.136\,{\scriptstyle\pm 0.026}}\) & \(\boldsymbol{0.000\,{\scriptstyle\pm 0.000}}\) & \(0.148\,{\scriptstyle\pm 0.033}\) & \(\boldsymbol{0.000\,{\scriptstyle\pm 0.000}}\) \\
RFM & \(0.169\,{\scriptstyle\pm 0.003}\) & \(\boldsymbol{0.000\,{\scriptstyle\pm 0.000}}\) & \(0.173\,{\scriptstyle\pm 0.013}\) & \(\boldsymbol{0.000\,{\scriptstyle\pm 0.000}}\) & \(\underline{0.143\,{\scriptstyle\pm 0.028}}\) & \(\boldsymbol{0.000\,{\scriptstyle\pm 0.000}}\) \\
RDSB & \(0.539\,{\scriptstyle\pm 0.142}\) & \(\boldsymbol{0.000\,{\scriptstyle\pm 0.000}}\) & \(0.778\,{\scriptstyle\pm 0.281}\) & \(\boldsymbol{0.000\,{\scriptstyle\pm 0.000}}\) & \(0.897\,{\scriptstyle\pm 0.346}\) & \(0.001\,{\scriptstyle\pm 0.002}\) \\
SSR-FM & \(\boldsymbol{0.097\,{\scriptstyle\pm 0.019}}\) & \(\boldsymbol{0.000\,{\scriptstyle\pm 0.000}}\) & \(\boldsymbol{0.109\,{\scriptstyle\pm 0.022}}\) & \(\boldsymbol{0.000\,{\scriptstyle\pm 0.000}}\) & \(\boldsymbol{0.118\,{\scriptstyle\pm 0.022}}\) & \(\boldsymbol{0.000\,{\scriptstyle\pm 0.000}}\) \\
\bottomrule
\end{tabular*}%
}
\end{table}

On the rolled saddle, SSR-FM reduces \(W_1\) relative to the strongest baseline by 22.2\%, 19.7\%, and 17.7\% at \(t=0.25,0.5,0.75\), respectively. Metric FM and RFM also remain on the surface, but their larger \(W_1\) values show that geometric adherence alone is insufficient to recover the intermediate distributions. OT-CFM and SF²M have both larger distributional errors and substantial off-surface displacement at all three times.

\begin{table}[htbp]
\centering
\caption{Helicoid interpolation at three unobserved times. Mean \(\pm\) sample SD. RDSB: four successful training seeds (0--3) out of five attempted; seed 4 failed. Other methods: five evaluations of one model trained with seed 0 (512 samples per distribution per evaluation). Lower is better. Bold and underlining mark the best and second-best means; tied zeros are bold only.}
\label{tab:C_helicoid_timepoints}
{\footnotesize
\setlength{\tabcolsep}{4pt}
\renewcommand{\arraystretch}{1.1}
\begin{tabular*}{\linewidth}{@{\extracolsep{\fill}}lcccccc@{}}
\toprule
 & \multicolumn{2}{c}{\(t=0.25\)} & \multicolumn{2}{c}{\(t=0.5\)} & \multicolumn{2}{c}{\(t=0.75\)} \\
\cmidrule(lr){2-3}\cmidrule(lr){4-5}\cmidrule(lr){6-7}
Metric & \(W_1\) & \(D_{\mathcal M}\) & \(W_1\) & \(D_{\mathcal M}\) & \(W_1\) & \(D_{\mathcal M}\) \\
\midrule
OT-CFM & \(1.598\,{\scriptstyle\pm 0.011}\) & \(0.751\,{\scriptstyle\pm 0.000}\) & \(2.002\,{\scriptstyle\pm 0.012}\) & \(0.008\,{\scriptstyle\pm 0.000}\) & \(1.636\,{\scriptstyle\pm 0.027}\) & \(0.751\,{\scriptstyle\pm 0.001}\) \\
SF²M & \(1.599\,{\scriptstyle\pm 0.014}\) & \(0.649\,{\scriptstyle\pm 0.004}\) & \(1.993\,{\scriptstyle\pm 0.016}\) & \(0.129\,{\scriptstyle\pm 0.004}\) & \(1.637\,{\scriptstyle\pm 0.025}\) & \(0.647\,{\scriptstyle\pm 0.002}\) \\
Metric FM & \(0.181\,{\scriptstyle\pm 0.011}\) & \(\boldsymbol{0.000\,{\scriptstyle\pm 0.000}}\) & \(0.111\,{\scriptstyle\pm 0.006}\) & \(\boldsymbol{0.000\,{\scriptstyle\pm 0.000}}\) & \(0.209\,{\scriptstyle\pm 0.019}\) & \(\boldsymbol{0.000\,{\scriptstyle\pm 0.000}}\) \\
RFM & \(\underline{0.146\,{\scriptstyle\pm 0.009}}\) & \(\boldsymbol{0.000\,{\scriptstyle\pm 0.000}}\) & \(\underline{0.091\,{\scriptstyle\pm 0.013}}\) & \(\boldsymbol{0.000\,{\scriptstyle\pm 0.000}}\) & \(\underline{0.209\,{\scriptstyle\pm 0.017}}\) & \(\boldsymbol{0.000\,{\scriptstyle\pm 0.000}}\) \\
RDSB & \(1.009\,{\scriptstyle\pm 0.188}\) & \(0.001\,{\scriptstyle\pm 0.002}\) & \(1.541\,{\scriptstyle\pm 0.199}\) & \(0.007\,{\scriptstyle\pm 0.011}\) & \(2.231\,{\scriptstyle\pm 0.343}\) & \(0.005\,{\scriptstyle\pm 0.011}\) \\
SSR-FM & \(\boldsymbol{0.120\,{\scriptstyle\pm 0.012}}\) & \(\boldsymbol{0.000\,{\scriptstyle\pm 0.000}}\) & \(\boldsymbol{0.060\,{\scriptstyle\pm 0.015}}\) & \(\boldsymbol{0.000\,{\scriptstyle\pm 0.000}}\) & \(\boldsymbol{0.184\,{\scriptstyle\pm 0.028}}\) & \(\boldsymbol{0.000\,{\scriptstyle\pm 0.000}}\) \\
\bottomrule
\end{tabular*}%
}
\end{table}

On the helicoid, SSR-FM improves on RFM, the strongest baseline at each time, by 17.7\%, 34.7\%, and 12.1\%, respectively. The time-resolved geometric errors also clarify the visualization in Figure~\ref{fig:C1}: OT-CFM has a small manifold distance of 0.0076 at the midpoint, yet its distances at \(t=0.25\) and \(t=0.75\) are 0.7514 and 0.7513. Proximity to the surface at one instant therefore does not imply geometric adherence throughout the interpolation. SSR-FM maintains near-zero manifold distance at all three reporting times and more accurately matches the reference distributions. These comparisons concern the complete methods, with different couplings and conditional paths, rather than isolating the effect of stochasticity.

\textbf{RDSB failure on the helicoid.} We attempted five training seeds (0--4), but seed 4 terminated with a non-finite gradient norm; its last saved model was obtained after 25,000 of 50,000 updates. The helicoid RDSB entries in Tables~\ref{tab:synthetic_midpoint} and~\ref{tab:C_helicoid_timepoints} therefore summarize the four completed runs (seeds 0--3), without replacing the failed seed or imputing its result. Their sample standard deviations describe variability among successful runs only.

\endgroup

\subsection{Synthetic Interpolation on High-Dimensional Manifolds}\label{sec:C.4}

\textbf{Data and reference.} The matrix-group datasets in Section 6.2 vary intrinsic dimension through $SO(n)$ and $U(n)$, and vary ambient dimension through isometric embeddings of $SO(14)$. Appendix~\ref{sec:C.1} gives the endpoint construction. Only the two endpoint populations are supplied for training. A separate numerical regular-branch heat-kernel bridge provides the intermediate reference; its construction does not use the trained fields or the conditional Gaussian targets. The reference omits nonzero winding terms, so the comparison is with this numerical small-noise reference.

\textbf{Training setting.} Each endpoint contains 4,096 observations. The five flow-matching methods use three 256-unit hidden layers, batch size 128, 20,000 field updates, learning rate $10^{-3}$, and an exponential moving average with decay 0.999. Metric FM additionally trains its official GeoPath network for 20,000 updates using the analytic group metric. Its networks receive the same ambient coordinates as SSR-FM. RFM and SSR-FM both use the prescribed group geodesics. OT-CFM uses Euclidean OT and straight paths; SF²M uses a Euclidean Brownian reference. We set $\varepsilon=0.15/d$ for the intrinsic reference and $\varepsilon=0.15/D$ for SF²M, where $d$ and $D$ denote intrinsic and real ambient dimension. This matches the total instantaneous noise trace. The geometric training plans use the full 4,096-by-4,096 endpoint supports; the minibatch timings in Appendix~\ref{sec:G.2} are separate measurements. RDSB uses the same group metric and network size, with two IPF rounds, ten simulation steps, and 20,000 total drift updates.

\textbf{Sampling and evaluation.} All predictions start from the same 16,384 independently generated initial observations and evolve continuously over $[0,1]$. SF²M, RDSB, and SSR-FM use 1,024-step SDE sampling; the deterministic methods use 512-step ODE integration. We compare with 16,384 numerical-reference samples at each of $t=0.25,0.5,0.75$. The common full-space Sinkhorn transport-cost evaluator is described in Appendix~\ref{sec:C.2}. Results below average these three times. Manifold distance includes any residual normal to an isometric embedding. Numerical iteration-limit warnings are retained, and the finite-iteration transport costs are not treated as certificates of exact OT convergence. The additional trajectory visualizations appear in Appendix~\ref{sec:H}.

\textbf{Results.} SSR-FM has the lowest mean $W_1$ in all eleven settings while remaining on the prescribed manifold to numerical precision. RFM also preserves the manifold, but has larger distributional error; geometric adherence alone therefore does not account for the interpolation accuracy. Metric FM with the analytic metric also stays on the group to the reported precision. For fixed $SO(14)$ geometry, SSR-FM retains its distributional advantage up to 10,000 ambient coordinates. These comparisons establish the behavior of the reported intrinsic and ambient constructions rather than the cost of a full ambient action Hessian.

\begin{table}[htbp]
\centering
\caption{Special orthogonal groups: mean $W_1$ and distance to the manifold over the three hidden times ($\downarrow$).}
\label{tab:C_highdim_so5_native}
{\footnotesize
\setlength{\tabcolsep}{3pt}
\renewcommand{\arraystretch}{1.12}
\begin{tabular*}{\linewidth}{@{\extracolsep{\fill}}lcccccccc@{}}
\toprule
 & \multicolumn{2}{c}{$SO(5)$} & \multicolumn{2}{c}{$SO(10)$} & \multicolumn{2}{c}{$SO(15)$} & \multicolumn{2}{c}{$SO(32)$} \\
\cmidrule(lr){2-3}\cmidrule(lr){4-5}\cmidrule(lr){6-7}\cmidrule(lr){8-9}
Metric & $W_1\downarrow$ & $D_{\mathcal M}\downarrow$ & $W_1\downarrow$ & $D_{\mathcal M}\downarrow$ & $W_1\downarrow$ & $D_{\mathcal M}\downarrow$ & $W_1\downarrow$ & $D_{\mathcal M}\downarrow$ \\
\midrule
OT-CFM & 0.5448 & 0.3329 & 1.0862 & 0.6331 & 1.4440 & 0.8136 & 2.0358 & 1.1445 \\
SF$^2$M & 0.5616 & 0.3688 & 1.0755 & 0.6362 & 1.4570 & 0.8289 & 2.3944 & 1.2314 \\
Metric FM & 0.4525 & \textbf{0.0000} & 1.0151 & \textbf{0.0000} & 1.4081 & \textbf{0.0000} & 2.1455 & \textbf{0.0000} \\
RFM & \underline{0.3741} & \textbf{0.0000} & \underline{0.7158} & \textbf{0.0000} & \underline{1.1224} & \textbf{0.0000} & \underline{1.6320} & \textbf{0.0000} \\
RDSB & 0.6353 & \textbf{0.0000} & 1.4102 & \textbf{0.0000} & 2.0526 & \textbf{0.0000} & 4.8793 & \textbf{0.0000} \\
SSR-FM & \textbf{0.1162} & \textbf{0.0000} & \textbf{0.2329} & \textbf{0.0000} & \textbf{0.2706} & \textbf{0.0000} & \textbf{0.3359} & \textbf{0.0000} \\
\bottomrule
\end{tabular*}%
}
\end{table}

\begin{table}[htbp]
\centering
\caption{Unitary groups: mean $W_1$ and distance to the manifold over the three hidden times ($\downarrow$).}
\label{tab:C_highdim_u5}
{\footnotesize
\setlength{\tabcolsep}{3pt}
\renewcommand{\arraystretch}{1.12}
\begin{tabular*}{\linewidth}{@{\extracolsep{\fill}}lcccccccc@{}}
\toprule
 & \multicolumn{2}{c}{$U(5)$} & \multicolumn{2}{c}{$U(10)$} & \multicolumn{2}{c}{$U(15)$} & \multicolumn{2}{c}{$U(32)$} \\
\cmidrule(lr){2-3}\cmidrule(lr){4-5}\cmidrule(lr){6-7}\cmidrule(lr){8-9}
Metric & $W_1\downarrow$ & $D_{\mathcal M}\downarrow$ & $W_1\downarrow$ & $D_{\mathcal M}\downarrow$ & $W_1\downarrow$ & $D_{\mathcal M}\downarrow$ & $W_1\downarrow$ & $D_{\mathcal M}\downarrow$ \\
\midrule
OT-CFM & 0.8055 & 0.4746 & 1.5860 & 0.8895 & 2.0367 & 1.1523 & 2.9022 & 1.6362 \\
SF$^2$M & 0.8219 & 0.5073 & 1.5955 & 0.9016 & 2.0543 & 1.1588 & 3.1003 & 1.6984 \\
Metric FM & 0.7303 & \textbf{0.0000} & 1.5323 & \textbf{0.0000} & 2.4024 & \textbf{0.0000} & 3.0401 & \textbf{0.0000} \\
RFM & \underline{0.5710} & \textbf{0.0000} & \underline{1.2549} & \textbf{0.0000} & \underline{1.6577} & \textbf{0.0000} & \underline{2.7312} & \textbf{0.0000} \\
RDSB & 1.4250 & \textbf{0.0000} & 2.2246 & \textbf{0.0000} & 3.1022 & \textbf{0.0000} & 4.5784 & \textbf{0.0000} \\
SSR-FM & \textbf{0.1918} & \textbf{0.0000} & \textbf{0.2678} & \textbf{0.0000} & \textbf{0.2954} & \textbf{0.0000} & \textbf{0.3533} & \textbf{0.0000} \\
\bottomrule
\end{tabular*}%
}
\end{table}

\begin{table}[htbp]
\centering
\caption{Isometric embeddings: mean $W_1$ and distance to the manifold over the three hidden times ($\downarrow$).}
\label{tab:C_highdim_so14_d196}
{\footnotesize
\setlength{\tabcolsep}{3pt}
\renewcommand{\arraystretch}{1.12}
\begin{tabular*}{\linewidth}{@{\extracolsep{\fill}}lcccccc@{}}
\toprule
 & \multicolumn{2}{c}{$D=196$} & \multicolumn{2}{c}{$D=1000$} & \multicolumn{2}{c}{$D=10000$} \\
\cmidrule(lr){2-3}\cmidrule(lr){4-5}\cmidrule(lr){6-7}
Metric & $W_1\downarrow$ & $D_{\mathcal M}\downarrow$ & $W_1\downarrow$ & $D_{\mathcal M}\downarrow$ & $W_1\downarrow$ & $D_{\mathcal M}\downarrow$ \\
\midrule
OT-CFM & 1.2963 & 0.7283 & 1.3045 & 0.7306 & 1.3651 & 0.7939 \\
SF$^2$M & 1.3043 & 0.7463 & 1.3494 & 0.7741 & 1.3917 & 0.8448 \\
Metric FM & 1.2495 & \textbf{0.0000} & 1.2458 & \textbf{0.0000} & 1.3256 & \textbf{0.0000} \\
RFM & \underline{1.0006} & \textbf{0.0000} & \underline{0.9771} & \textbf{0.0000} & \underline{0.8771} & \textbf{0.0000} \\
RDSB & 1.7249 & \textbf{0.0000} & 2.2322 & \textbf{0.0000} & 2.8489 & \textbf{0.0000} \\
SSR-FM & \textbf{0.2633} & \textbf{0.0000} & \textbf{0.2644} & \textbf{0.0000} & \textbf{0.3223} & \textbf{0.0000} \\
\bottomrule
\end{tabular*}%
}
\end{table}

\textbf{MDS visualization.} Before plotting, we map embedded states back to native matrix coordinates and project them to the nearest $SO(n)$ or $U(n)$ element using singular value decomposition. For each setting, reference samples pooled across time define a two-dimensional metric MDS map. Classical MDS initializes the coordinates, which are refined by minimizing discrepancies between planar distances and intrinsic geodesic distances. Each remaining trajectory state is placed by matching its geodesic distances to these fixed reference points. All methods and times within a row share the map and axis limits. Quantitative errors use the original, unprojected representations.

\subsection{Experiments with Analytic Metrics}\label{sec:C.5}

\textbf{Overall results.} Table~\ref{tab:C_known_summary} adds sample standard deviations to the dataset-level comparison in Table~\ref{tab:1}. We first average the two held-out-time errors within each training seed, then compute the mean and sample standard deviation across seeds. The following subsections give the settings and time-resolved results.

\begin{table}[htbp]
\centering
\caption{Dataset-level interpolation results corresponding to Table~\ref{tab:1}. Mean \(\pm\) sample SD over five training seeds (0--4). Geographic errors are in km; molecular errors use cosine--sine embedding units. Lower is better.}
\label{tab:C_known_summary}
{\small
\renewcommand{\arraystretch}{1.05}
\begin{tabular*}{\linewidth}{@{\extracolsep{\fill}}lrrrr@{}}
\toprule
\multicolumn{5}{l}{\textbf{Geographic datasets}} \\
 & \multicolumn{2}{c}{NOAA (\(S^2\))} & \multicolumn{2}{c}{IBTrACS (\(S^2\))} \\
\cmidrule(lr){2-3}\cmidrule(lr){4-5}
Metric & \(W_1\) & \(D_{\mathcal M}\) & \(W_1\) & \(D_{\mathcal M}\) \\
\midrule
OT-CFM & \(108.418\,{\scriptstyle\pm 0.186}\) & \(5.192\,{\scriptstyle\pm 0.249}\) & \(126.555\,{\scriptstyle\pm 0.118}\) & \(9.917\,{\scriptstyle\pm 0.331}\) \\
SF²M (ODE) & \(102.102\,{\scriptstyle\pm 0.650}\) & \(6.744\,{\scriptstyle\pm 0.834}\) & \(\underline{119.842}\,{\scriptstyle\pm 0.240}\) & \(8.273\,{\scriptstyle\pm 0.446}\) \\
SF²M (SDE) & \(102.323\,{\scriptstyle\pm 0.648}\) & \(7.801\,{\scriptstyle\pm 0.695}\) & \(125.202\,{\scriptstyle\pm 0.223}\) & \(24.965\,{\scriptstyle\pm 0.159}\) \\
Metric FM & \(112.773\,{\scriptstyle\pm 1.234}\) & \(\mathbf{0.000}\,{\scriptstyle\pm 0.000}\) & \(126.792\,{\scriptstyle\pm 0.197}\) & \(\mathbf{0.000}\,{\scriptstyle\pm 0.000}\) \\
RFM & \(\underline{101.273}\,{\scriptstyle\pm 0.103}\) & \(\mathbf{0.000}\,{\scriptstyle\pm 0.000}\) & \(122.775\,{\scriptstyle\pm 0.250}\) & \(0.022\,{\scriptstyle\pm 0.000}\) \\
RDSB & \(127.715\,{\scriptstyle\pm 0.055}\) & \(0.003\,{\scriptstyle\pm 0.000}\) & \(282.288\,{\scriptstyle\pm 0.172}\) & \(\underline{0.010}\,{\scriptstyle\pm 0.000}\) \\
\midrule
SSR-FM (ODE) & \(\mathbf{101.228}\,{\scriptstyle\pm 0.588}\) & \(0.004\,{\scriptstyle\pm 0.000}\) & \(\mathbf{119.722}\,{\scriptstyle\pm 0.425}\) & \(0.020\,{\scriptstyle\pm 0.000}\) \\
SSR-FM (SDE) & \(101.284\,{\scriptstyle\pm 0.582}\) & \(0.006\,{\scriptstyle\pm 0.000}\) & \(120.159\,{\scriptstyle\pm 0.415}\) & \(0.011\,{\scriptstyle\pm 0.000}\) \\
\midrule
\multicolumn{5}{l}{\textbf{Molecular datasets}} \\
 & \multicolumn{2}{c}{ALA2 (\(T^2\))} & \multicolumn{2}{c}{Chignolin (\(T^{18}\))} \\
\cmidrule(lr){2-3}\cmidrule(lr){4-5}
Metric & \(W_1\) & \(D_{\mathcal M}\) & \(W_1\) & \(D_{\mathcal M}\) \\
\midrule
OT-CFM & \(0.319\,{\scriptstyle\pm 0.003}\) & \(0.138\,{\scriptstyle\pm 0.004}\) & \(\mathbf{1.951}\,{\scriptstyle\pm 0.010}\) & \(0.618\,{\scriptstyle\pm 0.014}\) \\
SF²M (ODE) & \(0.398\,{\scriptstyle\pm 0.037}\) & \(0.077\,{\scriptstyle\pm 0.005}\) & \(2.099\,{\scriptstyle\pm 0.026}\) & \(0.765\,{\scriptstyle\pm 0.023}\) \\
SF²M (SDE) & \(0.351\,{\scriptstyle\pm 0.034}\) & \(0.074\,{\scriptstyle\pm 0.003}\) & \(2.105\,{\scriptstyle\pm 0.024}\) & \(0.763\,{\scriptstyle\pm 0.014}\) \\
Metric FM & \(0.396\,{\scriptstyle\pm 0.060}\) & \(\mathbf{0.000}\,{\scriptstyle\pm 0.000}\) & \(2.177\,{\scriptstyle\pm 0.126}\) & \(\mathbf{0.000}\,{\scriptstyle\pm 0.000}\) \\
RFM & \(0.316\,{\scriptstyle\pm 0.002}\) & \(\mathbf{0.000}\,{\scriptstyle\pm 0.000}\) & \(2.354\,{\scriptstyle\pm 0.017}\) & \(\mathbf{0.000}\,{\scriptstyle\pm 0.000}\) \\
RDSB & \(1.262\,{\scriptstyle\pm 0.000}\) & \(\mathbf{0.000}\,{\scriptstyle\pm 0.000}\) & \(2.469\,{\scriptstyle\pm 0.001}\) & \(\mathbf{0.000}\,{\scriptstyle\pm 0.000}\) \\
\midrule
SSR-FM (ODE) & \(\underline{0.314}\,{\scriptstyle\pm 0.004}\) & \(\mathbf{0.000}\,{\scriptstyle\pm 0.000}\) & \(2.129\,{\scriptstyle\pm 0.013}\) & \(\mathbf{0.000}\,{\scriptstyle\pm 0.000}\) \\
SSR-FM (SDE) & \(\mathbf{0.308}\,{\scriptstyle\pm 0.004}\) & \(\mathbf{0.000}\,{\scriptstyle\pm 0.000}\) & \(\underline{1.985}\,{\scriptstyle\pm 0.007}\) & \(\mathbf{0.000}\,{\scriptstyle\pm 0.000}\) \\
\bottomrule
\end{tabular*}%
}
\end{table}

\begingroup
\subsubsection{Geographic Data: NOAA and IBTrACS}\label{sec:C.5.1}

\textbf{Manifold geometry.} NOAA drifters and IBTrACS cyclone centers are represented on the unit sphere with its induced metric,

\[
S^2=\{x\in\mathbb R^3:\|x\|_2=1\},
\qquad
g_x(v,w)=v^\top w,\quad v,w\in T_xS^2.
\tag{C.7}\label{eq:C.7}
\]

As in Appendix~\ref{sec:C.2}, both distributional and manifold errors are reported in kilometers.

\textbf{Data and training setting.} Each task contains nine reporting times, with the third and seventh snapshots jointly withheld and the other seven supplied as unpaired populations. The hidden times are 6 and 18 days for NOAA and 12 and 36 hours for IBTrACS. Each snapshot contains 3,837 and 4,398 observations, respectively; IBTrACS retains six basin conditions. Snapshots are independently permuted within each condition, so no method receives trajectory correspondences. Training uses physical times normalized to \([0,1]\) and only the seven training populations.

The flow-matching fields use the network and optimizer settings in Appendix~\ref{sec:C.3}: 20,000 updates with batch size 512 and learning rate \(10^{-3}\). We train with five random seeds (0--4).

OT-CFM and SF²M operate in the ambient representation; OT-CFM uses conditional noise \(\sigma=0.1\). Metric FM follows the official two-stage implementation with the analytic metric on the sphere. Its GeoPath stage uses 20,000 additional updates, with conditional noise \(\sigma=0.1\). RFM uses the prescribed spherical geometry and intrinsic OT pairing. SSR-FM constructs full-support Sinkhorn couplings between neighbouring training populations using the spherical Brownian reference. SF²M and SSR-FM both use the data-scaled variance rate \(\varepsilon=\beta s_{\mathrm{data}}\) with \(\beta=0.005\) on NOAA and IBTrACS. The shared scale \(s_{\mathrm{data}}\) is the median of squared intrinsic OT-pair distances divided by twice the corresponding normalized time interval, estimated from training snapshots. RDSB follows the original alternating forward/backward IPF algorithm independently on the six training intervals, using 10 simulation steps and two IPF rounds, with 49,992 training updates in total for each of five seeds (0--4).

\textbf{Sampling.} All methods propagate the full initial population continuously over the observation horizon using 640 integration steps, without resetting particles at training times. SF²M and SSR-FM report flow-only ODE sampling and SDE sampling from the same trained model separately. Stochastic sampling is repeated five times per seed for NOAA and 16 for IBTrACS. We average evaluation errors across repetitions within each seed, then report the mean and sample standard deviation across training seeds.

\begin{table}[htbp]
\centering
\caption{NOAA (km) interpolation at the two jointly held-out times. Mean \(\pm\) sample SD over five training seeds (0--4). Lower is better. Bold and underlining mark the best and second-best means; tied zeros are bold only.}
\label{tab:C_noaa_timepoints}
{\small
\renewcommand{\arraystretch}{1.08}
\begin{tabular*}{0.92\linewidth}{@{\extracolsep{\fill}}lcccc@{}}
\toprule
 & \multicolumn{2}{c}{\(t=6\) days} & \multicolumn{2}{c}{\(t=18\) days} \\
\cmidrule(lr){2-3}\cmidrule(lr){4-5}
Metric & \(W_1\) & \(D_{\mathcal M}\) & \(W_1\) & \(D_{\mathcal M}\) \\
\midrule
OT-CFM & \(81.070\,{\scriptstyle\pm 0.103}\) & \(2.838\,{\scriptstyle\pm 0.118}\) & \(135.766\,{\scriptstyle\pm 0.270}\) & \(7.547\,{\scriptstyle\pm 0.403}\) \\
SF²M (ODE) & \(77.359\,{\scriptstyle\pm 0.371}\) & \(3.686\,{\scriptstyle\pm 0.403}\) & \(126.846\,{\scriptstyle\pm 0.932}\) & \(9.802\,{\scriptstyle\pm 1.268}\) \\
SF²M (SDE) & \(77.542\,{\scriptstyle\pm 0.371}\) & \(4.611\,{\scriptstyle\pm 0.315}\) & \(127.104\,{\scriptstyle\pm 0.932}\) & \(10.992\,{\scriptstyle\pm 1.080}\) \\
Metric FM & \(82.615\,{\scriptstyle\pm 0.454}\) & \(\boldsymbol{0.000\,{\scriptstyle\pm 0.000}}\) & \(142.931\,{\scriptstyle\pm 2.044}\) & \(\boldsymbol{0.000\,{\scriptstyle\pm 0.000}}\) \\
RFM & \(\boldsymbol{75.141\,{\scriptstyle\pm 0.297}}\) & \(\boldsymbol{0.000\,{\scriptstyle\pm 0.000}}\) & \(127.405\,{\scriptstyle\pm 0.366}\) & \(\boldsymbol{0.000\,{\scriptstyle\pm 0.000}}\) \\
RDSB & \(88.968\,{\scriptstyle\pm 0.042}\) & \(0.002\,{\scriptstyle\pm 0.000}\) & \(166.462\,{\scriptstyle\pm 0.083}\) & \(0.005\,{\scriptstyle\pm 0.000}\) \\
\midrule
SSR-FM (ODE) & \(\underline{76.890\,{\scriptstyle\pm 0.413}}\) & \(0.002\,{\scriptstyle\pm 0.000}\) & \(\boldsymbol{125.565\,{\scriptstyle\pm 0.775}}\) & \(0.006\,{\scriptstyle\pm 0.000}\) \\
SSR-FM (SDE) & \(76.951\,{\scriptstyle\pm 0.411}\) & \(0.003\,{\scriptstyle\pm 0.000}\) & \(\underline{125.618\,{\scriptstyle\pm 0.765}}\) & \(0.009\,{\scriptstyle\pm 0.000}\) \\
\bottomrule
\end{tabular*}%
}
\end{table}

\begin{table}[htbp]
\centering
\caption{IBTrACS (km) interpolation at the two jointly held-out times. Mean \(\pm\) sample SD over five training seeds (0--4). Lower is better. Bold and underlining mark the best and second-best means; tied zeros are bold only.}
\label{tab:C_ibtracs_timepoints}
{\small
\renewcommand{\arraystretch}{1.08}
\begin{tabular*}{0.92\linewidth}{@{\extracolsep{\fill}}lcccc@{}}
\toprule
 & \multicolumn{2}{c}{\(t=12\) h} & \multicolumn{2}{c}{\(t=36\) h} \\
\cmidrule(lr){2-3}\cmidrule(lr){4-5}
Metric & \(W_1\) & \(D_{\mathcal M}\) & \(W_1\) & \(D_{\mathcal M}\) \\
\midrule
OT-CFM & \(96.148\,{\scriptstyle\pm 0.072}\) & \(4.999\,{\scriptstyle\pm 0.220}\) & \(156.961\,{\scriptstyle\pm 0.175}\) & \(14.836\,{\scriptstyle\pm 0.468}\) \\
SF²M (ODE) & \(\underline{93.950\,{\scriptstyle\pm 0.134}}\) & \(4.552\,{\scriptstyle\pm 0.217}\) & \(\underline{145.734\,{\scriptstyle\pm 0.356}}\) & \(11.994\,{\scriptstyle\pm 0.682}\) \\
SF²M (SDE) & \(97.992\,{\scriptstyle\pm 0.131}\) & \(17.693\,{\scriptstyle\pm 0.060}\) & \(152.411\,{\scriptstyle\pm 0.321}\) & \(32.237\,{\scriptstyle\pm 0.259}\) \\
Metric FM & \(96.573\,{\scriptstyle\pm 0.080}\) & \(\boldsymbol{0.000\,{\scriptstyle\pm 0.000}}\) & \(157.012\,{\scriptstyle\pm 0.408}\) & \(\boldsymbol{0.000\,{\scriptstyle\pm 0.000}}\) \\
RFM & \(94.977\,{\scriptstyle\pm 0.105}\) & \(0.012\,{\scriptstyle\pm 0.000}\) & \(150.574\,{\scriptstyle\pm 0.412}\) & \(0.033\,{\scriptstyle\pm 0.000}\) \\
RDSB & \(155.505\,{\scriptstyle\pm 0.115}\) & \(\underline{0.005\,{\scriptstyle\pm 0.000}}\) & \(409.070\,{\scriptstyle\pm 0.244}\) & \(\underline{0.015\,{\scriptstyle\pm 0.000}}\) \\
\midrule
SSR-FM (ODE) & \(\boldsymbol{93.896\,{\scriptstyle\pm 0.131}}\) & \(0.010\,{\scriptstyle\pm 0.000}\) & \(\boldsymbol{145.549\,{\scriptstyle\pm 0.721}}\) & \(0.029\,{\scriptstyle\pm 0.000}\) \\
SSR-FM (SDE) & \(94.512\,{\scriptstyle\pm 0.131}\) & \(\underline{0.005\,{\scriptstyle\pm 0.000}}\) & \(145.806\,{\scriptstyle\pm 0.701}\) & \(0.016\,{\scriptstyle\pm 0.000}\) \\
\bottomrule
\end{tabular*}%
}
\end{table}

\textbf{Results.} Tables~\ref{tab:C_noaa_timepoints} and~\ref{tab:C_ibtracs_timepoints} report \(W_1\) and \(D_{\mathcal M}\) at each hidden time. Averaged over the two times, SSR-FM (ODE) has the lowest \(W_1\) on both datasets. Bold and underlining follow the ranking convention in Appendix~\ref{sec:C.3}, including the standard deviations.

On NOAA, SSR-FM (ODE) is second at 6 days and first at 18 days, giving the lowest two-time average of 101.228 km, closely followed by RFM at 101.273 km.

On IBTrACS, SSR-FM (ODE) and SF²M (ODE) are first and second, respectively, at both hidden times. SSR-FM (ODE) reduces the two-time mean \(W_1\) from SF²M's 119.842 to 119.722 km and manifold distance from 8.273 to 0.020 km. With matched \(\beta=0.005\), SSR-FM (SDE) reduces \(W_1\) from SF²M's 125.202 to 120.159 km and manifold distance from 24.965 to 0.011 km. Across the geographic settings, both SSR-FM samplers retain manifold distances of 0.002--0.029 km (approximately 2--29 m). The advantage is the combination of accurate distribution matching and geometric adherence, rather than the smallest manifold distance in every column.

\subsubsection{Molecular Data: ALA2 and Chignolin}\label{sec:C.5.2}

\textbf{Manifold geometry.} ALA2 and Chignolin are represented on flat tori with \(d=2\) and \(d=18\) dihedral angles, respectively. Their cosine--sine embedding and metric are

\[
\begin{aligned}
F_d(\theta)&=(\cos\theta_1,\sin\theta_1,\ldots,\cos\theta_d,\sin\theta_d),\\
G_d(\theta)&=(DF_d(\theta))^\top DF_d(\theta)=I_d,
\qquad \theta\in(\mathbb R/2\pi\mathbb Z)^d.
\end{aligned}
\tag{C.8}\label{eq:C.8}
\]

This geometry accounts for angular periodicity. Both \(W_1\) and \(D_{\mathcal M}\) use the full \(2d\)-dimensional cosine--sine representation.

\textbf{Data and training setting.} The two tasks use the same nine-snapshot split as the geographic experiments. ALA2 contains 5,367 observations per snapshot across six initial-state conditions, with 25 and 75 ps withheld. Chignolin contains 3,720 observations per snapshot, with 12.5 and 37.5 ns withheld. All snapshots are independently permuted within each condition, and only the seven training populations are supplied during training.

We use the training budgets, network and optimizer settings, and method-specific constructions in Appendix~\ref{sec:C.5.1}, replacing spherical geometry by the periodic torus geometry for the intrinsic methods. For SSR-FM, the periodic Brownian reference uses \(\varepsilon=\beta s_{\mathrm{data}}\), where \(s_{\mathrm{data}}\) is estimated from OT-matched samples from neighbouring training snapshots. We divide each squared periodic distance by the torus dimension and the corresponding time interval, then take the median. We use \(\beta=0.005\) on ALA2 and \(\beta=0.1\) on Chignolin. SF²M uses \(\varepsilon=0.01\) on both. Metric FM uses the analytic flat metric on the product torus. RDSB uses the same pairwise IPF setting with 49,992 updates per seed. All methods report five training seeds (0--4).

\textbf{Sampling.} Sampling again uses 640 steps with no resets at training times, with 16 stochastic repetitions per seed.

\textbf{ALA2 results.} SSR-FM (SDE) gives the lowest \(W_1\) at both hidden times, with a two-time mean of 0.308 versus 0.316 for the strongest baseline, RFM. Table~\ref{tab:C_ala2_timepoints} reports the full comparison. Its manifold distance rounds to 0.000 at both times, whereas OT-CFM and SF²M have nonzero geometric errors.

\begin{table}[htbp]
\centering
\caption{ALA2 interpolation at the two jointly held-out times. Mean \(\pm\) sample SD over five training seeds (0--4). Lower is better. Bold and underlining mark the best and second-best means; tied zeros are bold only.}
\label{tab:C_ala2_timepoints}
{\small
\renewcommand{\arraystretch}{1.08}
\begin{tabular*}{0.92\linewidth}{@{\extracolsep{\fill}}lcccc@{}}
\toprule
 & \multicolumn{2}{c}{\(t=25\) ps} & \multicolumn{2}{c}{\(t=75\) ps} \\
\cmidrule(lr){2-3}\cmidrule(lr){4-5}
Metric & \(W_1\) & \(D_{\mathcal M}\) & \(W_1\) & \(D_{\mathcal M}\) \\
\midrule
OT-CFM & \(\underline{0.364\,{\scriptstyle\pm 0.004}}\) & \(0.183\,{\scriptstyle\pm 0.007}\) & \(0.275\,{\scriptstyle\pm 0.007}\) & \(0.092\,{\scriptstyle\pm 0.005}\) \\
SF²M (ODE) & \(0.394\,{\scriptstyle\pm 0.059}\) & \(0.094\,{\scriptstyle\pm 0.012}\) & \(0.401\,{\scriptstyle\pm 0.019}\) & \(0.060\,{\scriptstyle\pm 0.004}\) \\
SF²M (SDE) & \(0.381\,{\scriptstyle\pm 0.051}\) & \(0.099\,{\scriptstyle\pm 0.004}\) & \(0.321\,{\scriptstyle\pm 0.020}\) & \(0.049\,{\scriptstyle\pm 0.003}\) \\
Metric FM & \(0.430\,{\scriptstyle\pm 0.067}\) & \(\boldsymbol{0.000\,{\scriptstyle\pm 0.000}}\) & \(0.361\,{\scriptstyle\pm 0.056}\) & \(\boldsymbol{0.000\,{\scriptstyle\pm 0.000}}\) \\
RFM & \(0.369\,{\scriptstyle\pm 0.006}\) & \(\boldsymbol{0.000\,{\scriptstyle\pm 0.000}}\) & \(\underline{0.264\,{\scriptstyle\pm 0.004}}\) & \(\boldsymbol{0.000\,{\scriptstyle\pm 0.000}}\) \\
RDSB & \(1.098\,{\scriptstyle\pm 0.000}\) & \(\boldsymbol{0.000\,{\scriptstyle\pm 0.000}}\) & \(1.425\,{\scriptstyle\pm 0.000}\) & \(\boldsymbol{0.000\,{\scriptstyle\pm 0.000}}\) \\
\midrule
SSR-FM (ODE) & \(0.365\,{\scriptstyle\pm 0.011}\) & \(\boldsymbol{0.000\,{\scriptstyle\pm 0.000}}\) & \(0.264\,{\scriptstyle\pm 0.006}\) & \(\boldsymbol{0.000\,{\scriptstyle\pm 0.000}}\) \\
SSR-FM (SDE) & \(\boldsymbol{0.361\,{\scriptstyle\pm 0.011}}\) & \(\boldsymbol{0.000\,{\scriptstyle\pm 0.000}}\) & \(\boldsymbol{0.256\,{\scriptstyle\pm 0.005}}\) & \(\boldsymbol{0.000\,{\scriptstyle\pm 0.000}}\) \\
\bottomrule
\end{tabular*}%
}
\end{table}

\textbf{Chignolin results.} SSR-FM (SDE) is best at 37.5 ns and second when averaged over both hidden times: its mean \(W_1\) of 1.985 is within 1.8\% of OT-CFM's 1.951 (Table~\ref{tab:C_chignolin_timepoints}). Its manifold distance rounds to 0.000 at both times, compared with 0.504 and 0.732 for OT-CFM. At 12.5 ns, however, OT-CFM is best and SF²M (ODE) is second; SSR-FM is not among the two lowest errors at this time.

\begin{table}[htbp]
\centering
\caption{Chignolin interpolation at the two jointly held-out times. Mean \(\pm\) sample SD over five training seeds (0--4). Lower is better. Bold and underlining mark the best and second-best means; tied zeros are bold only.}
\label{tab:C_chignolin_timepoints}
{\small
\renewcommand{\arraystretch}{1.08}
\begin{tabular*}{0.92\linewidth}{@{\extracolsep{\fill}}lcccc@{}}
\toprule
 & \multicolumn{2}{c}{\(t=12.5\) ns} & \multicolumn{2}{c}{\(t=37.5\) ns} \\
\cmidrule(lr){2-3}\cmidrule(lr){4-5}
Metric & \(W_1\) & \(D_{\mathcal M}\) & \(W_1\) & \(D_{\mathcal M}\) \\
\midrule
OT-CFM & \(\boldsymbol{1.871\,{\scriptstyle\pm 0.006}}\) & \(0.504\,{\scriptstyle\pm 0.011}\) & \(\underline{2.031\,{\scriptstyle\pm 0.014}}\) & \(0.732\,{\scriptstyle\pm 0.018}\) \\
SF²M (ODE) & \(\underline{1.926\,{\scriptstyle\pm 0.013}}\) & \(0.572\,{\scriptstyle\pm 0.014}\) & \(2.272\,{\scriptstyle\pm 0.040}\) & \(0.958\,{\scriptstyle\pm 0.033}\) \\
SF²M (SDE) & \(1.935\,{\scriptstyle\pm 0.013}\) & \(0.592\,{\scriptstyle\pm 0.010}\) & \(2.274\,{\scriptstyle\pm 0.036}\) & \(0.934\,{\scriptstyle\pm 0.020}\) \\
Metric FM & \(2.050\,{\scriptstyle\pm 0.107}\) & \(\boldsymbol{0.000\,{\scriptstyle\pm 0.000}}\) & \(2.303\,{\scriptstyle\pm 0.145}\) & \(\boldsymbol{0.000\,{\scriptstyle\pm 0.000}}\) \\
RFM & \(2.132\,{\scriptstyle\pm 0.010}\) & \(\boldsymbol{0.000\,{\scriptstyle\pm 0.000}}\) & \(2.576\,{\scriptstyle\pm 0.026}\) & \(\boldsymbol{0.000\,{\scriptstyle\pm 0.000}}\) \\
RDSB & \(2.375\,{\scriptstyle\pm 0.001}\) & \(\boldsymbol{0.000\,{\scriptstyle\pm 0.000}}\) & \(2.563\,{\scriptstyle\pm 0.002}\) & \(\boldsymbol{0.000\,{\scriptstyle\pm 0.000}}\) \\
\midrule
SSR-FM (ODE) & \(2.037\,{\scriptstyle\pm 0.009}\) & \(\boldsymbol{0.000\,{\scriptstyle\pm 0.000}}\) & \(2.222\,{\scriptstyle\pm 0.020}\) & \(\boldsymbol{0.000\,{\scriptstyle\pm 0.000}}\) \\
SSR-FM (SDE) & \(1.987\,{\scriptstyle\pm 0.006}\) & \(\boldsymbol{0.000\,{\scriptstyle\pm 0.000}}\) & \(\boldsymbol{1.984\,{\scriptstyle\pm 0.009}}\) & \(\boldsymbol{0.000\,{\scriptstyle\pm 0.000}}\) \\
\bottomrule
\end{tabular*}%
}
\end{table}

RFM and RDSB also preserve the torus geometry, but have larger \(W_1\) than SSR-FM (SDE) on both molecular datasets. Taken together, the results support a favorable combination of distribution accuracy and geometric adherence: SSR-FM is first or second in dataset-level \(W_1\) across the four analytic-metric tasks, but does not lead at every individual time.

\endgroup

\subsection{Experiments with Data-Estimated Metrics}\label{sec:C.6}

\textbf{Data and metric.} These experiments test interpolation when the geometry must be estimated from observed populations rather than supplied analytically. We use the released 10-dimensional EMT embedding, 50-dimensional CITE-seq RNA embedding, and EB principal components in 10, 20, 50, and 100 dimensions. EMT and CITE-seq each have four snapshots, whereas EB has five. Writing their normalized observation times as \(t_k=k/K\), with \(K=3\) or \(4\), we withhold each interior snapshot in turn and train on all cells at the remaining times. This gives 16 dataset--time settings, with no paired cell trajectories. Coordinate standardization and metric construction are fitted separately to the training cells of each fold; the released embeddings themselves are not recomputed.

\noindent\begin{minipage}{\linewidth}
The geometry-aware methods share a diagonal LAND metric \citep{arvanitidis2016land},

\begin{equation}
\begin{aligned}
G(x)&=\operatorname{diag}\bigl(g_1(x),\ldots,g_d(x)\bigr),\\
g_j(x)&=c\left[\rho+\sum_{a\in\mathcal A}
\exp\!\left(-\frac{\|x-a\|_2^2}{2\gamma^2}\right)(x_j-a_j)^2\right]^{-\alpha}.
\end{aligned}
\tag{C.9}
\label{eq:C_land_metric}
\end{equation}
\end{minipage}

Here \(\mathcal A\) contains 128 cells sampled without replacement from each training snapshot. These reference cells are the centers of the Gaussian distance weights. The bandwidth \(\gamma\) controls their spatial range: smaller values give more local weights, while larger values average over a wider neighborhood. We set \(\gamma\) to half the median radius from 26-neighbor queries within each reference cell's snapshot, and use \(\rho=10^{-4}\) and \(\alpha=0.3\). The factor \(c\) normalizes the average diagonal cometric on training cells; \(G(x)\) varies with the cell state \(x\).

\textbf{Training setting.} The flow-matching fields use 20,000 updates with batch size 512, AdamW learning rate \(10^{-3}\), weight decay \(10^{-5}\), gradient clipping at 10, and an exponential moving average with decay 0.999. We use smaller networks for low-dimensional data (EMT and EB10D/20D) and larger networks for high-dimensional data (CITE-seq and EB50D/100D). Both have three hidden layers, with widths of 128 and 512, respectively. We train one global-time field across training intervals and sample intervals proportionally to their durations. We report the final results from five training runs.

For training snapshots, OT-CFM and Metric FM use minibatch OT, SF²M uses Brownian-reference Sinkhorn couplings, and RFM samples independent endpoint pairs. Metric FM additionally trains its official GeoPath network for 20,000 Adam updates at learning rate 0.02, with conditional noise parameter \(\sigma=0.1\). SF²M and SSR-FM share the noise calibration based on training data, with multiplier 0.005.

\textbf{SSR-FM computation.} Within each minibatch, SSR-FM retains the nonzero pairs from an exact OT plan together with the top 32 entries of each row and column of an entropic proposal. For these candidate pairs, we minimize the Riemannian Brownian action under the shared LAND metric using four path segments. The inverse metric accumulated along each path gives a local quadratic covariance and the corresponding cost prefactor, avoiding formation of the full action Hessian. Sparse Sinkhorn then computes the endpoint coupling. Training samples endpoint pairs from this coupling and directly draws intermediate Gaussian states for flow and score regression. Appendix~\ref{sec:D} gives the computational procedure, formulas, and controlled comparison.

\textbf{Sampling.} We propagate every cell in the initial snapshot continuously over \([0,1]\), without restarting from intermediate training populations: 577 initial cells for EMT, 2,381 for EB, and 7,476 for CITE-seq. ODE sampling uses explicit Euler integration and SDE sampling uses Euler--Maruyama, with a nominal 640-step grid augmented by the observation times. SF²M and SSR-FM additionally report flow-only ODE sampling from the same trained model. We compute \(W_1\) by exact balanced OT between the full predicted and held-out populations in the standardized coordinates. Since these datasets do not provide a known embedded manifold, we do not report \(D_{\mathcal M}\). All methods report means over five training seeds (0--4), with sample standard deviations. RDSB uses 49,992--50,000 total updates per setting, shared across training intervals and directions.

\textbf{Overall results.} Table~\ref{tab:C_singlecell_summary} adds sample standard deviations to the six-task comparison in Table~\ref{tab:2}, using the same held-out snapshots as the main text. We then report every interior-time holdout separately.

\begin{table}[htbp]
\centering
\caption{Single-cell interpolation results corresponding to Table~\ref{tab:2}, with mean \(\pm\) sample SD over five training seeds (0--4). The held-out snapshot is \(t_2\) for EMT and EB, and \(t_1\) for CITE-seq. Lower \(W_1\) is better.}
\label{tab:C_singlecell_summary}
{\scriptsize
\setlength{\tabcolsep}{3pt}
\renewcommand{\arraystretch}{1.12}
\begin{tabular*}{\linewidth}{@{\extracolsep{\fill}}lrrrrrr@{}}
\toprule
Method & \multicolumn{1}{c}{EMT (10D)} & \multicolumn{1}{c}{EB (10D)} & \multicolumn{1}{c}{EB (20D)} & \multicolumn{1}{c}{EB (50D)} & \multicolumn{1}{c}{EB (100D)} & \multicolumn{1}{c}{CITE-seq (50D)} \\
\midrule
OT-CFM & \(2.1214\,{\scriptstyle\pm 0.0160}\) & \(\underline{1.5155}\,{\scriptstyle\pm 0.0260}\) & \(3.1147\,{\scriptstyle\pm 0.0192}\) & \(7.1398\,{\scriptstyle\pm 0.0263}\) & \(11.5376\,{\scriptstyle\pm 0.0410}\) & \(6.0854\,{\scriptstyle\pm 0.0028}\) \\
SF²M (ODE) & \(2.1136\,{\scriptstyle\pm 0.0079}\) & \(1.5181\,{\scriptstyle\pm 0.0067}\) & \(3.1069\,{\scriptstyle\pm 0.0060}\) & \(6.6484\,{\scriptstyle\pm 0.0174}\) & \(10.6704\,{\scriptstyle\pm 0.0083}\) & \(6.0717\,{\scriptstyle\pm 0.0026}\) \\
SF²M (SDE) & \(2.1125\,{\scriptstyle\pm 0.0083}\) & \(1.5179\,{\scriptstyle\pm 0.0042}\) & \(\underline{3.0958}\,{\scriptstyle\pm 0.0077}\) & \(6.4114\,{\scriptstyle\pm 0.0083}\) & \(\underline{10.4378}\,{\scriptstyle\pm 0.0045}\) & \(6.1131\,{\scriptstyle\pm 0.0014}\) \\
Metric FM & \(2.1073\,{\scriptstyle\pm 0.0064}\) & \(1.5580\,{\scriptstyle\pm 0.0066}\) & \(3.6554\,{\scriptstyle\pm 1.1605}\) & \(6.7708\,{\scriptstyle\pm 0.0234}\) & \(11.2393\,{\scriptstyle\pm 0.0217}\) & \(6.0527\,{\scriptstyle\pm 0.0039}\) \\
RFM & \(2.1682\,{\scriptstyle\pm 0.0050}\) & \(1.6987\,{\scriptstyle\pm 0.0102}\) & \(3.1890\,{\scriptstyle\pm 0.0162}\) & \(\mathbf{6.1324}\,{\scriptstyle\pm 0.0081}\) & \(10.4497\,{\scriptstyle\pm 0.0690}\) & \(\underline{6.0359}\,{\scriptstyle\pm 0.0026}\) \\
RDSB & \(2.2699\,{\scriptstyle\pm 0.0139}\) & \(2.9997\,{\scriptstyle\pm 0.0100}\) & \(3.6453\,{\scriptstyle\pm 0.0220}\) & \(6.5464\,{\scriptstyle\pm 0.0209}\) & \(10.9956\,{\scriptstyle\pm 0.0106}\) & \(6.3635\,{\scriptstyle\pm 0.0052}\) \\
\midrule
SSR-FM (ODE) & \(\mathbf{2.0977}\,{\scriptstyle\pm 0.0082}\) & \(1.5174\,{\scriptstyle\pm 0.0016}\) & \(3.0991\,{\scriptstyle\pm 0.0058}\) & \(6.5079\,{\scriptstyle\pm 0.0187}\) & \(10.5303\,{\scriptstyle\pm 0.0141}\) & \(\mathbf{5.9968}\,{\scriptstyle\pm 0.0017}\) \\
SSR-FM (SDE) & \(\underline{2.1000}\,{\scriptstyle\pm 0.0081}\) & \(\mathbf{1.5091}\,{\scriptstyle\pm 0.0066}\) & \(\mathbf{3.0834}\,{\scriptstyle\pm 0.0049}\) & \(\underline{6.2795}\,{\scriptstyle\pm 0.0104}\) & \(\mathbf{10.3301}\,{\scriptstyle\pm 0.0043}\) & \(6.0400\,{\scriptstyle\pm 0.0015}\) \\
\bottomrule
\end{tabular*}%
}
\end{table}

\begin{table}[htbp]
\centering
\caption{EMT and CITE-seq: full-cell \(W_1\) at each individually held-out snapshot. Means over five training seeds (0--4), with sample SD. Lower is better. Bold and underlining mark the best and second-best means before rounding.}
\label{tab:C_singlecell}
{\small
\renewcommand{\arraystretch}{1.08}
\begin{tabular*}{0.92\linewidth}{@{\extracolsep{\fill}}lcccc@{}}
\toprule
Method & \multicolumn{2}{c}{EMT (10D)} & \multicolumn{2}{c}{CITE-seq (50D)} \\
\cmidrule(lr){2-3}\cmidrule(lr){4-5}
 & \(t_1\) & \(t_2\) & \(t_1\) & \(t_2\) \\
\midrule
OT-CFM & \(\underline{1.818\,{\scriptstyle\pm 0.001}}\) & \(2.121\,{\scriptstyle\pm 0.016}\) & \(6.085\,{\scriptstyle\pm 0.003}\) & \(6.863\,{\scriptstyle\pm 0.018}\) \\
SF²M (ODE) & \(\boldsymbol{1.816\,{\scriptstyle\pm 0.002}}\) & \(2.114\,{\scriptstyle\pm 0.008}\) & \(6.072\,{\scriptstyle\pm 0.003}\) & \(6.410\,{\scriptstyle\pm 0.014}\) \\
SF²M (SDE) & \(1.835\,{\scriptstyle\pm 0.002}\) & \(2.112\,{\scriptstyle\pm 0.008}\) & \(6.113\,{\scriptstyle\pm 0.001}\) & \(6.244\,{\scriptstyle\pm 0.011}\) \\
Metric FM & \(2.310\,{\scriptstyle\pm 1.070}\) & \(2.107\,{\scriptstyle\pm 0.006}\) & \(6.053\,{\scriptstyle\pm 0.004}\) & \(6.415\,{\scriptstyle\pm 0.033}\) \\
RFM & \(1.994\,{\scriptstyle\pm 0.001}\) & \(2.168\,{\scriptstyle\pm 0.005}\) & \(\underline{6.036\,{\scriptstyle\pm 0.003}}\) & \(\boldsymbol{5.935\,{\scriptstyle\pm 0.019}}\) \\
RDSB & \(2.005\,{\scriptstyle\pm 0.020}\) & \(2.270\,{\scriptstyle\pm 0.014}\) & \(6.364\,{\scriptstyle\pm 0.005}\) & \(\underline{6.019\,{\scriptstyle\pm 0.007}}\) \\
\midrule
SSR-FM (ODE) & \(1.831\,{\scriptstyle\pm 0.003}\) & \(\boldsymbol{2.098\,{\scriptstyle\pm 0.008}}\) & \(\boldsymbol{5.997\,{\scriptstyle\pm 0.002}}\) & \(6.184\,{\scriptstyle\pm 0.013}\) \\
SSR-FM (SDE) & \(1.845\,{\scriptstyle\pm 0.002}\) & \(\underline{2.100\,{\scriptstyle\pm 0.008}}\) & \(6.040\,{\scriptstyle\pm 0.001}\) & \(6.064\,{\scriptstyle\pm 0.009}\) \\
\bottomrule
\end{tabular*}%
}
\end{table}

\textbf{EMT and CITE-seq results.} Table~\ref{tab:C_singlecell} shows that SSR-FM (ODE) gives the lowest \(W_1\) at EMT \(t_2\) and CITE-seq \(t_1\). At EMT \(t_2\), its SDE variant is second; at CITE-seq \(t_2\), RFM is best and RDSB is second with \(W_1=6.019\). SSR-FM (SDE) is third with 6.064, improving on SF²M (SDE) at 6.244. The advantage is not uniform across times: at EMT \(t_1\), SF²M (ODE) and OT-CFM are first and second, respectively.

\begin{table}[htbp]
\centering
\caption{EB in 10D and 20D: full-cell \(W_1\) at each individually held-out snapshot. Means over five training seeds (0--4), with sample SD. Lower is better. Bold and underlining mark the best and second-best means before rounding.}
\label{tab:C_singlecell_eb_low}
{\footnotesize
\setlength{\tabcolsep}{3.5pt}
\renewcommand{\arraystretch}{1.1}
\begin{tabular*}{\linewidth}{@{\extracolsep{\fill}}lcccccc@{}}
\toprule
Method & \multicolumn{3}{c}{EB (10D)} & \multicolumn{3}{c}{EB (20D)} \\
\cmidrule(lr){2-4}\cmidrule(lr){5-7}
 & \(t_1\) & \(t_2\) & \(t_3\) & \(t_1\) & \(t_2\) & \(t_3\) \\
\midrule
OT-CFM & \(1.701\,{\scriptstyle\pm 0.003}\) & \(\underline{1.515\,{\scriptstyle\pm 0.026}}\) & \(\underline{1.611\,{\scriptstyle\pm 0.014}}\) & \(3.183\,{\scriptstyle\pm 0.004}\) & \(3.115\,{\scriptstyle\pm 0.019}\) & \(3.477\,{\scriptstyle\pm 0.012}\) \\
SF²M (ODE) & \(1.699\,{\scriptstyle\pm 0.003}\) & \(1.518\,{\scriptstyle\pm 0.007}\) & \(1.616\,{\scriptstyle\pm 0.011}\) & \(3.182\,{\scriptstyle\pm 0.002}\) & \(3.107\,{\scriptstyle\pm 0.006}\) & \(3.432\,{\scriptstyle\pm 0.013}\) \\
SF²M (SDE) & \(1.702\,{\scriptstyle\pm 0.003}\) & \(1.518\,{\scriptstyle\pm 0.004}\) & \(\boldsymbol{1.610\,{\scriptstyle\pm 0.008}}\) & \(3.185\,{\scriptstyle\pm 0.003}\) & \(\underline{3.096\,{\scriptstyle\pm 0.008}}\) & \(3.384\,{\scriptstyle\pm 0.011}\) \\
Metric FM & \(\boldsymbol{1.679\,{\scriptstyle\pm 0.004}}\) & \(1.558\,{\scriptstyle\pm 0.007}\) & \(1.624\,{\scriptstyle\pm 0.022}\) & \(3.174\,{\scriptstyle\pm 0.001}\) & \(3.655\,{\scriptstyle\pm 1.161}\) & \(3.453\,{\scriptstyle\pm 0.051}\) \\
RFM & \(1.820\,{\scriptstyle\pm 0.012}\) & \(1.699\,{\scriptstyle\pm 0.010}\) & \(1.676\,{\scriptstyle\pm 0.015}\) & \(3.224\,{\scriptstyle\pm 0.003}\) & \(3.189\,{\scriptstyle\pm 0.016}\) & \(\boldsymbol{3.322\,{\scriptstyle\pm 0.007}}\) \\
RDSB & \(2.275\,{\scriptstyle\pm 0.047}\) & \(3.000\,{\scriptstyle\pm 0.010}\) & \(2.668\,{\scriptstyle\pm 0.056}\) & \(3.323\,{\scriptstyle\pm 0.010}\) & \(3.645\,{\scriptstyle\pm 0.022}\) & \(3.546\,{\scriptstyle\pm 0.031}\) \\
\midrule
SSR-FM (ODE) & \(\underline{1.682\,{\scriptstyle\pm 0.003}}\) & \(1.517\,{\scriptstyle\pm 0.002}\) & \(1.639\,{\scriptstyle\pm 0.013}\) & \(\boldsymbol{3.148\,{\scriptstyle\pm 0.003}}\) & \(3.099\,{\scriptstyle\pm 0.006}\) & \(3.368\,{\scriptstyle\pm 0.024}\) \\
SSR-FM (SDE) & \(1.682\,{\scriptstyle\pm 0.003}\) & \(\boldsymbol{1.509\,{\scriptstyle\pm 0.007}}\) & \(1.632\,{\scriptstyle\pm 0.009}\) & \(\underline{3.153\,{\scriptstyle\pm 0.002}}\) & \(\boldsymbol{3.083\,{\scriptstyle\pm 0.005}}\) & \(\underline{3.340\,{\scriptstyle\pm 0.020}}\) \\
\bottomrule
\end{tabular*}%
}
\end{table}

\textbf{EB in 10D and 20D.} Table~\ref{tab:C_singlecell_eb_low} shows that SSR-FM (SDE) is best at \(t_2\) in both representations. For EB20D, SSR-FM (ODE) is best at \(t_1\), and its SDE variant is second at \(t_1\) and \(t_3\). On EB10D, SSR-FM (ODE) is second at \(t_1\), but both SSR-FM samplers have higher errors than their SF²M counterparts at \(t_3\). Thus the learned geometry improves several missing-time reconstructions without improving every holdout.

\begin{table}[htbp]
\centering
\caption{EB in 50D and 100D: full-cell \(W_1\) at each individually held-out snapshot. Means over five training seeds (0--4), with sample SD. Lower is better. Bold and underlining mark the best and second-best means before rounding.}
\label{tab:C_singlecell_eb_high}
{\footnotesize
\setlength{\tabcolsep}{3pt}
\renewcommand{\arraystretch}{1.1}
\begin{tabular*}{\linewidth}{@{\extracolsep{\fill}}lcccccc@{}}
\toprule
Method & \multicolumn{3}{c}{EB (50D)} & \multicolumn{3}{c}{EB (100D)} \\
\cmidrule(lr){2-4}\cmidrule(lr){5-7}
 & \(t_1\) & \(t_2\) & \(t_3\) & \(t_1\) & \(t_2\) & \(t_3\) \\
\midrule
OT-CFM & \(5.957\,{\scriptstyle\pm 0.005}\) & \(7.140\,{\scriptstyle\pm 0.026}\) & \(9.667\,{\scriptstyle\pm 0.153}\) & \(9.139\,{\scriptstyle\pm 0.007}\) & \(11.538\,{\scriptstyle\pm 0.041}\) & \(15.808\,{\scriptstyle\pm 0.333}\) \\
SF²M (ODE) & \(5.939\,{\scriptstyle\pm 0.004}\) & \(6.648\,{\scriptstyle\pm 0.017}\) & \(7.812\,{\scriptstyle\pm 0.032}\) & \(9.213\,{\scriptstyle\pm 0.004}\) & \(10.670\,{\scriptstyle\pm 0.008}\) & \(12.236\,{\scriptstyle\pm 0.017}\) \\
SF²M (SDE) & \(6.015\,{\scriptstyle\pm 0.003}\) & \(6.411\,{\scriptstyle\pm 0.008}\) & \(7.177\,{\scriptstyle\pm 0.017}\) & \(9.453\,{\scriptstyle\pm 0.003}\) & \(\underline{10.438\,{\scriptstyle\pm 0.004}}\) & \(11.569\,{\scriptstyle\pm 0.013}\) \\
Metric FM & \(5.955\,{\scriptstyle\pm 0.003}\) & \(6.771\,{\scriptstyle\pm 0.023}\) & \(8.242\,{\scriptstyle\pm 0.051}\) & \(9.146\,{\scriptstyle\pm 0.005}\) & \(11.239\,{\scriptstyle\pm 0.022}\) & \(13.753\,{\scriptstyle\pm 0.086}\) \\
RFM & \(\boldsymbol{5.838\,{\scriptstyle\pm 0.004}}\) & \(\boldsymbol{6.132\,{\scriptstyle\pm 0.008}}\) & \(\underline{6.773\,{\scriptstyle\pm 0.057}}\) & \(\boldsymbol{8.960\,{\scriptstyle\pm 0.016}}\) & \(10.450\,{\scriptstyle\pm 0.069}\) & \(12.724\,{\scriptstyle\pm 0.324}\) \\
RDSB & \(6.162\,{\scriptstyle\pm 0.014}\) & \(6.546\,{\scriptstyle\pm 0.021}\) & \(\boldsymbol{6.753\,{\scriptstyle\pm 0.031}}\) & \(10.117\,{\scriptstyle\pm 0.010}\) & \(10.996\,{\scriptstyle\pm 0.011}\) & \(\underline{11.412\,{\scriptstyle\pm 0.010}}\) \\
\midrule
SSR-FM (ODE) & \(\underline{5.843\,{\scriptstyle\pm 0.003}}\) & \(6.508\,{\scriptstyle\pm 0.019}\) & \(7.444\,{\scriptstyle\pm 0.029}\) & \(\underline{9.099\,{\scriptstyle\pm 0.008}}\) & \(10.530\,{\scriptstyle\pm 0.014}\) & \(11.623\,{\scriptstyle\pm 0.074}\) \\
SSR-FM (SDE) & \(5.942\,{\scriptstyle\pm 0.003}\) & \(\underline{6.279\,{\scriptstyle\pm 0.010}}\) & \(6.994\,{\scriptstyle\pm 0.017}\) & \(9.400\,{\scriptstyle\pm 0.002}\) & \(\boldsymbol{10.330\,{\scriptstyle\pm 0.004}}\) & \(\boldsymbol{11.226\,{\scriptstyle\pm 0.043}}\) \\
\bottomrule
\end{tabular*}%
}
\end{table}

\textbf{EB in 50D and 100D.} Table~\ref{tab:C_singlecell_eb_high} shows that SSR-FM (SDE) is best at EB100D \(t_2\) and \(t_3\), reaching \(W_1=11.226\) at \(t_3\) compared with 11.412 for the strongest baseline, RDSB. SSR-FM (ODE) is second at EB100D \(t_1\). RFM is best at EB50D \(t_1\) and \(t_2\), with SSR-FM second through its ODE and SDE, respectively. At EB50D \(t_3\), RDSB has the lowest mean (6.753), followed by RFM (6.773) and SSR-FM (SDE, 6.994).

\subsection{Comparison with SF²M-Geo}\label{sec:C.7}

Following \citet{tong2024simulation}, we implement a graph-based SF²M-Geo baseline, using a graph approximation of the manifold heat kernel to construct the transport coupling and Euclidean Brownian bridge conditionals for score and flow matching. We compare it with SSR-FM on the curved surfaces, geographic and molecular datasets, and single-cell populations, using the same data and evaluation settings as above.

\begin{table}[htbp]
\centering
\caption{Comparison with SF²M-Geo on prescribed geometries (\(\downarrow\)). Real-data entries average five training seeds (0--4); surfaces use training seed~0 and five 512-sample evaluations. Geographic errors are in km; molecular errors use cosine--sine embedding units. Bold and underlining mark the lowest and second-lowest \(W_1\) among the four results in each row.}
\label{tab:C_sf2m_geo}
{\small
\setlength{\tabcolsep}{3pt}
\renewcommand{\arraystretch}{1.1}
\begin{tabular*}{\linewidth}{@{\extracolsep{\fill}}lrrrrrrrr@{}}
\toprule
 & \multicolumn{4}{c}{SSR-FM} & \multicolumn{4}{c}{SF²M-Geo} \\
\cmidrule(lr){2-5}\cmidrule(lr){6-9}
 & \multicolumn{2}{c}{ODE} & \multicolumn{2}{c}{SDE} & \multicolumn{2}{c}{ODE} & \multicolumn{2}{c}{SDE} \\
\cmidrule(lr){2-3}\cmidrule(lr){4-5}\cmidrule(lr){6-7}\cmidrule(lr){8-9}
Dataset & \(W_1\) & \(D_{\mathcal M}\) & \(W_1\) & \(D_{\mathcal M}\) & \(W_1\) & \(D_{\mathcal M}\) & \(W_1\) & \(D_{\mathcal M}\) \\
\midrule
Rolled saddle & \(\underline{0.115}\) & \(0.000\) & \(\boldsymbol{0.109}\) & \(0.000\) & \(0.665\) & \(0.623\) & \(0.676\) & \(0.638\) \\
Helicoid & \(\underline{0.083}\) & \(0.000\) & \(\boldsymbol{0.060}\) & \(0.000\) & \(1.955\) & \(0.023\) & \(1.941\) & \(0.130\) \\
NOAA & \(\boldsymbol{101.228}\) & \(0.004\) & \(\underline{101.284}\) & \(0.006\) & \(124.024\) & \(12.533\) & \(124.191\) & \(13.104\) \\
IBTrACS & \(\boldsymbol{119.722}\) & \(0.020\) & \(\underline{120.159}\) & \(0.011\) & \(130.581\) & \(16.683\) & \(134.986\) & \(28.927\) \\
ALA2 & \(\underline{0.314}\) & \(0.000\) & \(\boldsymbol{0.308}\) & \(0.000\) & \(0.508\) & \(0.105\) & \(0.480\) & \(0.098\) \\
Chignolin & \(2.129\) & \(0.000\) & \(\boldsymbol{1.985}\) & \(0.000\) & \(2.092\) & \(1.007\) & \(\underline{2.084}\) & \(0.970\) \\
\bottomrule
\end{tabular*}%
}
\end{table}

\begin{table}[htbp]
\centering
\caption{\(W_1\) comparison with SF²M-Geo on single-cell populations with data-estimated metrics (\(\downarrow\)). Means over five training seeds (0--4). Bold and underlining mark the best and second-best of the four results in each row.}
\label{tab:C_sf2m_geo_estimated}
{\small
\setlength{\tabcolsep}{6pt}
\renewcommand{\arraystretch}{1.1}
\begin{tabular*}{0.88\linewidth}{@{\extracolsep{\fill}}lrrrr@{}}
\toprule
Dataset & \multicolumn{2}{c}{SSR-FM} & \multicolumn{2}{c}{SF²M-Geo} \\
\cmidrule(lr){2-3}\cmidrule(lr){4-5}
 & ODE & SDE & ODE & SDE \\
\midrule
EMT (10D) & \(\boldsymbol{2.0977}\) & \(\underline{2.1000}\) & \(2.1232\) & \(2.1337\) \\
EB (10D) & \(\underline{1.5174}\) & \(\boldsymbol{1.5091}\) & \(1.5662\) & \(1.5764\) \\
EB (20D) & \(\underline{3.0991}\) & \(\boldsymbol{3.0834}\) & \(3.1148\) & \(3.1063\) \\
EB (50D) & \(6.5079\) & \(\boldsymbol{6.2795}\) & \(6.3620\) & \(\underline{6.3153}\) \\
EB (100D) & \(10.5303\) & \(\boldsymbol{10.3301}\) & \(10.4233\) & \(\underline{10.3495}\) \\
CITE-seq (50D) & \(\boldsymbol{5.9968}\) & \(\underline{6.0400}\) & \(6.1272\) & \(6.1615\) \\
\bottomrule
\end{tabular*}%
}
\end{table}

Overall, SSR-FM provides more accurate stochastic distribution prediction with both prescribed and data-estimated metrics, together with better adherence to the known manifolds (Tables~\ref{tab:C_sf2m_geo} and~\ref{tab:C_sf2m_geo_estimated}).

\subsection{Metric FM with Estimated and Analytic Metrics}\label{sec:C.8}

\begin{table}[htbp]
\centering
\caption{Held-out $W_1$ on the matrix groups in Section~\ref{sec:6.2}. All methods use training seed~1. Errors are averaged over $t=0.25,0.5,0.75$.}
\label{tab:C_mfm_metric_groups}
{\footnotesize
\setlength{\tabcolsep}{2.5pt}
\renewcommand{\arraystretch}{1.12}
\begin{tabular*}{\linewidth}{@{\extracolsep{\fill}}lccccccccccc@{}}
\toprule
 & \multicolumn{4}{c}{$SO(n)$, size $n$} & \multicolumn{4}{c}{$U(n)$, size $n$} & \multicolumn{3}{c}{$SO(14)$, ambient $D$} \\
\cmidrule(lr){2-5}\cmidrule(lr){6-9}\cmidrule(lr){10-12}
 & 5 & 10 & 15 & 32 & 5 & 10 & 15 & 32 & 196 & 1,000 & 10,000 \\
\midrule
Metric FM (LAND) & $0.537$ & $1.112$ & $1.505$ & $\underline{2.074}$ & $0.854$ & $1.611$ & $\underline{2.294}$ & $3.182$ & $1.327$ & $1.324$ & $1.387$ \\
Metric FM (analytic) & $\underline{0.453}$ & $\underline{1.015}$ & $\underline{1.408}$ & $2.146$ & $\underline{0.730}$ & $\underline{1.532}$ & $2.402$ & $\underline{3.040}$ & $\underline{1.250}$ & $\underline{1.246}$ & $\underline{1.326}$ \\
SSR-FM (SDE) & $\mathbf{0.116}$ & $\mathbf{0.233}$ & $\mathbf{0.271}$ & $\mathbf{0.336}$ & $\mathbf{0.192}$ & $\mathbf{0.268}$ & $\mathbf{0.295}$ & $\mathbf{0.353}$ & $\mathbf{0.263}$ & $\mathbf{0.264}$ & $\mathbf{0.322}$ \\
\bottomrule
\end{tabular*}%
}
\end{table}

\begin{table}[htbp]
\centering
\caption{Held-out errors on the geographic and molecular datasets in Section~\ref{sec:6.3}. Entries give the mean and sample SD over the same five training seeds (0--4). Geographic errors are in km and molecular errors are in cosine--sine embedding units.}
\label{tab:C_mfm_metric_real}
{\small
\setlength{\tabcolsep}{3pt}
\renewcommand{\arraystretch}{1.1}
\begin{tabular*}{\linewidth}{@{\extracolsep{\fill}}llcccc@{}}
\toprule
 & & \multicolumn{2}{c}{Metric FM} & \multicolumn{2}{c}{SSR-FM} \\
\cmidrule(lr){3-4}\cmidrule(lr){5-6}
Dataset & Metric & LAND & Analytic & ODE & SDE \\
\midrule
NOAA & $W_1$ & $133.619\,{\scriptstyle\pm 45.657}$ & $112.773\,{\scriptstyle\pm 1.234}$ & $\mathbf{101.228}\,{\scriptstyle\pm 0.588}$ & $\underline{101.284}\,{\scriptstyle\pm 0.582}$ \\
 & $D_{\mathcal M}$ & $24.196\,{\scriptstyle\pm 26.790}$ & $\mathbf{0.000}\,{\scriptstyle\pm 0.000}$ & $\underline{0.004}\,{\scriptstyle\pm 0.000}$ & $0.006\,{\scriptstyle\pm 0.000}$ \\
\addlinespace[2pt]
IBTrACS & $W_1$ & $151.933\,{\scriptstyle\pm 49.275}$ & $126.792\,{\scriptstyle\pm 0.197}$ & $\mathbf{119.722}\,{\scriptstyle\pm 0.425}$ & $\underline{120.159}\,{\scriptstyle\pm 0.415}$ \\
 & $D_{\mathcal M}$ & $30.042\,{\scriptstyle\pm 35.505}$ & $\mathbf{0.000}\,{\scriptstyle\pm 0.000}$ & $0.020\,{\scriptstyle\pm 0.000}$ & $\underline{0.011}\,{\scriptstyle\pm 0.000}$ \\
\addlinespace[2pt]
ALA2 & $W_1$ & $0.629\,{\scriptstyle\pm 0.195}$ & $0.396\,{\scriptstyle\pm 0.060}$ & $\underline{0.314}\,{\scriptstyle\pm 0.004}$ & $\mathbf{0.308}\,{\scriptstyle\pm 0.004}$ \\
 & $D_{\mathcal M}$ & $0.292\,{\scriptstyle\pm 0.122}$ & $\mathbf{0.000}\,{\scriptstyle\pm 0.000}$ & $\mathbf{0.000}\,{\scriptstyle\pm 0.000}$ & $\mathbf{0.000}\,{\scriptstyle\pm 0.000}$ \\
\addlinespace[2pt]
Chignolin & $W_1$ & $\underline{2.097}\,{\scriptstyle\pm 0.130}$ & $2.177\,{\scriptstyle\pm 0.126}$ & $2.129\,{\scriptstyle\pm 0.013}$ & $\mathbf{1.985}\,{\scriptstyle\pm 0.007}$ \\
 & $D_{\mathcal M}$ & $0.765\,{\scriptstyle\pm 0.175}$ & $\mathbf{0.000}\,{\scriptstyle\pm 0.000}$ & $\mathbf{0.000}\,{\scriptstyle\pm 0.000}$ & $\mathbf{0.000}\,{\scriptstyle\pm 0.000}$ \\
\bottomrule
\end{tabular*}%
}
\end{table}

%% file: appendices/D_scalable_approximation.tex
\setcounter{table}{0}
\renewcommand{\thetable}{D\arabic{table}}
\renewcommand{\theHtable}{D.\arabic{table}}

\section{Scalable Coupling and Conditional Computation}\label{sec:D}

Computing a geometric path and its full action Hessian for every endpoint pair is costly for large, high-dimensional populations. The single-cell experiments therefore combine blockwise sparse coupling with a local quadratic approximation to the conditional covariance and endpoint prefactor. We describe the sparse computation, derive the local quadratic covariance and prefactor, and evaluate the approximation in a controlled EB50D comparison. The LAND metric is still spatially varying; its definition is unchanged from \eqref{eq:C_land_metric}.

\subsection{Scalable Preprocessing and Sampling}\label{sec:D.1}

For each pair of neighbouring training snapshots, we independently shuffle the two populations and form paired minibatches with at most \(M\) samples from each population.

Within each minibatch, we select candidate source--target edges using squared coordinate distances. We keep the \(r\) highest-weight connections for each source and target in an entropic OT plan, together with the nonzero edges of an exact OT plan to preserve feasibility. Only these selected edges, denoted by \(\mathcal E_b\), require geometric path and prefactor computations. Sparse Sinkhorn then assigns their transport probabilities using the Riemannian costs. Algorithm~\ref{alg:scalable} summarizes the procedure and conditional sampling.

\begin{algorithm}[!t]
\caption{Scalable preprocessing and conditional sampling}\label{alg:scalable}
\begin{algorithmic}[1]
\Require Source \(\{x_i\}_{i=1}^{N_0}\), target \(\{y_j\}_{j=1}^{N_1}\), metric \(G\), and interval noise \(\varepsilon\).
\Require Minibatch cap \(M\), candidate count \(r\), and marginal tolerance \(\delta_{\mathrm{OT}}\).
\Statex \textbf{Preprocessing:}
\State Independently shuffle the populations and form paired minibatches of size at most \(M\).
\For{each paired minibatch \(b\)}
\State Select the \(r\) highest-weight edges per source and target from coordinate-space entropic OT.
\State Add the nonzero edges of exact coordinate-space OT to obtain \(\mathcal E_b\).
\For{each \((i,j)\in\mathcal E_b\)}
\State Minimize \(S_{g,h}(x_i,\mathbf x_h,y_j)\); store the path \(\gamma_h^{ij}\) and action \(S_{ij}\).
\State Compute segment metrics \(\overline G_k^{ij}\) and store cumulative \(A_t^{ij}\) using \eqref{eq:D.2}--\eqref{eq:D.3}.
\State \(\widetilde C_{ij}\leftarrow S_{ij}-\frac{\varepsilon}{2}\log\widetilde\Delta_{ij}\), with \(\widetilde\Delta_{ij}\) from \eqref{eq:D.4}.
\EndFor
\State Solve \eqref{eq:D.1} to tolerance \(\delta_{\mathrm{OT}}\); store \(\widehat\pi_b\) and \(w_b=n_b/N_0\).
\EndFor
\Statex \textbf{Conditional sampling:}
\State Sample \(b\) with probability \(w_b\), then \(z=(x_i,y_j)\sim\widehat\pi_b\).
\State Sample a local training time \(t\) and \(\xi\sim\mathcal N(0,I)\).
\State Evaluate \(\gamma_t(z)\), \(\widetilde\Sigma_t(z)\), and \(\partial_t\widetilde\Sigma_t(z)\) as in Section~\ref{sec:D.2}.
\State \(x\leftarrow\gamma_t(z)+\sqrt{\varepsilon}\,\widetilde\Sigma_t(z)^{1/2}\xi\).
\State \Return \(t,x\) and the flow/score targets \eqref{eq:4.6}--\eqref{eq:4.7}, using \(\widetilde\Sigma_t\).
\end{algorithmic}
\end{algorithm}

For a minibatch with \(n_b\) source and \(m_b\) target samples, set \(a_i=1/n_b\) and \(b_j=1/m_b\). For each selected edge, let \(S_{ij}\) be the numerically minimized Brownian action and \(\widetilde\Delta_{ij}\) the prefactor from Section~\ref{sec:D.2}. The sparse coupling solves

\[
\begin{aligned}
\widetilde C_{ij}&=S_{ij}-\frac{\varepsilon}{2}\log\widetilde\Delta_{ij},\\
\widehat\pi_b&=\underset{\substack{\pi\mathbf1=a,\;\pi^\top\mathbf1=b,\;\pi\ge0\\
\operatorname{supp}(\pi)\subseteq\mathcal E_b}}{\arg\min}
\sum_{(i,j)\in\mathcal E_b}\left[\pi_{ij}\widetilde C_{ij}
+\varepsilon\pi_{ij}(\log\pi_{ij}-1)\right].
\end{aligned}
\tag{D.1}\label{eq:D.1}
\]

We solve \eqref{eq:D.1} by log-domain sparse Sinkhorn scaling to a prescribed maximum absolute marginal residual \(\delta_{\mathrm{OT}}\), using dual L-BFGS refinement when needed. Endpoint pairs are sampled according to the resulting transport probabilities, not uniformly over the selected edges.

A block containing \(n_b\) of the \(N_0\) source cells is sampled with probability \(w_b=n_b/N_0\). Thus \(\widehat\pi=\sum_b w_b\widehat\pi_b\) preserves uniform source weights, while each target cell in block \(b\) has weight \(w_b/m_b\). Integer block sizes can make the latter differ slightly from globally uniform target weights. The result is a mixture of balanced block couplings, not the full-support global entropic OT solution.

\subsection{Local Quadratic Covariance and Prefactor}\label{sec:D.2}

This section derives the covariance and endpoint prefactor used in Algorithm~\ref{alg:scalable}. The approximation preserves the optimized mean path while avoiding formation and inversion of the full action Hessian.

For a retained endpoint pair, we minimize the midpoint discretization of \(S_g=E_g/2\) using the original action and its exact first derivatives. On the grid \(0=t_0<\cdots<t_{K+1}=1\), write \(h_k=t_{k+1}-t_k\) and let \(x_{t_k,h}^\star\) denote the resulting path. Evaluate

\[
\begin{aligned}
\overline G_k&=G\!\left(\frac{x_{t_k,h}^\star+x_{t_{k+1},h}^\star}{2}\right),\\
Q_h(\eta)&=\frac12\sum_{k=0}^{K}
\frac{(\eta_{k+1}-\eta_k)^\top\overline G_k(\eta_{k+1}-\eta_k)}{h_k},
\end{aligned}
\tag{D.2}\label{eq:D.2}
\]

where \(\eta_0=\eta_{K+1}=0\). The matrices \(\overline G_k\) vary along the path. Unlike the full action Hessian, \(Q_h\) omits derivatives of \(G\) with respect to the fluctuating coordinates; it does not change the action used to optimize the mean path.

Let \(\overline G(s)=\overline G_k\) on \([t_k,t_{k+1})\) and define the integrated cometric

\[
A_t=\int_0^t\overline G(s)^{-1}\,\mathrm ds,
\qquad
\widetilde\Sigma_{t,h}=A_t-A_tA_1^{-1}A_t.
\tag{D.3}\label{eq:D.3}
\]

To obtain \eqref{eq:D.3}, take independent Gaussian increments with covariances \(\varepsilon h_k\overline G_k^{-1}\) and condition their sum to be zero. Gaussian conditioning gives covariance \(\varepsilon\widetilde\Sigma_{t,h}\); at grid nodes this is exactly the corresponding block of \(\varepsilon(\nabla^2 Q_h)^{-1}\). Between nodes, the same formula uses the piecewise-constant cometric and a linearly interpolated mean path. It requires only \(d\times d\) matrix operations rather than inversion of the full \(Kd\times Kd\) action Hessian.

The boundary Schur precision of the same quadratic form is \(A_1^{-1}\). We therefore use the consistent endpoint prefactor

\[
\widetilde\Delta(x_0,x_1)
=\frac{\det(A_1)^{-1}}{\sqrt{|G(x_0)|\,|G(x_1)|}}.
\tag{D.4}\label{eq:D.4}
\]

For diagonal LAND, write \(A_t=\operatorname{diag}(a_1(t),\ldots,a_d(t))\) and \(\overline G(t)=\operatorname{diag}(\overline g_1(t),\ldots,\overline g_d(t))\). Then the covariance and its time derivative reduce to

\[
\begin{aligned}
\widetilde\Sigma_{t,h}^{jj}
&=a_j(t)\left(1-\frac{a_j(t)}{a_j(1)}\right),\\
\partial_t\widetilde\Sigma_{t,h}^{jj}
&=\overline g_j(t)^{-1}\left(1-\frac{2a_j(t)}{a_j(1)}\right).
\end{aligned}
\tag{D.5}\label{eq:D.5}
\]

We substitute these quantities into the Gaussian sampler and flow/score targets \eqref{eq:4.5}--\eqref{eq:4.7}. The derivative is taken within each segment; grid knots have zero probability under continuous time sampling. The Riemannian-volume score correction and the coordinate It\^o drift still use the original \(G(x)\). For a constant metric, \eqref{eq:D.3} gives \(\widetilde\Sigma_{t,h}=t(1-t)G^{-1}\) and \eqref{eq:D.4} gives \(\widetilde\Delta=1\). For a varying metric, this computational approximation is distinct from the full action-Hessian construction and does not automatically inherit its small-noise guarantee. The single-cell implementation uses four equal path segments.

\subsection{Controlled Approximation Study on EB50D}\label{sec:D.3}

\textbf{Setting.} We evaluate the scalable construction on the EB data in 50 dimensions, withholding the middle snapshot at \(t=0.5\). The 13,541 training cells define the same LAND metric and 49 paired minibatches, with minibatch cap \(M=256\) and candidate count \(r=32\). This controlled study fixes \(\beta=0.02\) and four action segments across all variants. We vary two choices: the covariance and endpoint prefactor (Full Hessian or Quadratic), and the endpoint-pair support (full or sparse). Full Hessian uses the complete action-Hessian construction; Quadratic uses \eqref{eq:D.3}--\eqref{eq:D.4}. Full support contains all endpoint pairs within each minibatch, not a global coupling over all cells; sparse support retains the selected pairs in Algorithm~\ref{alg:scalable}. All variants minimize the same action under the same metric. Both sparse variants enter the coupling comparison, while the prediction comparison includes Full Hessian with full support and Quadratic with full or sparse support.

\textbf{Coupling comparison.} To isolate pure sparsification, we compare the full and sparse supports separately under each fixed endpoint kernel. Let \(\pi_b^{\mathrm{full}}\) and \(\pi_b^{\mathrm{sp}}\) be the normalized plans in minibatch \(b\), with zero mass assigned to omitted pairs. We use the training sampling weights: minibatch source mass \(w_b\) multiplied by its observation-interval duration \(\Delta t_b\). Total variation (TV) and the probability overlap are

\[
\begin{aligned}
\mathrm{TV}_b
&=\frac12\sum_{i,j}|(\pi_b^{\mathrm{sp}})_{ij}-(\pi_b^{\mathrm{full}})_{ij}|,
\qquad
\omega_b=\frac{\Delta t_b w_b}{\sum_c\Delta t_c w_c},\\
\operatorname{Overlap}
&=\sum_b\omega_b\sum_{i,j}\min\{(\pi_b^{\mathrm{sp}})_{ij},(\pi_b^{\mathrm{full}})_{ij}\}
=1-\sum_b\omega_b\mathrm{TV}_b.
\end{aligned}
\tag{D.6}\label{eq:D.6}
\]

The factor \(1/2\) counts redistributed probability mass only once. Overlap measures the shared mass of the training endpoint-pair distributions, rather than the fraction of common edges or the coincidence rate of independent draws. It is computed directly from the plans and reported as a percentage. Each sparse plan is compared with its own full-support reference using the same kernel and minibatch partition.

\begin{table}[htbp]
\centering
\caption{EB50D approximation study. Each row specifies the covariance/prefactor construction and pair support. Overlap compares each sparse coupling with its own full-support reference under the same kernel, as defined in \eqref{eq:D.6}. Held-out \(W_1\) at \(t=0.5\) is the mean \(\pm\) SD over five 512-cell evaluations from one matched training run per evaluated construction. The sparse Full Hessian variant is evaluated only for coupling overlap.}
\label{tab:D_eb50_comparison}
\begingroup
\newcommand{\cval}[2]{\(#1\,{\scriptstyle\pm #2}\)}
\small
\renewcommand{\arraystretch}{1.1}
\begin{tabular*}{\linewidth}{@{\extracolsep{\fill}}lccr@{}}
\toprule
Covariance / prefactor & Pair support & Overlap (\%) \(\uparrow\) & \(W_1\downarrow\) \\
\midrule
Full Hessian & Full & Reference & \cval{7.056}{0.053} \\
Full Hessian & Sparse & 99.85 & --- \\
\midrule
Quadratic & Full & Reference & \cval{7.101}{0.049} \\
Quadratic & Sparse & 99.70 & \cval{7.099}{0.047} \\
\bottomrule
\end{tabular*}
\endgroup
\end{table}

Table~\ref{tab:D_eb50_comparison} shows high coupling overlap (99.70\%--99.85\%) and similar held-out \(W_1\) across the three constructions. These EB50D results support the approximation as a practical way to accelerate geometric preprocessing on real data through sparse edge selection and local quadratic computation, while retaining comparable interpolation accuracy.

%% file: appendices/E_ablation_studies.tex
\setcounter{table}{0}
\renewcommand{\thetable}{E\arabic{table}}
\renewcommand{\theHtable}{E.\arabic{table}}

\section{Ablation Studies}\label{sec:E}

\setcounter{figure}{0}
\renewcommand{\thefigure}{E\arabic{figure}}
\renewcommand{\theHfigure}{E.\arabic{figure}}

These controls ask three questions: when does the full conditional covariance improve interpolation, does its benefit already appear before field learning, and can the volume correction \(J\) change endpoint pairings? Tables~\ref{tab:E1} and~\ref{tab:E2} keep the coupling fixed to isolate conditional and sampling choices; Sections~\ref{sec:E.3} and~\ref{sec:E.4} instead vary the endpoint kernel. Appendix~\ref{sec:D} separately examines the scalable coupling approximation.

\subsection{Conditional Covariance and Deterministic Controls}\label{sec:E.1}

On Saddle, Helicoid, IBTrACS, and EB10D, we hold the metric, mean paths, endpoint coupling, initialization, and pair/time draws fixed. We replace the full-action-Hessian covariance by either
\[
\Sigma_t^{\mathrm{loc}}=t(1-t)G(\gamma_t)^{-1},
\qquad
\Sigma_t^{\mathrm{quad}}=A_t-A_tA_1^{-1}A_t,
\tag{E.1}\label{eq:E.1}
\]
where \(A_t\) is the integrated cometric in \eqref{eq:D.3}, and update the flow and score targets consistently. Both covariance replacements retain SDE sampling. Geodesic FM is a different control: it is separately trained on the same coupled mean paths without conditional noise or score matching, rather than using the independent endpoint pairs of the RFM baseline. SSR-FM (ODE) integrates only the flow field of the same trained model as SSR-FM (SDE), without retraining on deterministic targets.

Each variant uses two matched 20,000-update runs. The surface tasks use \(\varepsilon=0.1\); IBTrACS and EB10D use \(\beta=0.005\). EB10D retains full action Hessians on the shared sparse support. The IBTrACS ablation uses great-circle transport plus normal deviation in km, rather than the main comparison's chord distance.

\begin{table}[htbp]
\centering
\caption{Controlled field-training ablations. Hidden-time \(W_1\), averaged over two training runs, with sample SD. All rows use the same endpoint coupling and mean paths. Lower is better; bold and underlining indicate the best and second-best means before rounding.}
\label{tab:E1}
\begingroup
\newcommand{\eval}[2]{\(#1\,{\scriptstyle\pm #2}\)}
\newcommand{\ebest}[2]{\(\boldsymbol{#1\,{\scriptstyle\pm #2}}\)}
\newcommand{\esecond}[2]{\(\underline{#1\,{\scriptstyle\pm #2}}\)}
\small
\renewcommand{\arraystretch}{1.1}
\begin{tabular*}{\linewidth}{@{\extracolsep{\fill}}lcccc@{}}
\toprule
Conditional / sampler & Saddle & Helicoid & IBTrACS (km) & EB10D \\
\midrule
Local-metric covariance & \eval{0.1122}{0.0051} & \eval{0.0993}{0.0045} & \eval{119.644}{0.712} & \eval{1.5171}{0.0091} \\
Quadratic covariance & \ebest{0.1106}{0.0050} & \eval{0.0984}{0.0057} & \eval{119.644}{0.712} & \eval{1.5167}{0.0107} \\
Geodesic FM & \eval{0.1231}{0.0002} & \esecond{0.0798}{0.0012} & \esecond{119.200}{0.865} & \ebest{1.5157}{0.0013} \\
\midrule
SSR-FM (ODE) & \eval{0.1149}{0.0002} & \eval{0.0802}{0.0009} & \ebest{119.190}{0.785} & \eval{1.5243}{0.0105} \\
SSR-FM (SDE) & \esecond{0.1110}{0.0042} & \ebest{0.0678}{0.0019} & \eval{119.644}{0.712} & \esecond{1.5160}{0.0102} \\
\bottomrule
\end{tabular*}
\endgroup
\end{table}

The full action-Hessian covariance gives comparable results to the simpler covariance models on Saddle, IBTrACS, and EB10D, and substantially improves interpolation on Helicoid. There, it reduces \(W_1\) from 0.0984 (quadratic) to 0.0678, a 31.1\% reduction, with the same ordering in both runs. Since the coupling and mean paths are held fixed, this improvement highlights the contribution of the conditional covariance to recovering intermediate distributions.

The full SDE also improves over separately trained Geodesic FM on both surfaces. For the same trained SSR-FM model, SDE sampling reduces Helicoid \(W_1\) from 0.0802 (ODE) to 0.0678. Taken together with the results in Sections~\ref{sec:6.3} and~\ref{sec:6.4}, these comparisons show an overall benefit from stochastic SDE reconstruction: it improves distribution matching on both molecular datasets and all four EB representations, although ODE sampling gives slightly lower errors on some datasets.

\subsection{Conditional Accuracy before Field Learning}\label{sec:E.2}

We assess the contribution of the conditional construction to the Helicoid gain independently of field learning. We directly draw midpoint samples from the same coupling and mean paths using the full, local-metric, or quadratic covariance; the geodesic-mean control removes the fluctuation term. No neural network is used. The two surfaces use \(\varepsilon=0.1\) and 32 action segments, and the numerical Brownian reference is matched to the same 256 empirical endpoints per distribution. We compare raw-embedding \(W_1\). As a sampling control, we also compute \(W_1\) between two independent sample sets drawn from the same numerical Brownian reference.

\begin{table}[htbp]
\centering
\caption{Direct midpoint sampling without a neural network. \(W_1\) to the numerical Brownian reference with matched empirical endpoints; mean and sample SD over two Monte Carlo seeds, each averaging five 512-sample comparisons. Bold and underlining rank only the four direct constructions. The last row compares two independent sample sets from the same reference.}
\label{tab:E2}
\begingroup
\newcommand{\eval}[2]{\(#1\,{\scriptstyle\pm #2}\)}
\newcommand{\ebest}[2]{\(\boldsymbol{#1\,{\scriptstyle\pm #2}}\)}
\newcommand{\esecond}[2]{\(\underline{#1\,{\scriptstyle\pm #2}}\)}
\small
\renewcommand{\arraystretch}{1.1}
\begin{tabular*}{0.85\linewidth}{@{\extracolsep{\fill}}lcc@{}}
\toprule
Construction & Saddle & Helicoid \\
\midrule
Local-metric covariance & \eval{0.0815}{0.0010} & \eval{0.0947}{0.0013} \\
Quadratic covariance & \ebest{0.0807}{0.0008} & \eval{0.0916}{0.0011} \\
Geodesic mean only & \eval{0.0938}{0.0025} & \esecond{0.0837}{0.0004} \\
\midrule
Full action Hessian & \esecond{0.0811}{0.0011} & \ebest{0.0640}{0.0004} \\
\midrule
Independent reference samples & \eval{0.0796}{0.0022} & \eval{0.0403}{0.0017} \\
\bottomrule
\end{tabular*}
\endgroup
\end{table}

Direct sampling with the full covariance reduces Helicoid \(W_1\) from 0.0916 (quadratic) to 0.0640, a 30.1\% reduction, with the same ordering in both Monte Carlo seeds. On Saddle, the full and quadratic covariances give similar values (0.0811 and 0.0807), close to the 0.0796 obtained from two independent sets of reference samples. The agreement between Tables~\ref{tab:E1} and~\ref{tab:E2} shows that the Helicoid improvement originates in the conditional construction and is retained after field learning.

\subsection{Volume Correction and Endpoint Pairing}\label{sec:E.3}

Endpoint marginal matching alone cannot reveal the effect of \(J\), since balanced couplings share those marginals. We therefore compare the pairings induced by the distance-only kernel \(K^{\mathrm{dist}}_{ij}=\exp[-d_g(x_i,y_j)^2/(2\varepsilon)]\), the corrected kernel \(K^J_{ij}=K^{\mathrm{dist}}_{ij}J(x_i,y_j)^{-1/2}\), and an independent Brownian heat kernel. Geometry, endpoints, marginal weights, and noise are identical, and no neural field is trained. The diagnostics are conditional destination distributions and full-plan \(\operatorname{TV}(\pi,\pi^{\mathrm{heat}})=\tfrac12\sum_{ij}|\pi_{ij}-\pi^{\mathrm{heat}}_{ij}|\).

As in Appendix~\ref{sec:B.4}, take orthonormal tangent coordinates \(\eta\) at \(x\) and set \(y=\operatorname{Exp}_x(\eta)\). Then

\[
J(x,y)=\sqrt{|G(y)|}\left|\det D_\eta\operatorname{Exp}_x(\eta)\right|,
\qquad \mathrm d\mu_g(y)=J(x,y)\,\mathrm d\eta.
\tag{E.2}\label{eq:E.2}
\]

Thus \(J\) measures volume expansion of the exponential map, not an arbitrary coordinate Jacobian; the Van Vleck--Morette determinant is \(J^{-1}\). Distance determines the minimum action, whereas \(J^{-1/2}\) accounts for the leading effect of transverse geometric fluctuations on transition density. At equal action, expansion (\(J>1\)) lowers the heat-kernel prefactor and compression (\(J<1\)) raises it. This is the classical heat-kernel correction used in \eqref{eq:4.1}, not an additional fitted parameter.

The correction matters only through its nonseparable endpoint dependence. Positive Sinkhorn row and column scalings cancel from every \(2\times2\) cross ratio, giving

\[
\log\frac{\widehat\pi^J_{11}\widehat\pi^J_{22}}
{\widehat\pi^J_{12}\widehat\pi^J_{21}}
=-\frac{e_{11}+e_{22}-e_{12}-e_{21}}{\varepsilon}
-\frac12\log\frac{J_{11}J_{22}}{J_{12}J_{21}},
\qquad e_{ij}=\frac12d_g(x_i,y_j)^2.
\tag{E.3}\label{eq:E.3}
\]

If \(\log J(x_i,y_j)=a_i+b_j\), the correction is absorbed by these scalings and does not change the balanced coupling. Otherwise it can reverse a pairing preference when the competing actions are close. It need not dominate a fixed, well-separated action gap as \(\varepsilon\downarrow0\).

\begin{figure}[htbp]
\centering
\includegraphics[width=0.78\linewidth,trim=20bp 0bp 22bp 2bp,clip]{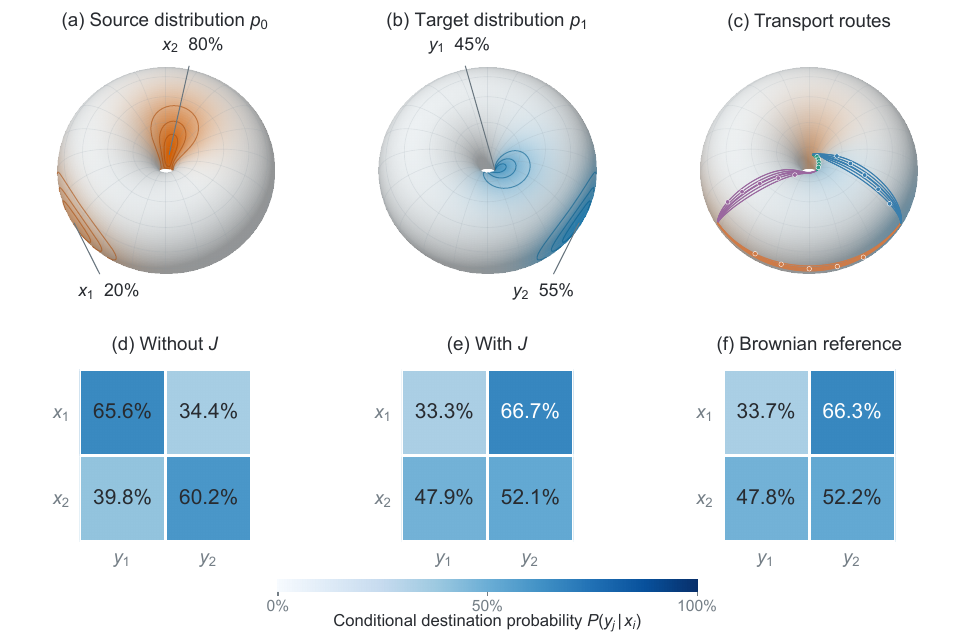}
\caption{Endpoint distributions and transport routes for the ring-torus \(J\) control. (a,b) Source and target masses, broadened into coloured patches with contours for display only; the couplings use the original atomic endpoints. (c) Saved endpoint geodesics with narrow deterministic curve bundles and particle markers for illustration. Colours distinguish endpoint pairs; no stochastic fluctuations are shown. (d--f) Conditional destination probabilities \(P(y_j\mid x_i)=\pi_{ij}/p_0(\{x_i\})\) from the original plans, on a common 0--100\% colour scale.}
\label{fig:E_torus}
\end{figure}

The ring torus has major radius 1.15, minor radius 1, and metric \(G=\operatorname{diag}(1,(1.15+\cos\theta)^2)\) in minor/major angular coordinates \((\theta,\phi)\). At \(\varepsilon=0.5\), we use
\[
\begin{aligned}
x_1&=(0,-a),&x_2&=(2.8,1.8+a),\\
y_1&=(2.8,1.8-a),&y_2&=(0,a),
\qquad a=1.0069977511350234.
\end{aligned}
\tag{E.4}\label{eq:E.4}
\]
Figure~\ref{fig:E_torus} visualizes the endpoint masses and connecting routes alongside the conditional destination probabilities. The reference comes from an independent Fourier-spectral Brownian heat-kernel calculation. Including \(J\) changes \(P(y_2\mid x_1)\) from 34.40\% to 66.69\%, close to the reference 66.29\%, and reduces full-plan TV from 0.127565 to 0.001616. Thus the correction recovers a pairing preference that distance alone reverses; it is not merely a normalization that disappears under balancing. This is a constructed example selected to expose the correction: the outer-equator path reaches 94\% of its first conjugate length, so it does not establish uniform accuracy near conjugate points.

\subsection{Analytic Verification of the Volume Correction}\label{sec:E.4}

An analytic counterpart removes the need for a numerical heat-kernel reference. We use the four-dimensional product of hyperbolic three-space with curvature \(-1\) and a flat line. In Poincaré ball coordinates, the manifold and metric are

\[
\begin{aligned}
\mathcal M&=\mathbb H^3_{-1}\times\mathbb R
=\{(u,z)\in\mathbb R^3\times\mathbb R:\|u\|<1\},\\
G(u,z)&=\operatorname{diag}\!\left(\frac{4}{(1-\|u\|^2)^2}I_3,\,1\right).
\end{aligned}
\tag{E.5}\label{eq:E.5}
\]

Let \(h(s)=(\tanh(s/2),0,0)\) be a unit-speed hyperbolic geodesic and \(F(s,z)=(h(s),z)\). The source and target distributions each put equal mass on two opposite corners of a rectangle:

\[
\begin{gathered}
x_1=F(-1.5,-1.51),\qquad x_2=F(1.5,1.51),\\
y_1=F(-1.5,1.51),\qquad y_2=F(1.5,-1.51),\\
p_0=\tfrac12(\delta_{x_1}+\delta_{x_2}),\qquad
p_1=\tfrac12(\delta_{y_1}+\delta_{y_2}).
\end{gathered}
\tag{E.6}\label{eq:E.6}
\]

The section \(F(\mathbb R^2)\) has induced metric \(\mathrm ds^2+\mathrm dz^2\), but the Brownian reference evolves on the full four-dimensional manifold. Same-index pairs therefore differ by 3.02 along the flat factor, whereas cross-index pairs differ by 3 along the hyperbolic factor.

We fix \(\varepsilon=0.1\). For \(x=(u,z)\), \(y=(v,w)\), and \(r=d_{\mathbb H}(u,v)\), the volume correction and exact transition density are

\[
J(x,y)=\left(\frac{\sinh r}{r}\right)^2,\qquad
k_\varepsilon^g(x,y)=\frac{e^{-\varepsilon/2}}{(2\pi\varepsilon)^2}
\exp\!\left[-\frac{r^2+(z-w)^2}{2\varepsilon}\right]\frac{r}{\sinh r},
\tag{E.7}\label{eq:E.7}
\]

with both ratios defined by continuity at \(r=0\). The heat kernel follows by multiplying the hyperbolic heat kernel (\citealp{vazquez2022hyperbolic}) by the one-dimensional Euclidean heat kernel. Hence \(K^J\) and the exact kernel differ only by an endpoint-independent factor and give the same balanced coupling.

For equal two-point marginal weights and a symmetric kernel \(K=\left(\begin{smallmatrix}A&B\\B&A\end{smallmatrix}\right)\), both row sums equal \(A+B\), so \(\widehat\pi=K/[2(A+B)]\). This gives the analytic probabilities in Table~\ref{tab:E3} without an iterative solver.

\begin{table}[htbp]
\centering
\caption{Analytic hyperbolic-product coupling. Each row reports conditional probabilities from \(x_1\); symmetry gives the other source row by exchanging the destinations. TV uses the full balanced plan. Values are analytic, with no training or Monte Carlo error.}
\label{tab:E3}
{\small
\renewcommand{\arraystretch}{1.1}
\begin{tabular}{@{}lrrr@{}}
\toprule
Kernel & \(P(y_1\mid x_1)\) & \(P(y_2\mid x_1)\) & TV to exact heat \\
\midrule
Without \(J\) & 35.3886\% & 64.6114\% & 0.292630 \\
With \(J\) & 64.6516\% & 35.3484\% & 0 \\
Exact heat kernel & 64.6516\% & 35.3484\% & 0 \\
\bottomrule
\end{tabular}%
}
\end{table}

Although the hyperbolic pairing is slightly shorter, volume expansion makes the flat-direction pairing more probable under the Brownian reference. The correction recovers this preference exactly in this analytic control, not necessarily on general manifolds.

%% file: appendices/F_estimated_geometry.tex
\setcounter{table}{0}
\renewcommand{\thetable}{F\arabic{table}}
\renewcommand{\theHtable}{F.\arabic{table}}

\section{Comparison of Different Metric Estimators}\label{sec:F}

\setcounter{figure}{0}
\renewcommand{\thefigure}{F\arabic{figure}}
\renewcommand{\theHfigure}{F.\arabic{figure}}

SSR-FM starts from a metric and can therefore use estimators beyond diagonal LAND. We examine two alternatives with non-diagonal local geometry, then evaluate image interpolation using a learned metric in a VAE representation.

\subsection{Metric Estimators}\label{sec:F.1}

\textbf{Metric matching.} Riemannian metric matching learns the local carré du champ matrix from Gaussian-perturbed data using sample-wise regression (\citealp{bamberger2026riemannianmetricmatchingscalable}). We use the authors' ordinary conditional metric-matching objective and positive-semidefinite factorization \(\Gamma_\theta(x)=U_\theta(x)^\top U_\theta(x)\). Its low-rank parameterization captures interactions between coordinates. We complete the cometric with \(\delta I\), with \(\delta=0.05\), and normalize its mean trace per coordinate over the training observations before setting \(G\) to its inverse.

\textbf{Denoiser Jacobian.} A Gaussian conditional-mean denoiser \(D_\sigma(y)=\mathbb E[X\mid X+\sigma Z=y]\) satisfies \(J_{D_\sigma}(y)=\operatorname{Cov}(X\mid X+\sigma Z=y)/\sigma^2\). This connects its Jacobian to local tangent geometry (\citealp{kharitenko2025landing}). We train a denoiser by regression to clean observations and define the positive-definite cometric
\[
G^{-1}(x)=\frac{\tfrac12[\operatorname{sym}J_{D_\sigma}(x)]_++0.05I}{a},
\qquad
a=\frac1{N_{\mathrm{tr}}D}\sum_{x\in\mathcal X_{\mathrm{tr}}}
\operatorname{tr}\!\left(\tfrac12[\operatorname{sym}J_{D_\sigma}(x)]_++0.05I\right).
\]
Here \([\cdot]_+\) clips negative eigenvalues and \(a\) fixes the mean cometric trace. The factor \(1/2\) aligns the covariance scale with the metric-matching convention. This is our adaptation of the Jacobian geometry, rather than a reproduction of the original paper's optimization algorithms. Ordinary metric matching also includes a conditional-mean-offset term, so the two estimators need not agree at finite noise.

\subsection{Single-Cell Interpolation}\label{sec:F.2}

We replace only the metric construction in SSR-FM and retain the standardized observations, bridge-noise multiplier \(\beta=0.005\), 20,000 field updates, and 640-step SDE sampling. Each metric is fitted using the training snapshots of the corresponding fold: EB and EMT withhold the third snapshot, while CITE-seq withholds the second. Metric and denoiser fitting use 20,000 updates, batch size 512, and learning rate \(10^{-4}\). The corruption scale is sampled log-uniformly between \(h_0/2\) and \(2h_0\), where \(h_0\) is determined from training observations; this is separate from the bridge-noise multiplier.

Repeated forward evaluations and spatial differentiation of the metric-matching network are computationally expensive during path construction. We therefore approximate the learned cometric in the single-cell runs: we evaluate it once at selected training-data locations and cache the resulting matrices. At each query location, we average the cached matrices with positive Gaussian weights that sum to one, then invert this average to obtain the metric. Numerical paths and spatial derivatives are computed from this smooth interpolated field. We retain the sparse coupling and local quadratic conditional construction in Appendix~\ref{sec:D}. Table~\ref{tab:F_metrics} uses all generated and held-out cells and exact Euclidean \(W_1/W_2\) in the same standardized coordinates, from one matched training seed.

\begin{table}[htbp]
\centering
\caption{SSR-FM with alternative data-estimated metrics. Lower is better; all rows use the same SDE sampling and held-out populations.}
\label{tab:F_metrics}
{\footnotesize
\setlength{\tabcolsep}{3pt}
\renewcommand{\arraystretch}{1.12}
\begin{tabular*}{\linewidth}{@{\extracolsep{\fill}}lcccccccccc@{}}
\toprule
 & \multicolumn{2}{c}{EMT (10D)} & \multicolumn{2}{c}{EB (10D)} & \multicolumn{2}{c}{EB (50D)} & \multicolumn{2}{c}{EB (100D)} & \multicolumn{2}{c}{CITE (50D)} \\
\cmidrule(lr){2-3}\cmidrule(lr){4-5}\cmidrule(lr){6-7}\cmidrule(lr){8-9}\cmidrule(lr){10-11}
Metric & $W_1$ & $W_2$ & $W_1$ & $W_2$ & $W_1$ & $W_2$ & $W_1$ & $W_2$ & $W_1$ & $W_2$ \\
\midrule
LAND & 2.1138 & 2.1699 & \textbf{1.5121} & \textbf{1.5837} & \textbf{6.2787} & \textbf{6.3617} & \textbf{10.3258} & \textbf{10.3942} & \textbf{6.0415} & \textbf{6.1710} \\
Metric matching & \underline{2.0740} & \underline{2.1364} & 1.5536 & 1.6467 & \underline{6.2823} & \underline{6.3763} & 10.4810 & 10.5974 & \underline{6.0596} & \underline{6.1965} \\
Denoiser Jacobian & \textbf{2.0665} & \textbf{2.1294} & \underline{1.5518} & \underline{1.6421} & 6.3692 & 6.4650 & \underline{10.4109} & \underline{10.4844} & 6.0607 & 6.1973 \\
\bottomrule
\end{tabular*}%
}
\end{table}

Both alternatives improve the EMT errors relative to LAND: the denoiser-Jacobian metric lowers \(W_1\) from 2.1138 to 2.0665, and metric matching gives 2.0740. LAND gives the lowest \(W_1\) and \(W_2\) on all three EB representations and on CITE-seq, providing the best overall performance across the single-cell settings.

\subsection{MNIST Style Interpolation}\label{sec:F.3}

\textbf{Setting.} We further test learned geometry on unpaired within-class style interpolation for MNIST digits 1, 5, and 8. A shared 8D VAE and ordinary metric-matching model are trained on the official 60,000-image training split. For each digit, the bottom and top slant quartiles define the two styles, with 128 training images per endpoint. Generation starts from 128 independent test images; the midpoint is compared with 128 disjoint test images whose slant lies between the training quartile thresholds. These middle-style images provide a distributional style reference rather than paired or observed temporal midpoints.

All field networks have three 128-unit hidden layers and use 20,000 updates, batch size 512, AdamW learning rate \(10^{-3}\), and EMA decay 0.999. SF²M uses its Euclidean Brownian reference, while RFM and SSR-FM use the shared neural metric-matching geometry evaluated directly in the 8D latent coordinates. Metric FM independently estimates LAND and additionally trains its official GeoPath network for 20,000 updates. Its two stages use models selected by their training-only validation objectives; the other methods use their final trained models. The stochastic methods use \(\beta=0.005\), calibrated from their respective training distances, and 640 integration steps. Every output is decoded by the same VAE decoder.

\begin{figure}[htbp]
\centering
\includegraphics[width=0.52\linewidth,trim=58bp 8bp 6bp 16bp,clip]{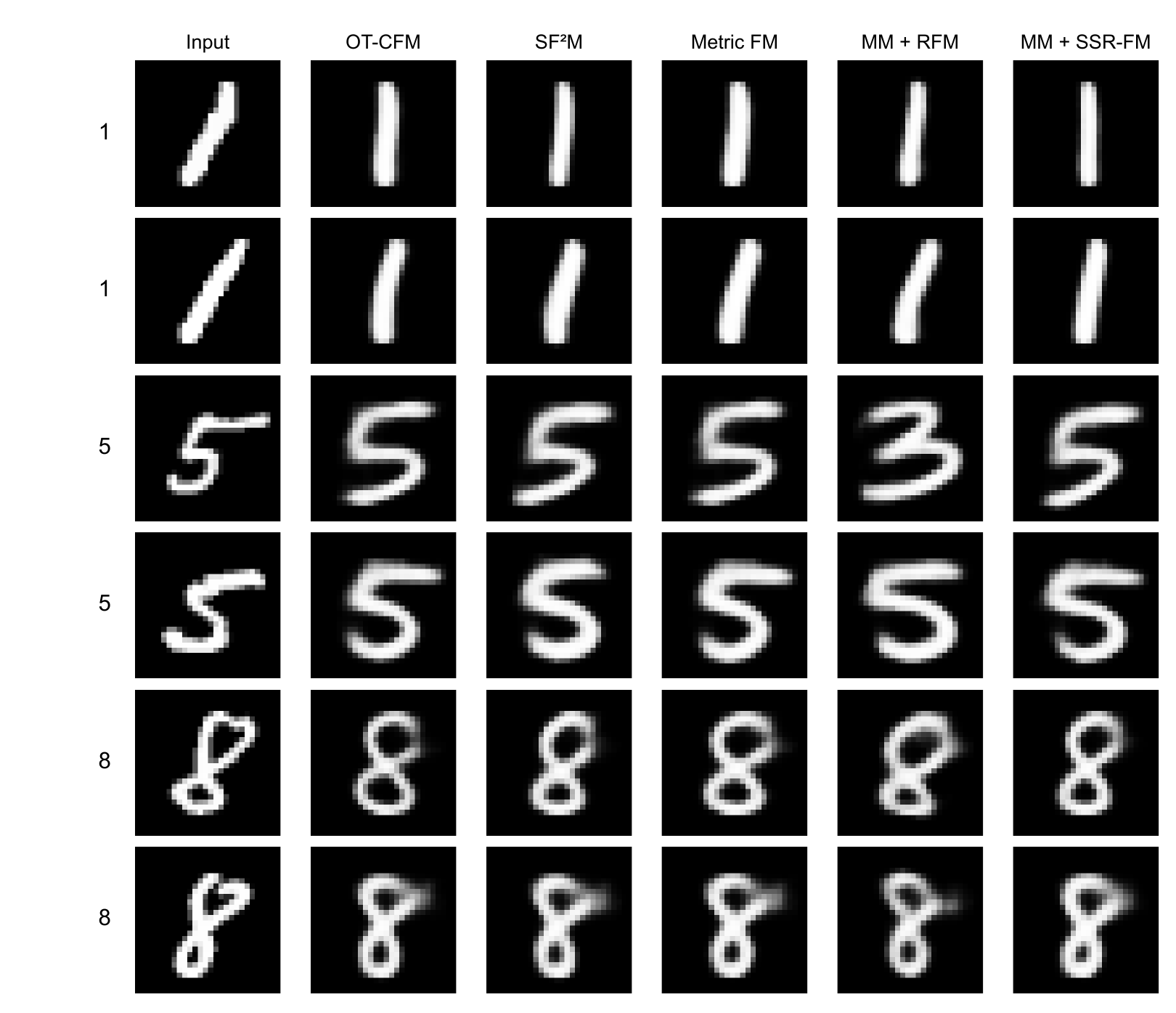}
\caption{Illustrative MNIST outputs at $t=0.5$, with two selected test inputs for each digit. Each row uses the same initial image for all methods. SF$^2$M and SSR-FM use SDE sampling.}
\label{fig:F_mnist}
\end{figure}

\textbf{Evaluation.} At \(t=0.5\), we compute exact Hungarian \(W_1\) and \(W_2\) separately in the common standardized 8D latent coordinates and in 784D pixel space. Pixel intensities lie in \([0,1]\), and pixel distances are not divided by \(\sqrt{784}\). Table~\ref{tab:F_mnist} gives an equal-weight average of the three digit-specific scores, using one training seed and all 128 saved outputs per method and digit. Figure~\ref{fig:F_mnist} shows selected illustrative test examples from those outputs.

\begin{table}[htbp]
\centering
\caption{MNIST style interpolation: mean distributional errors across digits 1, 5 and 8 ($\downarrow$).}
\label{tab:F_mnist}
{\small
\setlength{\tabcolsep}{6pt}
\renewcommand{\arraystretch}{1.12}
\begin{tabular*}{0.88\linewidth}{@{\extracolsep{\fill}}lcccc@{}}
\toprule
 & \multicolumn{2}{c}{Latent space} & \multicolumn{2}{c}{Pixel space} \\
\cmidrule(lr){2-3}\cmidrule(lr){4-5}
Metric & $W_1$ & $W_2$ & $W_1$ & $W_2$ \\
\midrule
OT-CFM & 1.3420 & 1.4200 & \underline{5.0782} & \underline{5.2354} \\
SF$^2$M & 1.3694 & 1.5083 & 5.1375 & 5.3850 \\
Metric FM & \underline{1.2915} & \textbf{1.3561} & 5.1623 & 5.3367 \\
MM + RFM & 2.0125 & 2.2168 & 6.1083 & 6.3883 \\
MM + SSR-FM & \textbf{1.2832} & \underline{1.3754} & \textbf{5.0131} & \textbf{5.2195} \\
\bottomrule
\end{tabular*}%
}
\end{table}

\textbf{Results.} MM + SSR-FM gives the lowest mean latent \(W_1\) and pixel \(W_1/W_2\), while Metric FM achieves the lowest latent \(W_2\). Its mean pixel \(W_1\) is 5.0131, compared with 5.0782 for OT-CFM, 5.1375 for SF²M, and 5.1623 for Metric FM. With the same learned geometry, it also improves on MM + RFM in all four reported errors. LAND performs best overall on the single-cell data, while SSR-FM with metric matching achieves the best results on three of the four reported MNIST metrics. These findings suggest that different metric estimators may be effective for different types of datasets.

%% file: appendices/G_computational_efficiency.tex
\setcounter{table}{0}
\renewcommand{\thetable}{G\arabic{table}}
\renewcommand{\theHtable}{G.\arabic{table}}

\section{Computational Efficiency}\label{sec:G}

\setcounter{figure}{0}
\renewcommand{\thefigure}{G\arabic{figure}}
\renewcommand{\theHfigure}{G.\arabic{figure}}

\subsection{Field Training Time}\label{sec:G.1}

\begin{figure}[htbp]
\centering
\includegraphics[width=0.80\linewidth]{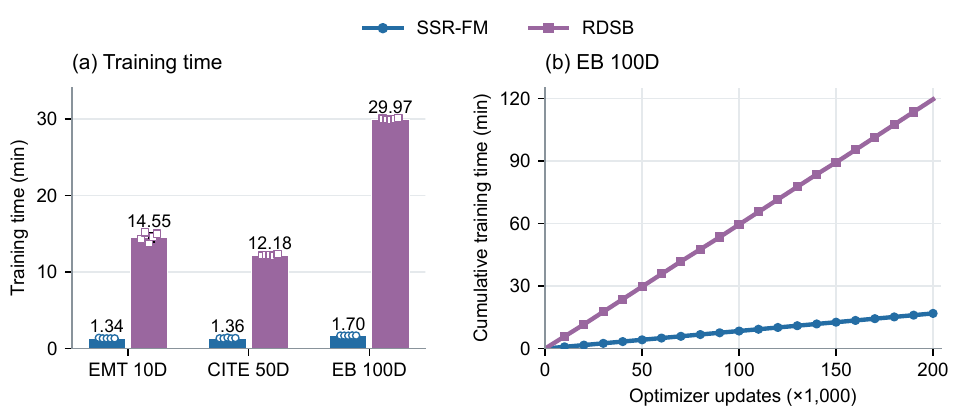}
\caption{Training efficiency. (a) Five-seed mean and sample SD; markers show individual runs. (b) Single-seed EB100D traces with 10k-update markers interpolated between logs where necessary.}
\label{fig:G_runtime}
\end{figure}

We compare SSR-FM and RDSB on the single-cell tasks in Section~\ref{sec:6.4}, using one NVIDIA RTX 4090D per run and batch size 512. Figure~\ref{fig:G_runtime}(a) reports five seeds of the original recipes: 20,000 joint flow/score updates for SSR-FM and approximately 50,000 total updates for RDSB, with 10 simulation steps and two IPF rounds. SSR-FM uses the sparse coupling and local quadratic approximation in Appendix~\ref{sec:D}. Training time includes RDSB's trajectory simulations but excludes preprocessing, loading, prediction generation, and evaluation. Together with the lower mean held-out \(W_1\) in Table~\ref{tab:2}, these timings show a favorable training-time--accuracy trade-off under the reported recipes.

Figure~\ref{fig:G_runtime}(b) compares EB100D runs with one fresh seed per method, three 512-unit hidden layers, and separate GPUs. SSR-FM completes 200,000 updates in 16.89 minutes; RDSB takes 119.66 minutes for 199,992 updates. Avoiding repeated SDE simulation reduces field-training time 7.08-fold under these method-specific update budgets.

With the fitted metric and endpoint proposals, SSR-FM preprocessing adds 3.62 minutes. These field-training timings do not measure full-Hessian scaling or prediction accuracy at 200k updates.

\subsection{Preparation Time as Dimension Increases}\label{sec:G.2}

We measure preparation on the native $SO(n)$ and $U(n)$ datasets, with 4,096 observations per endpoint. Euclidean Sinkhorn and manifold OT use the same independently shuffled endpoint partitions: 32 paired minibatches of 128 observations. We time one complete sweep through all 32 batches, including cost or kernel construction, solving, the sampling CDF, and call overhead. Exact OT retains its full $4096\times4096$ cost construction, transfer, and CPU assignment; Metric FM includes LAND initialization and 20,000 GeoPath updates. All GPU measurements use one NVIDIA RTX 4090D. The two minibatch totals are single synchronized clocks; the exact-OT and Metric FM records are unchanged.

\begin{figure}[htbp]
\centering
\includegraphics[width=0.84\linewidth]{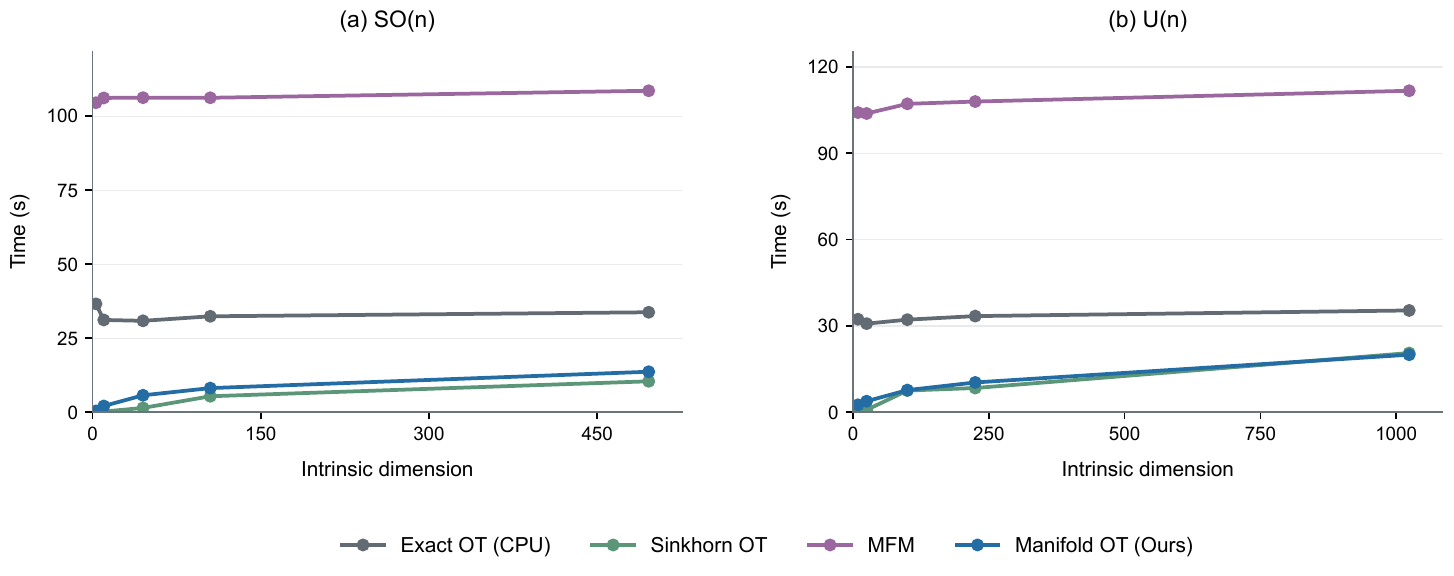}
\caption{Preparation time versus intrinsic dimension. Sinkhorn OT and manifold OT show total time over 32 paired $128\times128$ minibatches covering all 4,096 samples per endpoint. Exact OT uses one full $4096\times4096$ plan; MFM includes LAND and 20,000 GeoPath updates. Both axes are linear.}
\label{fig:G_preparation}
\end{figure}

Figure~\ref{fig:G_preparation} shows that manifold OT preparation takes at most 13.668 seconds on the tested $SO(n)$ groups and 19.982 seconds on the $U(n)$ groups, with a cost comparable to Euclidean Sinkhorn at the largest dimensions. The preparation time grows moderately rather than sharply as dimension increases, supporting the scalability of our method in these settings.

%% file: appendices/H_additional_visualizations.tex
\setcounter{table}{0}
\renewcommand{\thetable}{H\arabic{table}}
\renewcommand{\theHtable}{H.\arabic{table}}

\section{Additional High-Dimensional Visualizations}\label{sec:H}

\setcounter{figure}{0}
\renewcommand{\thefigure}{H\arabic{figure}}
\renewcommand{\theHfigure}{H.\arabic{figure}}

We show sampled trajectories for all eleven settings in Section 6.2. Each method appears once. Every panel contains 64 trajectories with 129 recorded integration states. Colors indicate time. Trajectories are displayed through geodesic MDS of their nearest-manifold positions, with a common reference-fitted frame and axis limits for all methods in each row. The full-space distributional and manifold errors are reported in Appendix~\ref{sec:C.4}.

\begin{figure}[!htbp]
\centering
\includegraphics[width=\linewidth]{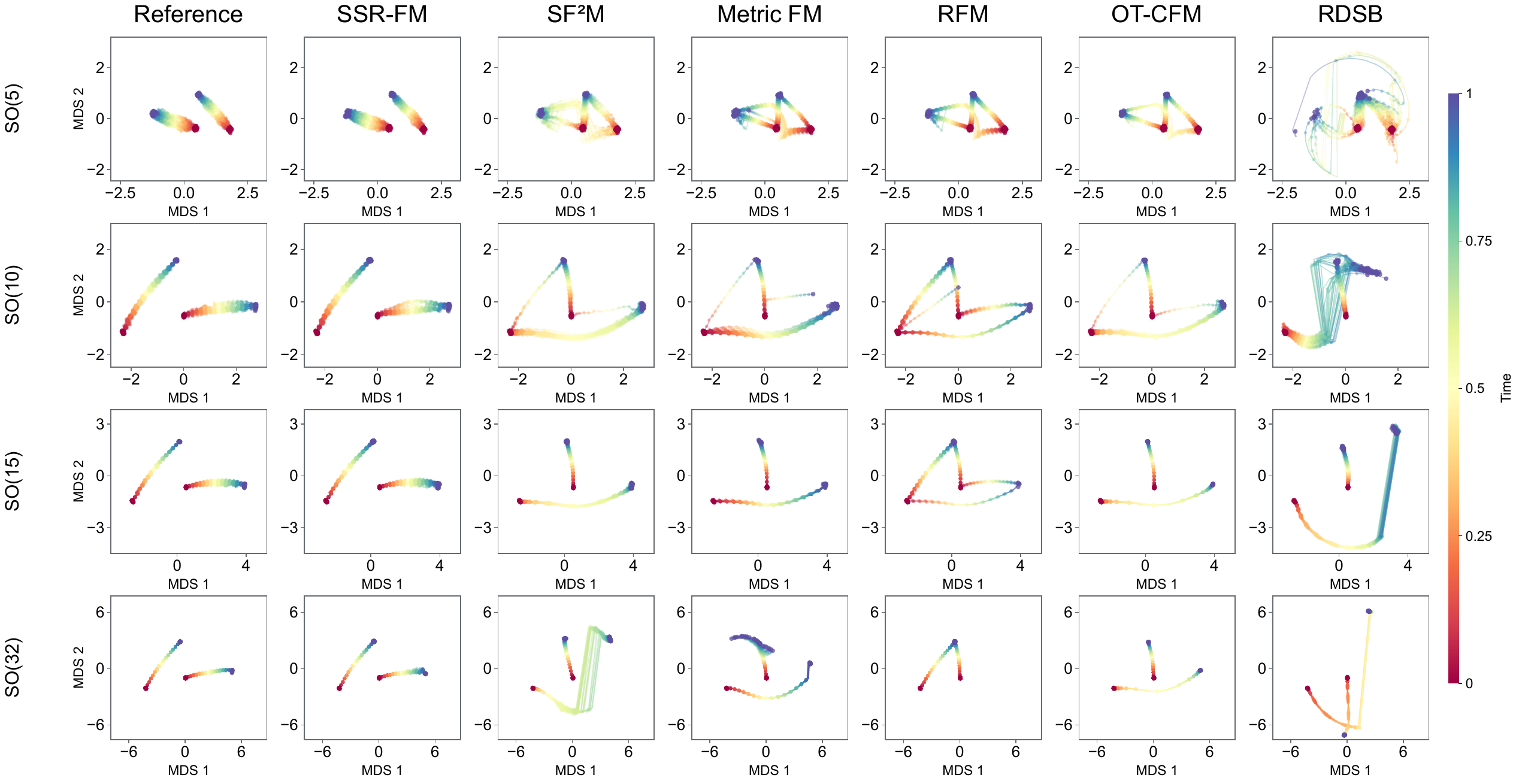}
\caption{Sampled trajectories on $SO(5)$, $SO(10)$, $SO(15)$, and $SO(32)$ (top to bottom). Colors indicate time.}
\label{fig:H_orthogonal}
\end{figure}

\begin{figure}[!htbp]
\centering
\includegraphics[width=\linewidth]{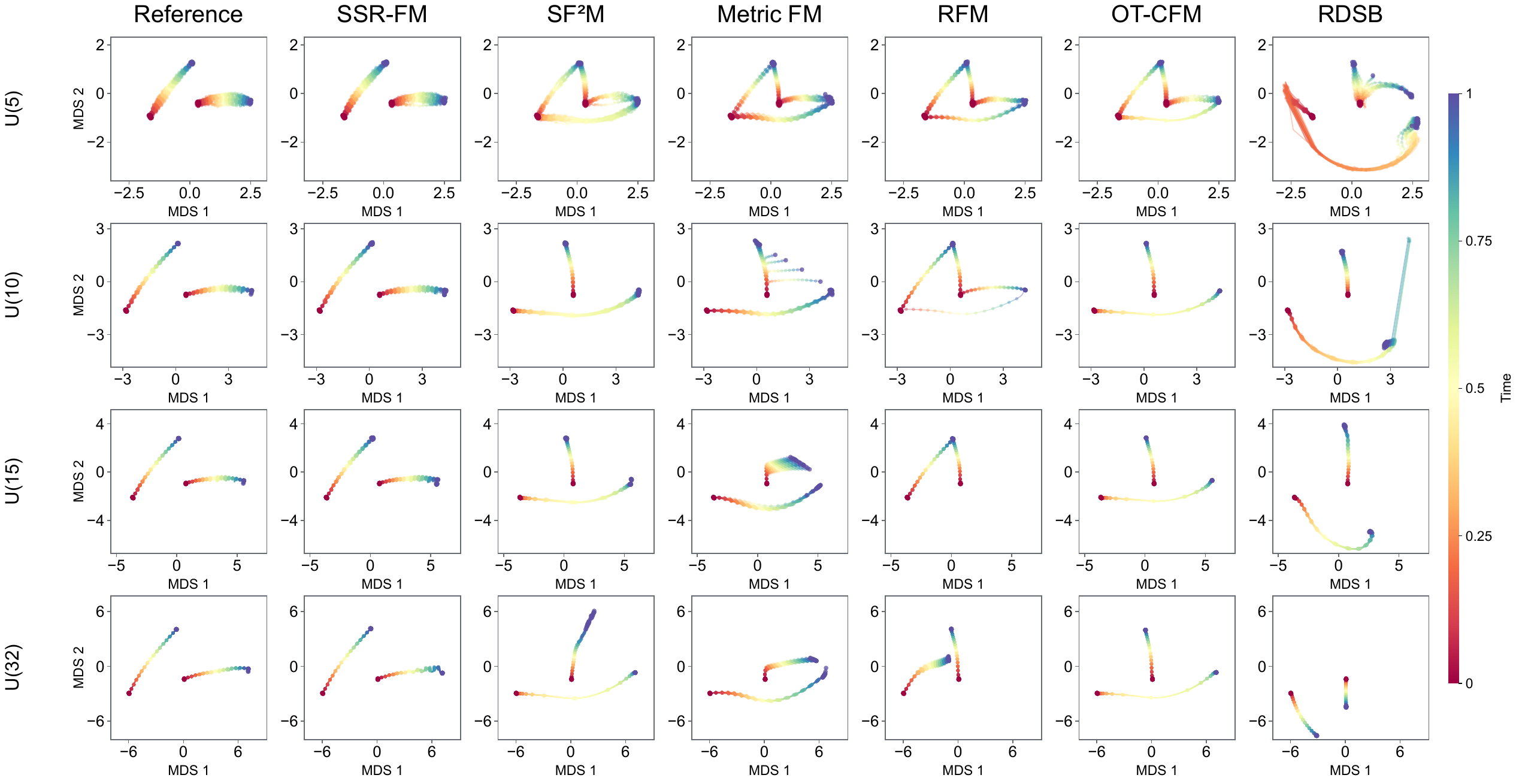}
\caption{Sampled trajectories on $U(5)$, $U(10)$, $U(15)$, and $U(32)$ (top to bottom). Colors indicate time.}
\label{fig:H_unitary}
\end{figure}

\begin{figure}[!htbp]
\centering
\includegraphics[width=\linewidth]{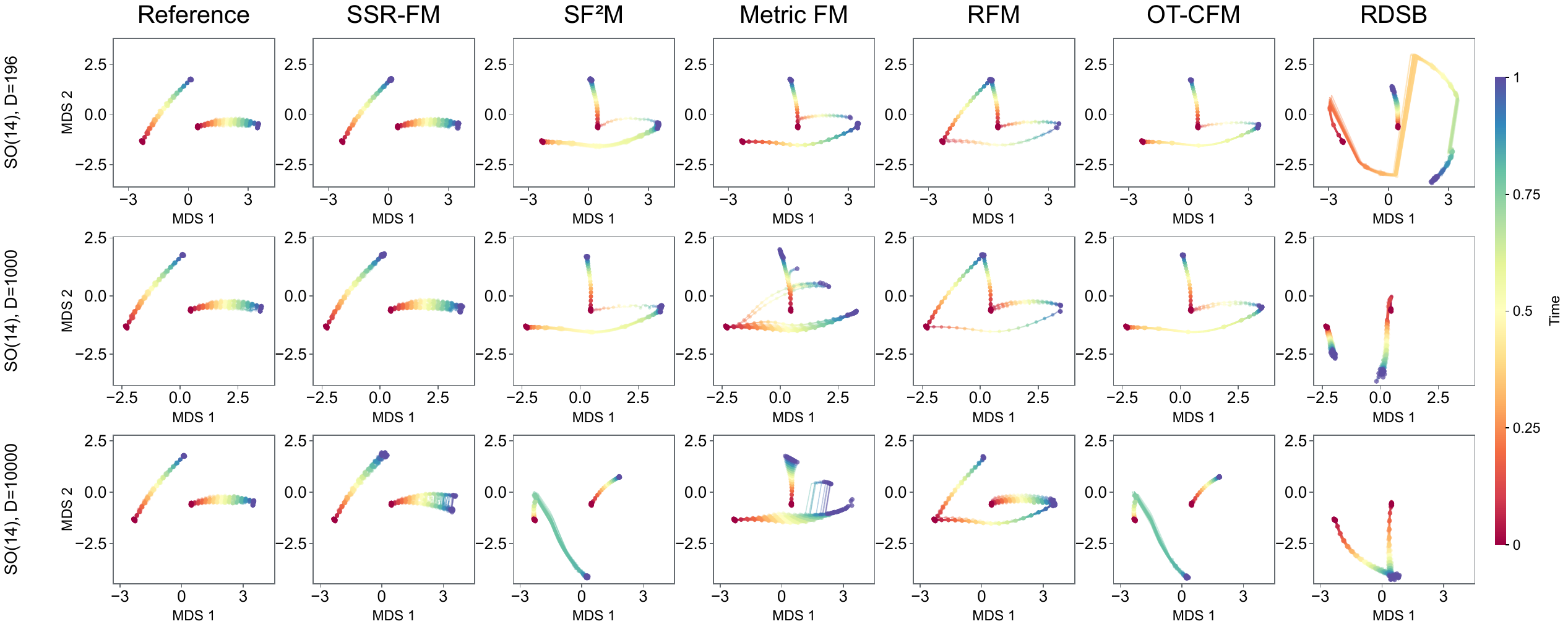}
\caption{Sampled trajectories on isometric embeddings of $SO(14)$ into $D=196,1000,10000$ coordinates (top to bottom). Colors indicate time.}
\label{fig:H_ambient}
\end{figure}